\pdfoutput=1
\documentclass[letterpaper]{article} \newcommand{\VERSION}{3}
\ifnum\VERSION<3
\usepackage[submission]{aaai2027}  \else
\usepackage{aaai2027}  \fi
\ifnum\VERSION=3
\copyrighttext{This is an extended version of the paper accepted at the 41st AAAI Conference on Artificial Intelligence (AAAI-27), with an appendix containing the proofs.}
\fi

\ifnum\VERSION=0\newcommand{\SUPPLEMENTARY}{1}
\else\ifnum\VERSION=2\newcommand{\SUPPLEMENTARY}{1}
\else\ifnum\VERSION=3\newcommand{\SUPPLEMENTARY}{1}
\else
\newcommand{\SUPPLEMENTARY}{0}
\fi\fi\fi
\usepackage[hyphens]{url}  \usepackage{graphicx}    \usepackage{natbib}  \usepackage{caption}   \usepackage{algorithm}
\usepackage{algorithmic}

\usepackage{newfloat}
\usepackage{listings}
\DeclareCaptionStyle{ruled}{labelfont=normalfont,labelsep=colon,strut=off} 
\floatstyle{ruled}
\newfloat{listing}{tb}{lst}{}
\floatname{listing}{Listing}

\usepackage{booktabs}

\usepackage{amsmath}
\usepackage{amsthm}
\usepackage{amssymb,pifont}
\usepackage{pgfplots}
\usepackage{xspace}
\clearpage{}\newcommand{\numeral}[1]{\overline{#1}}
\newcommand{\ruleo}{\;\hbox{:-}\;}
\newcommand{\lesseq}{\leq^{\mathcal{P\!F}}}
\newcommand{\less}{<^{\mathcal{P\!F}}}
\newcommand{\modelsp}{\models}

\newcommand{\modelsht}{\models_{ht}}
\newcommand{\sig}{\sigma_0}

\newcommand{\boldd}{\mathbf{d}}

\newcommand{\boldt}{\mathbf{t}}

\newcommand{\boldX}{\mathbf{X}}

\providecommand{\P}{\mathcal{P}}\renewcommand{\P}{\mathcal{P}}
\providecommand{\F}{\mathcal{F}}\renewcommand{\F}{\mathcal{F}}

\newcommand{\grd}[3]{gr_{#1}^{#2}(#3)}
\newcommand{\grdstd}[1]{\grd{\there}{\P\F}{#1}}

\newcommand{\lrar}{\leftrightarrow}

\newcommand{\tuple}[1]{\langle #1 \rangle}
\newcommand{\taustar}{\tau_\mathbf{Z}^*}

\newcommand{\there}{I}

\newcommand{\simple}{simple\xspace}

\newcommand{\sortprogram}{s_{prg}}

\newcommand{\HTF}{\ensuremath{\mathit{HTF}}}
\newcommand{\seq}{\Rightarrow}
\def\r#1#2{\frac{\textstyle #1}{\textstyle #2}}
\newcommand{\E}[1]{\ensuremath{E! #1}}
\newcommand{\uc}{\widetilde{\forall}}

\newtheorem{theorem}{Theorem}
\newtheorem{proposition}{Proposition}
\newtheorem{lemma}{Lemma}[section]

\clearpage{}

\let\parencite\citep
\let\textcite\citet

\newcommand{\TITLE}{Answer Set Programs with Intensional Functions and Aggregates}
\ifnum\VERSION=2
\title{\TITLE\\(Supplementary Material)}
\else
\title{\TITLE}
\fi

\author{
    Pedro Cabalar\textsuperscript{\rm 1}\equalcontrib,
    Jorge Fandinno\textsuperscript{\rm 2}\equalcontrib\corresponding,
    Joshua Gryzen\textsuperscript{\rm 2}\equalcontrib,\\
    Zachary Hansen\textsuperscript{\rm 2}\equalcontrib,
    and
    Ravi Pandey\textsuperscript{\rm 2}\equalcontrib
}
\affiliations{
\textsuperscript{\rm 1}University of Corunna, Spain\\
    \textsuperscript{\rm 2}University of Nebraska Omaha, US\\
    jfandinno@unomaha.edu
}

\begin{document}

\let\MAKETITLE\maketitle
\makeatletter
\let\@MAKETITLE\@maketitle
\let\@TITLE\@title
\makeatother
\maketitle

\begin{abstract}
We introduce a new framework for Answer Set Programming (ASP) with intensional functions and aggregates that generalizes several existing approaches.
We use this framework to define an extension of ASP where users can define their own functions, implement a new system called \texttt{funasp} that extends \texttt{clingo} to support this new language, and show that this more convenient function-based representation does not incur a performance penalty on our benchmarks.
 \end{abstract}

\section{Introduction}\label{sec:introduction}

Answer set programming~(ASP) is a declarative programming paradigm well-suited for solving knowledge-intensive search and optimization problems~\citep{lifschitz19a}.
State-of-the-art ASP systems allow two types of functions: arithmetic and Herbrand.
The first type is used to perform calculations over numbers, while the second type is used to create new objects from simpler ones.
Neither allows programmers to define the values of functions.
\emph{Intensional functions} are defined by the programmer using a set of rules, analogous to how predicates are defined in logic programming~\citep{lifschitz12a}.
Programmers have been using predicates to simulate functions for a long time, but this approach has several drawbacks.
For example, consider a database containing information about family relationships.
Such a database may contain the fact~$\mathit{mother}(\mathit{ann}, \mathit{eve})$.
Common-sense knowledge tells us that~$\mathit{mother}/2$ represents a function, but this is not explicit in the database.
In most cases, programmers even omit the uniqueness constraint that enforces the functional nature of~$\mathit{mother}/2$ and let this be the result of the closed world assumption.
Moreover, this fact alone does not tell whether~$\mathit{ann}$ is the mother of~$\mathit{eve}$ or vice versa.
These two issues can be addressed by using an intensional function instead of a predicate.
Using the language by~\citet{cabalar11a}, the fact above can be represented as an assignment\footnote{Assignments are used in rule heads to define intensional functions.
The above assignment states that the value of the function~$\mathit{mother}\backslash 1$ for the argument~$\mathit{ann}$ is~$\mathit{eve}$ (see Section~\ref{sec:lp}).}
${\mathit{mother}(\mathit{ann}) \,\texttt{:=}\, \mathit{eve}}$, which clearly indicates that~$\mathit{mother}\backslash 1$ is a function and that~$\mathit{eve}$ is the mother of~$\mathit{ann}$, avoiding the ambiguity of the predicate representation.
Intensional functions can also be nested, allowing for more concise and natural representations.
For example, $\mathit{mother}(\mathit{mother}(\mathit{ann}))$ clearly represents the maternal grandmother of~$\mathit{ann}$, while the predicate representation requires auxiliary variables to represent the same concept.

The use of intensional functions for knowledge representation requires the ability to deal with \emph{partial functions}.
Back to our family example, in any finite non-empty database some individuals
must be left with no recorded mother and, thus, the value of the function~$\mathit{mother}\backslash 1$ is undefined for those individuals.
Adding more information to the database may result in previously undefined function values becoming defined.
Further elaborating this example, our database may contain a rule stating that, if the mother of a living person is undefined, we need to inquire to obtain that information:
{\small\begin{align*}
\texttt{inquire\_mother(X):\!-\,alive(X)\!,\,not\,mother(X)=\_.}
\end{align*}}\noindent
This rule is \emph{non\nobreakdash-monotonic}, as adding the required information will remove the conclusion that the information needs to be inquired.
In this paper, we present a \emph{free-logic}~\citep{bencivenga02a} variation of Quantified Equilibrium Logic~\citep{peaval08a} that generalizes the approaches by~\citet{linwan08a}, \citet{cabalar11a}, \citet{balduccini13a}, and~\citet{barlee19a}, in the sense that each function symbol can be interpreted according to any of them by adding a corresponding axiom.
The relation between intensional functions and free logic was first observed by~\citet{fapeva13a} and~\citet{cafapeva14a}.
We use this logic to provide a semantics for a logic programming language that extends the syntax of ASP with intensional functions and aggregates.
Our treatment of aggregates builds on~\citet{fahali22a,fahali24a} and~\citet{fanhan25a}, extended here with partial and arithmetic functions.
We show that in the absence of intensional functions, our semantics coincides with the semantics of the ASP solver \texttt{clingo}~\citep{gehakalisc15a}.
We also show how intensional functions can be encoded in regular ASP by \emph{flattening} them into predicates~\citep{naish91a,rouveirol94a} and use this encoding to develop an efficient implementation of our language on top of \texttt{clingo}.
We experimentally show that this more convenient representation does not come at the cost of~performance.

 \section{Many-Sorted First-Order Logic with Partial Functions}
\label{sec:first-order}

\emph{Free logics} are concerned with names that do not denote, that is, where the classical axiom~$\exists x\, (x = t)$ does not hold for every term~$t$.
A common example is the division operation, which is undefined when the divisor is zero, that is, the formula~$\exists x\, (x = 1/0)$ does not hold.
From a knowledge representation perspective, undefined functions can also represent incomplete knowledge, as the function~$\mathit{mother}\backslash 1$ does in the example of the Introduction.
We now present a many-sorted version of Quantified Equilibrium Logic with partial functions, which is a free logic in this sense.

\paragraph{Syntax.}

We consider a many-sorted first-order language.\footnote{We recall here some key concepts. For a more detailed presentation, see the work by~\citet[Section~2.2]{fanlif23b}.
\ifnum\VERSION=3
We reproduce this in Appendix~\ref{ssec:theories}, where proofs of results can also be found.\else
We reproduce this, with all proofs, in the extended version of this paper at \url{https://arxiv.org/abs/2612.08207}.\fi}
A \emph{(many-sorted) signature} consists of symbols of three
kinds---\emph{sorts}, \emph{function constants}, and
\emph{predicate constants}.
A reflexive and transitive \emph{subsort}
relation is defined on the set of sorts.
A tuple $s_1,\dots,s_n$ ($n\geq 0$) of \emph{argument sorts} is assigned
to every function constant and to every predicate constant; in addition, a
\emph{value sort} is assigned to every function constant.
The length of the tuple of argument sorts of a function or predicate constant is called its \emph{arity}; we write $f\backslash k$ and~$p/k$ for a function constant~$f$ and a predicate constant~$p$ of arity~$k$.
A function constant of arity~0 is called an \emph{object constant}.
For every sort, an infinite sequence of \emph{object variables} of that sort is~chosen.

\emph{Terms} and \emph{atomic formulas} over a signature~$\sigma$ are defined recursively as usual in first\nobreakdash-order logic, but ensuring that arguments of predicate and function constants are of the appropriate sorts.
\emph{Formulas} over~$\sigma$ are formed from atomic formulas
and the 0-place connective~$\bot$ (falsity) using the binary
connectives $\land$, $\lor$, $\to$ and the quantifiers $\forall$, $\exists$ binding object variables.
Other connectives are treated as abbreviations:
$\neg F$ stands for $F\to\bot$,
$\top$ stands for~$\neg\bot$, and ${F\leftrightarrow G}$ stands for ${(F\to G)\land (G\to F)}$.
A \emph{theory} is a set~$\Gamma$ of sentences.

\paragraph{Interpretations and Satisfaction.}

Interpretations are defined as in many-sorted first-order logic, but allow function symbols to be mapped to \emph{partial functions}: a partial function from~$D$ to~$D'$ is a function from a subset of~$D$ to~$D'$.
This interpretation is extended to terms recursively as follows:
\begin{itemize}
  \item $f(t_1,\dots,t_k)^I$ is~$f^I(t_1^I,\dots,t_k^I)$ if $t_i^I$ is defined for every~${1 \leq i \leq k}$ and $f^I(t_1^I,\dots,t_k^I)$ is defined; and
  \item $f(t_1,\dots,t_k)^I$ is undefined otherwise.
\end{itemize}
In the following we use boldface letters to denote tuples of terms or other expressions.
When a function defined for a term or other expression is applied to a tuple, we understand it as being applied to each element of the tuple.
For instance, if $\boldt$ is a tuple $t_1,\dots,t_n$ of ground terms then~$\boldt^I$
stands for the tuple $t_1^I,\dots,t_n^I$ of values assigned to them
by~$I$.

The satisfaction relation~$\modelsp$ for sentences is recursively defined as usual in many-sorted first-order logic, except for atomic formulas, where we need to take into account that some terms may be undefined:
\begin{itemize}
  \item $I \modelsp p(t_1,\dots,t_k)$ if $t_i^I$ is defined for all~$i \in \{1,\dotsc, k\}$ and~$(t_1^I,\dots,t_k^I) \in p^I$;
  \item $I \modelsp t_1 = t_2$ if $t_1^I$ and~$t_2^I$ are defined and are the same.
\end{itemize}
As usual, $I$ is a \emph{model} of~$\Gamma$ if~$I \modelsp F$ for all~$F \in \Gamma$.

A function constant~$f \backslash k$ is \emph{total} w.r.t.~$I$ if $f^I$ is a total function, that is, if $f^I(\mathbf{d})$ is defined for every tuple~$\mathbf{d}$ of domain elements of appropriate sorts.
An interpretation~$I$ is \emph{total} if every function constant of~$\sigma$ is total w.r.t.~$I$.
It is easy to see that total interpretations and models coincide with  interpretations and models of standard many-sorted first-order~logic.
 
\paragraph{Quantified Here-and-There with Partial Functions.}
\label{sec:ht}

Two partial functions are \emph{compatible} if both are from~$D$ to~$D'$ for the same~$D$ and~$D'$.
Given compatible partial functions~$f$ and~$g$, we write~$f \preceq g$ if $g(\mathbf{d})$ is defined whenever $f(\mathbf{d})$ is defined, for any domain elements~$\mathbf{d}$.
We write $f \prec g$ if $f \preceq g$ and~$f \neq g$.
Note that~$\preceq$ is a preorder, that is, it is reflexive and transitive, but not necessarily antisymmetric.

We assume that the set of predicate constants and the set of function constants are partitioned into two disjoint sets that we call \emph{intensional} and \emph{extensional}.
Intensional predicate and function constants are those that are defined by the programmer using rules, while extensional predicates and functions can be defined in classical style using biconditionals.
In a logic programming context, extensional predicates and functions often correspond to input data or built-in predicates and functions.
In the following we use~$\mathcal{P}$ and~$\mathcal{F}$ to denote the sets of intensional predicate and function constants, respectively.
Given
interpretations~$H$ and~$I$ of a signature~$\sigma$,
we write~$H \lesseq I$ if
\begin{itemize}
  \item the domains of~$H$ and~$I$ are equal for every sort;
  \item $p^H \subseteq p^I$ for every predicate constant~$p$, and $f^H \preceq f^I$ for every function constant~$f$;
  \item $c^H = c^I$ for every predicate or function constant~$c$ that does not belong to~$\mathcal{P} \cup \mathcal{F}$.
\end{itemize}
An \emph{HT-interpretation} of~$\sigma$ is a pair~$\langle H,I \rangle$ where~$H$ and~$I$ are two interpretations of~$\sigma$ such that~$H \lesseq I$.
In terms of Kripke models, we can think of~$H$ and~$I$ as the interpretations of the two worlds, where~$H$ is the ``here'' world and~$I$ is the ``there'' world.
If~$I$ assigns a value to a term, $H$ can assign a different value or even leave it undefined.
This contrasts with the approach by~\citet{cabalar11a}, where~$H$ can leave it undefined but cannot assign a different value, and the approach by~\citet{barlee19a}, where~$H$ can assign a different value but cannot leave it undefined.

To define the satisfaction of formulas, we first need to extend the signature~$\sigma$.
Let~$\sigma^I$ be the signature obtained from~$\sigma$ by adding an object constant~$d_s^*$ of sort~$s$ for every sort~$s$ of~$\sigma$ and every element~$d$ of~$|I|^s$.
We identify~$H$ and~$I$ with their extensions to~$\sigma^I$ defined by~$(d_s^*)^H = (d_s^*)^I = d$.
The satisfaction relation $\modelsht$ for HT-interpretations is now defined recursively as follows:
\begin{itemize}
  \item $\langle H, I\rangle\modelsht p(t_1,\dotsc,t_k)$ if $I\modelsp p(t_1,\dotsc,t_k)$\\\hspace*{90.5pt}and $H\modelsp p(t_1,\dotsc,t_k)$
  \item $\langle H, I\rangle\modelsht t_1 = t_2$ if $I \modelsp t_1 = t_2$ and $H \modelsp t_1 = t_2$
  \item $\langle H, I \rangle\modelsht F\land G$ if $\langle H, I \rangle \modelsht F$ and $\langle H, I \rangle \modelsht G$
  \item $\langle H, I \rangle\modelsht F\lor G$ if $\langle H, I \rangle \modelsht F$ or $\langle H, I \rangle \modelsht G$
  \item $\langle H, I \rangle\modelsht F\rightarrow G$ if $I \modelsp F\rightarrow G$, and either\\
\hspace*{90pt}$\langle H, I \rangle \not\modelsht F$ or $\langle H, I \rangle \modelsht G$
\item $\langle H, I  \rangle\modelsht \forall X\, F(X)$ if $\langle H, I \rangle \modelsht F(d_s^*)$ for each $d\in|I|^s$, where~$s$ is the sort of~$X$
  \item $\langle H, I  \rangle\modelsht \exists X\, F(X)$ if $\langle H, I \rangle \modelsht F(d_s^*)$ for some $d\in|I|^s$, where~$s$ is the sort of~$X$
\end{itemize}
We write~$H \less I$ if $H\lesseq I$ and $H \neq I$.
We say that a model $I$ of~$\Gamma$ is a \emph{stable model} of~$\Gamma$ if there does not exist an interpretation $H \less I$ such that $\tuple{H, I} \modelsht \Gamma$.

 \section{Relation to Existing Approaches}
\label{sec:related}
\label{sec:cabalar-functions}
\label{sec:lee-functions}

Existing approaches that allow for non-Herbrand functions can be classified into three groups depending on the type of functions they allow for: \emph{denoting functions}~\citep{peaval08a,linwan08a}, \emph{rigid partial functions}~\citep{cabalar11a,balduccini13a} and \emph{total (non-denoting) functions}~\citep{barlee19a}.
We show that all these approaches can be captured in our framework by adding appropriate axioms to the language of Section~\ref{sec:ht}.
We consider the following axioms:
\begin{align}
    \label{eq:axiom.denoting}
    &\forall \mathbf{X} \exists Y (f(\mathbf{X}) = Y)
    \\
    \label{eq:axiom.cabalar}
    &\forall \mathbf{X} (f(\mathbf{X}) = f(\mathbf{X}) \to \exists Y (f(\mathbf{X}) = Y))
    \\
    \label{eq:axiom.total}
    &\forall \mathbf{X} (f(\mathbf{X}) = f(\mathbf{X}))
\end{align}
where~$\mathbf{X} = X_1, \ldots, X_k$ is a list of distinct variables of appropriate sorts and~$Y$ is a variable of the value sort of~$f\backslash k$ different from the ones in~$\mathbf{X}$.
We use~\eqref{eq:axiom.denoting} to capture denoting functions,~\eqref{eq:axiom.cabalar} to capture rigid partial functions, and~\eqref{eq:axiom.total} to capture total functions.
By~$\mathit{DEN}$, $\mathit{RIG}$, and~$\mathit{TOT}$ we denote the sets of all axioms~\eqref{eq:axiom.denoting}, \eqref{eq:axiom.cabalar}, and~\eqref{eq:axiom.total}, respectively, for every function constant~$f\backslash k$ of the signature.
The following result shows that the semantics of the approaches mentioned above can be captured by adding the corresponding axioms.

\begin{theorem}
    \label{thm:related}
    An interpretation~$I$ is a stable model of a theory~$\Gamma$
    \begin{itemize}
        \item w.r.t. the semantics by~\citet{peaval08a} iff~$I$ is a stable model of~$\Gamma \cup \mathit{DEN}$;
        \item w.r.t. the semantics by~\citet{cabalar11a} iff~$I$ is a stable model of~$\Gamma \cup \mathit{RIG}$;
        \item w.r.t. the semantics by~\citet{barlee19a} iff~$I$ is a stable model of~$\Gamma \cup \mathit{TOT}$.
    \end{itemize}
\end{theorem}
\noindent
\citet[Theorem~3]{cabalar11a} shows that the approach by~\citet{linwan08a} corresponds to his semantics restricted to total functions, which coincides with our semantics extended with~$\mathit{DEN}$.
The grounding-and-reduct semantics by~\citet{balduccini13a} is a special case of the one by~\citet{cabalar11a}, as shown by~\citet[Theorem~9]{barlee13b}.
Hence, it coincides with our semantics extended with~$\mathit{RIG}$.

\section{Logic Programs}
\label{sec:lp}
\paragraph{Syntax.}

We assume a {\em (program) signature} with two countably infinite sets of symbols:
\emph{basic symbols} and \emph{program variables}.
We assume that the set of basic symbols contains two distinct subsets, \emph{numerals} and~\emph{symbolic constants}, in addition to the symbols~$\mathit{inf}$ and~$\mathit{sup}$.
We also assume a 1-to-1 correspondence between numerals and integers; the numeral corresponding to an integer~$n$ is denoted by~$\numeral{n}$.
\emph{Program terms} are defined recursively as follows:
(i) basic symbols and variables are program terms;
(ii) if $f$ is a symbolic constant and $\mathbf{t}$ is a (possibly empty) tuple of program terms, then $f(\mathbf{t})$ is a program term; and
(iii) if $t_1$ and $t_2$ are program terms, then $t_1 + t_2$ is a program term.
When~$\mathbf{t}$ is the empty tuple, $f()$ can be simply written as~$f$.
A program term (or any other expression) is~\emph{ground} if it contains no variables.
A ground term is \emph{precomputed} if it contains no addition symbols.
We assume that a total order on precomputed terms is chosen such that
\begin{itemize}
	\item \strut $\mathit{inf}$ is its least element and $\mathit{sup}$ is its greatest element,
	\item for any integers~$m$ and $n$, $\numeral{m} < \numeral{n}$ iff $m < n$, and
	\item for any integer~$n$ and any symbolic constant~$c$, $\numeral{n} < c$.
\end{itemize}
An \emph{atom} is an expression of the form~$p(\mathbf{t})$, where $p$~is a symbolic constant and~$\mathbf{t}$ is a list of program terms.
A \emph{comparison} is of the form~$t \prec t'$, where $t$ and $t'$ are program terms and~$\prec$ is one of the  \emph{comparison symbols}:\begin{align}
	\label{rel:1}
	= \quad \neq \quad < \quad > \quad \leq \quad \geq
\end{align}
An \emph{atomic formula} is either an atom or a comparison.
An {\em aggregate element} has the form
\begin{gather}
    t_1,\dots,t_k : A_1,\dots,A_l
    \label{eq:agel:2}
\end{gather}
where each $t_i$ ($1\leq i\leq k$) is a program term and each $A_i$ ($1\leq i\leq l$) is an atomic formula.
We call~$A_1,\dots,A_l$ the \emph{conditions} of the aggregate element.
An {\em aggregate atom} is an expression of the form~${\texttt{\#sum}\{E\} \prec u}$ or~${\texttt{\#count}\{E\} \prec u}$,
where~$E$ is an aggregate element,
$\prec$ is one of the comparison symbols in~\eqref{rel:1}, and $u$ is a program term, called its \emph{guard}.
A \emph{literal} is either an atomic formula, an aggregate atom, or an expression of the following forms:
\begin{gather*}
    \mathit{not}\ (A_1, \dotsc, A_l)
    \qquad\text{or}\qquad
    \mathit{not}\ \mathit{not}\ A_1
\end{gather*}
where each $A_i$ ($1\leq i\leq l$) is an atomic formula.\!\footnote{In the syntax of the ASP solver \texttt{clingo}, an expression of the form~$\mathit{not}\ (A_1, \dotsc, A_l)$
is written as~$\texttt{\#false:}\, A_1, \dotsc, A_l$ and it is a particular case of conditional literals.}
When ${l = 1}$, we often write~$\mathit{not}\ A_1$ instead of~$\mathit{not}\ (A_1)$.
Literals that are not aggregate atoms are called \emph{basic literals}.

An \emph{assignment} is an expression of the form
\begin{align}
f(\mathbf{t}) \ \texttt{:=}\ t'
    \label{eq:assign}
\end{align}
where~$f$ is a symbolic constant, $\mathbf{t}$ is a tuple of program terms, and~$t'$ is a program term.
In an assignment~\eqref{eq:assign}, we say that~$f$ is the \emph{assigned function symbol}.
A \emph{rule} is an expression of the form
\begin{align}
	\label{eq:rule.expression}
	\mathit{Hd} \ruleo B_1, \dots, B_n,
\end{align}
where
$\mathit{Hd}$ is an atom, an assignment or the symbol~$\bot$, and each $B_i$ ($1\leq i\leq n$) is a literal.

We call the symbol $\hbox{:-}$ the {\em rule operator}. We call the left-hand side of the rule operator the {\em head}, and the right-hand side the {\em body}.
When the head of the rule is an atom we call the rule \emph{normal},
when it is the symbol~$\bot$ we call it a \emph{constraint},
and when it is an assignment we call it an \emph{assignment rule}.
When the body of a normal rule is empty, we call the rule a \emph{fact}.
In constraints, the symbol~$\bot$ is usually omitted.
A \emph{program} is a set of rules.
A \emph{regular program} is a program that does not contain assignment rules.

\paragraph{Semantics.}

The semantics of programs with aggregates and partial functions is defined using a translation~$\tau^*$ that turns a program into first\nobreakdash-order sentences with equality over a signature~$\sig$ with three sorts \emph{program}, \emph{tuple}, and~\emph{set}.

We now describe the elements of the signature~$\sig$.
We start by describing the predicate constants of~$\sig$.
A predicate symbol is a pair~$p/k$,
where~$p$ is a symbolic constant and~$k$ is a nonnegative integer.
We say that a rule or another syntactic expression contains $p/k$ if it contains an atom of the form $p(\mathbf{t})$ where~$\mathbf{t}$ is a list of terms of length~$k$.
The set~$\mathcal{P}_0$ of predicate constants of~$\sig$ consists of:
\begin{itemize}
    \item all comparison symbols in~\eqref{rel:1} other than equality as binary predicate constants with arguments of sort program;
    \item all predicate symbols~$p/k$ occurring in the program with arguments of sort program; and
    \item the predicate constants~$\in\!\!/ 2$ and~$\notin\!\!/2$ with the first argument of sort tuple and the second argument of sort set.
\end{itemize}
We now turn to the function constants of~$\sig$.
A \emph{set symbol} is a pair~$E / \mathbf{X}$ where~$E$ is an aggregate element and~$\mathbf{X}$ is a list of lexicographically ordered variables.
A variable is \emph{global} in a rule if it occurs in the head, in a literal of the body that is an atomic formula or of the form~$\mathit{not}\ \mathit{not}\ A$, or in the guard of an aggregate atom.
We say that set symbol~$E / \mathbf{X}$ occurs in a rule~$R$ if~$E$ occurs in an aggregate atom in the body of~$R$ and~$\mathbf{X}$ is the lexicographically ordered list of all global variables of~$R$ occurring in~$E$.
A set symbol occurs in a program if it occurs in some rule of the program.
We now describe the set~$\mathcal{F}_0$ of function symbols of~$\sig$, which is partitioned into four disjoint sets:
\begin{itemize}
    \item \emph{decidable functions} $\mathcal{F}_d$, which consist of~$+\backslash 2$ with arguments and value of the sort program, and~$\mathit{count}\backslash 1$ and~$\mathit{sum}\backslash 1$ with argument of sort set and value of sort program;

    \item \emph{rigid partial functions} $\mathcal{F}_r$, which contain~$f\backslash k$ for every assigned function~$f$ occurring in an assignment of the form~\eqref{eq:assign} in the program, where~$k$ is the length of~$\mathbf{t}$; both arguments and value are of sort program;

    \item \emph{set functions} $\mathcal{F}_s$,
    which consist of function constants of the form~$s_{E / \mathbf{X}}\backslash k$ for each set symbol~$E / \mathbf{X}$ occurring in the program, where~$k$ is the length of~$\mathbf{X}$;
arguments are of the sort program and value of the set sort.

    \item \emph{constructor functions} $\mathcal{F}_c$, which contain~$f\backslash k$ for every program term~$f(\mathbf{t})$ occurring in the program such that~$f\backslash k$ is not in~$\mathcal{F}_d \cup \mathcal{F}_r$, where~$k$ is the length of~$\mathbf{t}$; both arguments and value are of sort program.
It also contains object constants~$\mathit{inf}\backslash 0$ and~$\mathit{sup}\backslash 0$ with value of sort program, and $\overline{n}\backslash 0$ for every integer~$n$ with value of sort program.
In addition, it contains function constants~$\mathit{tuple}\backslash k$ with arguments of the sort program and value of the tuple sort for each aggregate element~\eqref{eq:agel:2}.
\end{itemize}
We assume that rigid and set functions are intensional and that decidable and constructor functions are extensional.
For predicates, only~$\in\!\!/ 2$, $\notin\!\!/2$ and the comparison symbols in~\eqref{rel:1} are extensional; all other predicate symbols are intensional.

Note that every program term is also a term of the signature~$\sig$.

\paragraph{Standard Interpretations.}
A \emph{standard interpretation} $I$ is an interpretation of $\sig$ that satisfies:
\begin{itemize}
    \item the universe of the sort program is the set of all precomputed terms;
\item the universe of the sort tuple is the set containing all expressions of the form~$\mathit{tuple}(d_1, \dots, d_n)$ with each~$d_i$ an element of the universe of the sort program;
    \item the universe of sort set is the set containing all subsets of the universe of the sort tuple;
    \item $I$ interprets each constructor~$g\backslash k$ as the function mapping~$(d_1, \dots, d_k)$ to~$g(d_1, \dots, d_k)$, and each term of the form $\mathit{tuple}(t_1, \dots, t_n)$ as $\mathit{tuple}(t_1^I, \dots, t_n^I)$;
    \item $I$ interprets predicate symbols $>, \geq, <, \leq, \neq$ according to the total order on precomputed terms selected above;

    \item $\in^I$ is the set of pairs $(t, s)$ for which the tuple~$t$ belongs to the set $s$,
     and $\notin^I$ is the set of pairs $(t, s)$ for which the tuple $t$ does not belong to~$s$;

    \item $(t_1 + t_2)^I$ is~$\overline{n_1 + n_2}$ if both~$t_1^I$ and~$t_2^I$ are numerals~$\overline{n_1}$ and~$\overline{n_2}$, respectively, and undefined otherwise; and
    \item for a term $t$ of sort set, $\mathit{sum}(t)^I$ is $\widehat{\texttt{sum}}(t^I)$, and $\mathit{count}(t)^I$ is~$\widehat{\texttt{count}}(t^I)$ where $\widehat{\texttt{sum}}(t^I)$ and $\widehat{\texttt{count}}(t^I)$ are defined as follows.
$\widehat{\texttt{count}}(s)$
    is the numeral corresponding to the cardinality of the set~$s$,
    if~$s$ is finite, and~$\mathit{sup}$ otherwise.

$\widehat{\texttt{sum}}(s)$
    is the numeral corresponding to the sum of the weights of all tuples in~$s$,
    if~$s$ contains finitely many tuples with non-zero weights, and~$0$ otherwise.
If~$s$ is empty, then~${\widehat{\texttt{sum}}(s) = 0}$.
The weight of~$\mathit{tuple}(d_1, \dots, d_n)$ is~$m$ if~$d_1$ is a numeral~$\overline{m}$, and it is~$0$ otherwise.\footnote{We define the sum of an infinite set of non-zero weights to be~$0$ for compatibility with \texttt{Abstract Gringo}~\citep{gehakalisc15a}.
Given that our formalism allows for partial functions, a more natural choice would be to leave it undefined.
We prove later that for programs without assignments, our semantics coincides with~\texttt{Abstract Gringo}, so we follow the same convention.}
\end{itemize}
An HT-interpretation~$\tuple{H,I}$ is \emph{standard} if both~$H$ and~$I$ are standard, and a \emph{standard stable model} is a stable model that is standard.
A standard interpretation interprets every precomputed term of~$\sig$ without rigid function symbols as itself.
A precomputed term~$d$ that stands for an element is identified with its name~$d^*$.

\paragraph{Translation.}
The translation from logic programs to first\nobreakdash-order sentences contains axioms that fix the intended meaning of rigid and set functions.
By~$\mathit{RIG}(\Pi)$ we denote the set of sentences of the form~\eqref{eq:axiom.cabalar} for every function symbol~$f\backslash k$ in~$\mathcal{F}_r$.
By~$\mathit{TOT}(\Pi)$ we denote the set of sentences of the form~\eqref{eq:axiom.total} for every function symbol~$f\backslash k$ in~$\mathcal{F}_s$.
By~$\mathit{SET}(\Pi)$ we denote the set containing
all the sentences in~$\mathit{TOT}(\Pi)$ and all sentences of the form
\begin{align}
    &\forall\mathbf{X} \forall T \left(
        \phantom{\neg} T \in s_{E / \mathbf{X}}(\mathbf{X}) \leftrightarrow \mathit{ELM}(T, \mathbf{X})
    \right)
    \label{eq:axiom.set.definition}
    \\
    &\forall \mathbf{X} \forall T \left(\neg T \in s_{E/\mathbf{X}}(\mathbf{X}) \to T \notin s_{E/\mathbf{X}}(\mathbf{X}) \right)
    \label{eq:set.ht.inclusion}
\end{align}
for each function symbol~$s_{E / \mathbf{X}}\backslash k$ in~$\mathcal{F}_s$, where~$E$ is of the form~\eqref{eq:agel:2} and~$\mathit{ELM}(T, \mathbf{X})$ is the formula
\begin{gather*}
    \exists \mathbf{Y}
        \left(
            T = \mathit{tuple}(t_1, \dots, t_k) \wedge A_1 \wedge \dots \wedge A_l
        \right),
\end{gather*}
$\mathbf{Y}$ is the list of all variables occurring in~$E$ that do not belong to~$\mathbf{X}$.
Both~$\mathbf{X}$ and~$\mathbf{Y}$ are lists of variables of the sort program.
These sentences relate function symbols from~$\mathcal{F}_s$ to their meaning in the program.

\begin{proposition}
\label{prop:clingo.sets2}
    If~$\tuple{H,I}$ is a standard HT-interpretation of~$\sigma_0$ that satisfies \mbox{\eqref{eq:axiom.set.definition}--\eqref{eq:set.ht.inclusion}}, then for every tuple~$\mathbf{g}$ of precomputed terms and every term~$t$ of the form~$\mathit{tuple}(\mathbf{d})$ with~$\mathbf{d}$ a tuple of precomputed terms,
    ${I \models t \in s_{E/\mathbf{X}}(\mathbf{g})}$ iff~$I$ satisfies:
    \begin{align}
        \exists \mathbf{Y}
        \left(
            t = \mathit{tuple}(t_1', \dots, t_k') \wedge A_1' \wedge \dots \wedge A_l'
        \right)
        \label{eq:1:prop:clingo.sets2}
    \end{align}
    where~$E$ is an aggregate element of the form~\eqref{eq:agel:2} and~$t_1', \dots, t_k'$ and~$A_1', \dots, A_l'$ are obtained from~$t_1, \dots, t_k$ and~$A_1, \dots, A_l$ by replacing variables in~$\mathbf{X}$ with the corresponding term in~$\mathbf{g}$.
Furthermore, ${H \models t \in s_{E/\mathbf{X}}(\mathbf{g})}$ iff~$\tuple{H,I}$ satisfies~\eqref{eq:1:prop:clingo.sets2}.
\end{proposition}

We now recursively define the translation~$\tau^*_\mathbf{Z}$, where $\mathbf{Z}$ is a list of variables, which is used to keep track of the global variables in the rule being translated:
\begin{enumerate}
    \item for every atomic formula~$A$ occurring outside of an aggregate atom, its translation~$\tau^*_\mathbf{Z}(A)$ is~$A$;
    and for every literal of the form~$\mathit{not}\ \mathit{not}\ A$, its translation is~$\neg\neg A$;
\item for every literal of the form~$\mathit{not}\, (A_1, \dotsc, A_l)$, its translation is
    $\neg\exists\mathbf{Y}(A_1\wedge \dots \wedge A_l)$
    where $\mathbf{Y}$ is the list of variables in $A_1, \dotsc, A_l$ that do not occur in $\mathbf{Z}$; and

    \item for an aggregate atom of the form~${\texttt{\#}\mathit{op}\{E\} \prec u}$, its translation is~${\mathit{op}(s_{E / \mathbf{X}}(\mathbf{X})) \prec u}$ where~$\mathbf{X}$ is the lexicographically ordered list of variables in $\mathbf{Z}$ occurring in~$E$.
\end{enumerate}
For a rule~$R$ of the form~\eqref{eq:rule.expression} with global variables~$\mathbf{Z}$:
\begin{enumerate}
    \item if~$\mathit{Hd}$ is an atom of the form~$p(\mathbf{t})$, then~$\tau^*(R)$ is the universal closure of\footnote{If~$\mathbf{t_1}$ and~$\mathbf{t_2}$ are two lists~$t_{11}, \dotsc, t_{1k}$ and $t_{21}, \dotsc, t_{2k}$ of terms of the same length, then $\mathbf{t_1} = \mathbf{t_2}$ is an abbreviation for the conjunction: $(t_{11} = t_{21}) \wedge \dotsc \wedge (t_{1k} = t_{2k})$.}
    \begin{align*}
        \tau^*_\mathbf{Z}(B_1)\wedge \dots \wedge \tau^*_\mathbf{Z}(B_n) \wedge \mathbf{t} = \mathbf{V} \rightarrow p(\mathbf{V}),
    \end{align*}
    where~$\mathbf{V}$ is a list of distinct fresh variables of the same length as~$\mathbf{t}$;
    \item
    if~$\mathit{Hd}$ is an assignment of the form~$f(\mathbf{t}) \texttt{:=}\, t'$, then~$\tau^*(R)$ is the universal closure of
    \begin{align*}
        \tau^*_\mathbf{Z}(B_1)\wedge \dots \wedge \tau^*_\mathbf{Z}(B_n)  \wedge \mathbf{t} \!=\! \mathbf{V} \wedge t' \!=\! Y \rightarrow f(\mathbf{V}) = Y
    \end{align*}
    where~$\mathbf{V}$ is as above and~$Y$ is a fresh variable;

    \item
    if~$\mathit{Hd}$ is~$\bot$, then~$\tau^*(R)$ is the universal closure~of
    \begin{align*}
        \tau^*_\mathbf{Z}(B_1)\wedge \dots \wedge \tau^*_\mathbf{Z}(B_n) \rightarrow \bot.
    \end{align*}
\end{enumerate}
For a program~$\Pi$, we define~$\tau^*(\Pi)$ as the set of sentences
\begin{gather*}
    \mathit{RIG}(\Pi) \cup \mathit{SET}(\Pi) \cup \{\,\tau^*(R) \mid R \in \Pi\,\}.
\end{gather*}
We say that~$I$ is a \emph{stable model} of a program~$\Pi$ if~$I$ is a standard stable model of~$\tau^*(\Pi)$.
If~$I$ is a standard interpretation, by~$I^\downarrow$ we denote the set of atomic formulas of the forms~$p(\mathbf{t})$ and~${f(\mathbf{t}) = t'}$ satisfied by~$I$ such that~$p/k$ and~$f\backslash k$ respectively are predicate and rigid partial function symbols occurring in the program, $\mathbf{t}$ is a tuple of precomputed terms and~$t'$ is a precomputed term.
If~$I$ is a stable model of~$\Pi$, we say that~$I^\downarrow$ is an \emph{answer set} of~$\Pi$.

\begin{theorem}
\label{thm:regular_programs}
The answer sets of a regular program~$\Pi$ are exactly its stable models as defined by {\rm\texttt{Abstract Gringo}}~\citep{gehakalisc15a}.
\end{theorem}

 \subsection{Choice Rules}
\label{sec:abbreviations}

Choice rules are a convenient way to express non-deterministic behavior in logic programs.
As an example, we can describe the coloring problem as follows:
{\small
\begin{align}
    &\texttt{\small ass(V)\,:=\,\#some\{C:\,color(C)\}\,:-\,vertex(V).}
    \label{eq:choice.rule.assignment.example.some}
    \\
    &\texttt{\small :-\,edge(V1,\,V2),\,ass(V1)=\,ass(V2).}
\end{align}}where~\eqref{eq:choice.rule.assignment.example.some} is a choice rule describing all possible assignments of colors to vertices in a graph.

In our language, we allow two types of choice rules:
\emph{some-choice rules} such as~\eqref{eq:choice.rule.assignment.example.some} allow expressing most of the common patterns of non-deterministic assignments while keeping the assigned function to the left, while \emph{braced-choice rules} introduced next allow a finer control using a syntax that is closer to that of regular ASP.
A \emph{braced-choice rule} is an expression of the form
\begin{align}
l\, \{ \mathit{Hd} : L_1, \dotsc, L_m \}\, u \ruleo B_1, \dots, B_n,
\label{eq:brace.choice.rule.general.form}
\end{align}
where~$\mathit{Hd}$ is an atom or an assignment, and~$l$ and~$u$ are non-negative integers with~$l \leq u$ called \emph{lower} and \emph{upper bounds}, respectively.
If~$m$ is~$0$, we omit the colon and the empty list.
A choice rule of the form~\eqref{eq:brace.choice.rule.general.form} abbreviates the rules
{\thickmuskip=4mu\begin{align*}
    \mathit{Hd} &\ruleo B_1, \dots, B_n,\, not\ not\ \mathit{Hd}',\, L_1, \dotsc, L_m,
    \\
    \bot &\ruleo B_1, \dots, B_n,\, \texttt{\#count}\{\mathit{\mathit{Hd}'': \mathit{Hd}', L_1, \dotsc, L_m}\} < l,
    \\
    \bot &\ruleo B_1, \dots, B_n,\, \texttt{\#count}\{\mathit{\mathit{Hd}'': \mathit{Hd}', L_1, \dotsc, L_m}\} > u,
\end{align*}}where~$\mathit{Hd}'$ and~$\mathit{Hd}''$ are identical to~$\mathit{Hd}$ if~$\mathit{Hd}$ is an atom.
Otherwise, $\mathit{Hd}$ is an assignment of the form~$f(t_1,\dotsc,t_k) \, \texttt{:=}\, t_0$, and $\mathit{Hd}'$ is the atom obtained from~$\mathit{Hd}$ by replacing the assignment operator~$\texttt{:=}$ by the equal symbol~$=$, and~$\mathit{Hd}''$ is the term~$\hat{f}(t_1,\dotsc,t_k,t_0)$ where~$\hat{f}$ is a fresh function constant.
Either bound, or both, can be omitted.
In that case, the corresponding constraint is omitted from the translation.

As an example, we can use the following braced-choice rule to replace~\eqref{eq:choice.rule.assignment.example.some}:
{\small\begin{gather}
    \label{eq:choice.rule.assignment.example}
    \texttt{1\{ass(V)\,:=\,C\,:\ color(C)\}\,:-\, vertex(V).}
\end{gather}}This rule states that~$\mathit{ass}\backslash 1$ is a function that assigns to each vertex~$V$ a color~$C$.
The lower bound of~$1$ states that~$\mathit{ass}\backslash 1$ is a total function.
If omitted, $\mathit{ass}\backslash 1$ would be a partial function and we would have stable models where some vertices are not assigned any color.

\begin{figure*}
\small\begin{flalign*}
&\texttt{posX(I) := \#some\{X: X=0..W-size(I)\} :- area(W,H).}&\\
&\texttt{posY(I) := \#some\{Y: Y=0..H-size(I)\} :- area(W,H).}&\\
&\texttt{:- I1!=I2, posX(I2)\,-\,posX(I1)\,=\,0..size(I1)-1, posY(I2)\,-\,posY(I1)\,=\,0..size(I1)-1.}&\\
&\texttt{:- I1!=I2, posX(I2)\,-\,posX(I1)\,=\,0..size(I1)-1, posY(I2)\,-\,posY(I1)\,+\,size(I2)\,=\,1..size(I1).}&
\end{flalign*}\normalsize
\caption{Program representing the Packing Problem using some-choice rules.}\label{lst:packing}
\end{figure*}
A \emph{some-choice rule} is an expression of the form
\begin{gather*}
    f(\mathbf{t}) \ \texttt{:=}\ \texttt{\#some}\{ t_1,\dotsc, t_k : L_1, \dotsc, L_m \} \ruleo B_1, \dots, B_n,
\end{gather*}
and it abbreviates the braced-choice rule
\begin{align*}
    1 \{ f(\mathbf{t}) \, \texttt{:=}\, t_1 : &L_1, \dotsc, L_m \}  \ruleo B_1, \dots, B_n,\\
    &\texttt{\#count}\{ t_1,\dotsc, t_k : L_1, \dotsc, L_m \} > 0.
\end{align*}
Rules~\eqref{eq:choice.rule.assignment.example.some} and~\eqref{eq:choice.rule.assignment.example} can be used interchangeably in the context of the coloring problem because~$\texttt{color}/1$ has a non-empty extension.
However, in general, these two rules have different semantics.
If~$\texttt{color}/1$ had an empty extension, then rule~\eqref{eq:choice.rule.assignment.example} would be unsatisfiable and we would have no stable model, while rule~\eqref{eq:choice.rule.assignment.example.some} would leave~$\texttt{ass(V)}$ undefined.

As another example, let us consider the Packing Problem~\citep{caiari13a}: \emph{Given a rectangular area of a known dimension and a set of squares, each of which has a known dimension, the problem is to pack all the squares into the rectangular area such that no two squares overlap each other.}
We can represent this problem by the program in Figure~\ref{lst:packing}, where~\texttt{area} encodes the dimensions of the rectangular area, \texttt{size} the size of each square and~\texttt{posX} and~\texttt{posY} the position of each square in the $x$ and~$y$ coordinates, respectively.
The program also uses intervals and subtraction, which \texttt{funasp} supports as \texttt{clingo} does, although they are not part of the language formalized above.
For comparison, the rule in line~3 uses two variables, \texttt{I1} and~\texttt{I2}, to denote the identifiers of the squares.
The regular ASP encoding of this same rule~\citep{caiari13a} uses eight more variables:
{\small
\begin{align*}
    \texttt{:- }&\texttt{I1 != I2, size(I1,D1), size(I2,D2), }
    \\
    &\texttt{pos(I1,X1,Y1), pos(I2,X2,Y2),}
    \\
    &\texttt{W1=X1+D1, H1=Y1+D1,}
    \\
    &\texttt{X2>=X1, X2<W1, Y2>=Y1, Y2<H1.}
\end{align*}}

 \section{Translating into Regular Logic Programs}
\label{sec:translation}

\citet{cabalar11a} showed how logic programs with rigid functions and without aggregates can be translated into regular logic programs.
We show here that this translation can be extended to logic programs with aggregates.
This process can be divided into two steps.
First, we rewrite the logic program into a \emph{plain} logic program.
A logic program is called \emph{plain}\footnote{The notion of plain is an adaptation of a similar notion defined by~\citet{barlee19a} to allow assignments.}
if every occurrence of a rigid partial function symbol~$f\backslash k$ in the program is either in an assignment of the form~${f(\mathbf{t}) \, \texttt{:=}\ t'}$ or in a comparison of the form~${f(\mathbf{t}) = t'}$ where~$\mathbf{t}$ is a list of terms and~$t'$ is a term such that neither contains any rigid function symbol.
Then, a plain program is \emph{flattened}~\citep{naish91a,rouveirol94a} into a regular logic program by replacing every rigid function symbol~$f\backslash k$ by a fresh predicate symbol~$p_f/(k+1)$ and adding \emph{functional constraints}.

Any logic program can be transformed into an equivalent plain logic program.
The following generalization about rigid functions is useful for proving this equivalence.

\begin{proposition}
\label{prop:plattening}
Let~$A(X)$ be an atomic formula in which~$X$ occurs as a subterm, $t$ be a term that does not contain~$X$ and~$G$ be the conjunction of the formulas~\eqref{eq:axiom.cabalar} for every function symbol~$f\backslash k$ occurring in~$t$.
Then the sentence\footnote{For a formula~$F$, by~$\uc F$ we denote the universal closure of~$F$.}
\begin{gather}
G \to\uc(A(t) \leftrightarrow \exists X (A(X) \wedge t = X))
	\label{eq:1:lem:cabalar.unnesting}
\end{gather}
is satisfied by every HT-interpretation.
\end{proposition}
We can use Proposition~\ref{prop:plattening} to turn any logic program into an equivalent plain logic program as follows.

An atomic formula of the form~$t = t'$ is called an~\emph{equation}.
An occurrence of a term of the form~$f(\mathbf{t})$ is \emph{rough} if~$f\backslash k$ is a rigid function symbol and the term is not the left-hand side of an assignment or an equation.
A logic program is plain iff it does not contain any rough occurrences.
Hence, we transform a logic program into an equivalent plain logic program by repeatedly removing one rough occurrence at a time.
We remove a rough occurrence~$f(\mathbf{t})$ by replacing that occurrence by a fresh variable~$X$, and adding the equation~${f(\mathbf{t}) = X}$.
Where the equation is added depends on the context of the rough occurrence and it is defined as follows:
\begin{itemize}
\item if the rough occurrence is in the head of a rule, in an atomic formula in the body of a rule or in the guard of an aggregate atom, then we add the equation to the body;

\item if the rough occurrence is in a literal of the form $\mathit{not}\ \mathit{not}\ A$, then we add the equation to the body preceded by double negation ${\mathit{not}\ \mathit{not}\ f(\mathbf{t}) = X}$;

\item if the rough occurrence is in a literal of the form $\mathit{not}\ (A_1, \dotsc, A_l)$, then we add the equation to the list of negated atomic formulas, that is, we replace the literal by~${\mathit{not}\ (A_1', \dotsc, A_l', f(\mathbf{t}) = X)}$ where~$A_i'$ is either~$A_i$ or the result of replacing the rough occurrence by~$X$ in~$A_i$;

\item if the rough occurrence is in an aggregate element, then we add the equation to the conditions of that element.
\end{itemize}
By~$\mathit{plain}(\Pi)$ we denote the plain logic program obtained from~$\Pi$ by repeatedly removing rough occurrences of rigid function symbols until there are no more rough occurrences.
At each step, the number of rough occurrences is reduced by one, so the process terminates after a finite number of steps.
Since each step adds one variable and one equation, the size of~$\mathit{plain}(\Pi)$ is linear in the size of~$\Pi$.

\begin{theorem}
    \label{thm:plain}
    Programs~$\Pi$ and~$\mathit{plain}(\Pi)$ have the same answer sets.
\end{theorem}

Theorem~\ref{thm:plain} shows that plain logic programs constitute a normal form for logic programs.

Let us now show how to flatten a plain logic program.
Given a plain logic program~$\Pi$, by~$\mathit{flat}(\Pi)$ we denote the regular logic program obtained from~$\Pi$ by replacing every assignment of the form~$f(\mathbf{t}) \, \texttt{:=}\ t'$ and every equation of the form~$f(\mathbf{t}) = t'$ with~$f\backslash k$ a rigid function symbol by an atom of the form~$p_f(\mathbf{t}, t')$ where~$p_f/(k+1)$ is a fresh predicate symbol, and adding the following \emph{functional constraint} for each rigid function symbol~$f\backslash k$ that occurs in~$\Pi$:
\begin{gather}
    \label{eq:functional.constraint}
    \bot \ruleo p_f(\mathbf{X},Y),\ \texttt{\#count}\{ Z : p_f(\mathbf{X}, Z) \} > 1,
\end{gather}
where~$\mathbf{X}$ is a list of distinct variables of length~$k$ and~$Y$ and~$Z$ are distinct variables that do not occur in~$\mathbf{X}$.
For non-plain programs, we define~$\mathit{flat}(\Pi)$ as~$\mathit{flat}(\mathit{plain}(\Pi))$, which is also linear in the size of~$\Pi$.

We now describe the correspondence between the answer sets of a logic program~$\Pi$ and its flattening~$\mathit{flat}(\Pi)$.
If~$\mathcal{I}$ is an answer set of~$\Pi$, by~$\mathit{flat}(\mathcal{I})$ we denote the set obtained from~$\mathcal{I}$ by replacing every atom of the form~${f(\mathbf{t}) = t'}$ by an atom of the form~$p_f(\mathbf{t}, t')$ where~$p_f/(k+1)$ is the predicate symbol corresponding to function symbol~$f\backslash k$.

\begin{theorem}
    \label{thm:flattening}
    The mapping ${\mathcal{I} \mapsto \mathit{flat}(\mathcal{I})}$ is a one-to-one correspondence between the answer sets of~$\Pi$ and~$\mathit{flat}(\Pi)$.
\end{theorem}

\section{Implementation and Evaluation}

\paragraph*{Implementation.}

We implement a solver, called~\texttt{funasp}, that extends the ASP solver~\texttt{clingo}~\citep{gekakasc17a} to support intensional functions as described in Section~\ref{sec:lp}.
Beyond the language formalized above, \texttt{funasp} accepts all constructs of \texttt{clingo}, and intensional functions can be used in any of them, such as other aggregates or optimization statements.
Our implementation is built on top of version~6 of the ASP solver~\texttt{clingo}\footnote{Available at \url{https://github.com/potassco/clingo/tree/wip-20}.} using its Python API.
The implementation first walks the abstract syntax tree of the input program rewriting the abbreviations described in Section~\ref{sec:abbreviations} and recoding the rigid partial functions.
Then, it applies the translation described in Section~\ref{sec:translation} to obtain a regular logic program, which is then passed to \texttt{clingo} for solving.
The output of \texttt{clingo} is then post-processed to obtain the answer sets of the original program.
The implementation is publicly available at \url{https://github.com/krr-uno/funasp} under the MIT License.
\begin{table}[t]
\centering\footnotesize
\begin{tabular}{p{2.12cm}cccc}
\toprule
& \texttt{\footnotesize funasp} & \texttt{\footnotesize clingof} & \texttt{\footnotesize ASPMT} & \texttt{\footnotesize fasp}
\\[2pt]
\midrule
Variables & \checkmark & \checkmark & \checkmark &
\\
\hline
Nonmonot. func. & \checkmark &  \checkmark &  \checkmark  &
\\
\hline
Non-tight progr. & \checkmark & \checkmark  &  & \checkmark
\\
\hline
Intel. Grounding & \checkmark & \checkmark &  &
\\
\hline
Partial functions & \checkmark &  \checkmark &   &
\\
\hline
Aggregates & \checkmark & \checkmark &  &
\\
\hline
Nested functions & \checkmark &  &  &
\\
\hline
Arbitrary values & \checkmark &  &  &
\\
\hline
Backend & \texttt{\footnotesize clingo} & --- & \texttt{\footnotesize z3} & \texttt{\footnotesize csp}
\\
\bottomrule
\end{tabular}\caption{Comparison of \texttt{funasp} with other systems that support non-Herbrand functions.
\texttt{funasp}, \texttt{ASPMT}, and \texttt{fasp} are implemented by translating into different backends, while \texttt{clingof} is implemented as a fork of~\texttt{clingo} version~3.}\label{tab:comparison}\end{table}
There are three systems that are based on extensions of ASP with non-Herbrand functions: \texttt{fasp}~\citep{linwan08a}, \texttt{clingof}~\citep{balduccini13a}, and \texttt{ASPMT}~\citep{barlee13a}.
Although the theoretical underpinnings of these systems are closely related to our approach, as shown in Section~\ref{sec:related}, the systems themselves target different goals.
These three systems focus on using non-Herbrand functions to represent large numerical domains and exploit the functional nature of the representations to improve the performance of the solver, similar to Constraint ASP~\citep{lierler14a}.
However, none of these systems supports the use of nested functions or allows their values to be arbitrary terms.
\texttt{ASPMT} and~\texttt{fasp} have some extra limitations, such as not supporting intelligent grounding, aggregates or partial functions.
\texttt{fasp} does not support the use of variables and~\texttt{ASPMT} only supports tight programs.
Table~\ref{tab:comparison} summarizes the main features of these systems.

\paragraph{Experimental Evaluation.}
Since the systems based on non-Herbrand functions do not support the same features, they cannot represent the same problems.
Thus, to evaluate the performance of \texttt{funasp}, we compare it with \texttt{clingo} on a set of benchmarks from the 2011 and 2014 ASP competitions~\citep{caiari13a,cagemari15a} using the original encodings for \texttt{clingo} and rewriting those encodings to use intensional functions for \texttt{funasp}.
We select nine problems that have predicates that represent functions and we run 20 instances for each problem.
The following table reports the average time taken by \texttt{funasp} and \texttt{clingo} to solve these instances, as well as the number of timeouts.
\begin{table}[h]
{\footnotesize\begin{tabular}{p{2.35cm}r@{.}lcr@{.}lc}
\toprule
 & \multicolumn{3}{c}{\texttt{clingo}} & \multicolumn{3}{c}{\texttt{funasp}} \\
 & \multicolumn{2}{c}{time} & \multicolumn{1}{c}{timeout} & \multicolumn{2}{c}{time} & \multicolumn{1}{c}{timeout}
\\
\midrule
Disj. Scheduling & 480 & 89 & 16 & \textbf{369} & \textbf{15} & \textbf{11} \\
Graceful Graphs & \textbf{340} & \textbf{04} & \phantom{0}\textbf{9} & 353 & 53 & 10 \\
Graph Colouring & 356 & 27 & 10 & \textbf{352} & \textbf{18} & 10 \\
Incr. Scheduling & 577 & 04 & 19 & \textbf{576} & \textbf{49} & 19 \\
Ricochet Robots & \textbf{0} & \textbf{04} & \phantom{0}0 & 0 & 09 & \phantom{0}0 \\
Solitaire & 148 & 96 & \phantom{0}3 & \textbf{109} & \textbf{48} & \phantom{0}3 \\
Stable Marriage & \textbf{36} & \textbf{22} & \phantom{0}0 & 40 & 28 & \phantom{0}0 \\
Visit All & 371 & 63 & \phantom{0}9 & \textbf{335} & \textbf{89} & \phantom{0}\textbf{8} \\
Weighted Seq. & 185 & 21 & \phantom{0}4 & \textbf{60} & \textbf{22} & \phantom{0}\textbf{0} \\
\midrule
\textbf{Total} & 277 & 37 & 70 & \textbf{244} & \textbf{15} & \textbf{61} \\
\bottomrule
\end{tabular}}
\end{table}
We ran our experiments on an Intel Core i7-7700T CPU@2.90GHz with 32GB of RAM and a timeout of 600s, which is counted as 600s in the averages.
On these benchmarks, \texttt{funasp} solves 9 more instances and is on average 12\% faster than \texttt{clingo}.
Since \texttt{funasp} uses \texttt{clingo} for solving, the latter is faster on the encodings produced by \texttt{funasp} than on the original ones, likely due to the functional constraints~\eqref{eq:functional.constraint}.

\section{Conclusions} 
We have introduced a free-logic version of Quantified Here-and-There that generalizes several existing approaches to ASP with non-Herbrand functions and also covers aggregates.
We used it to define an extension of ASP with user-defined functions that conservatively extends \texttt{Abstract Gringo}, showed how to translate this language into regular ASP, and implemented it in a new system on top of \texttt{clingo}.
This function-based representation does not increase the expressive power of ASP, but makes functional dependencies explicit and, on our benchmarks, it does not come with a performance penalty.
As future work, we plan to exploit the functional representation to improve solving on large domains, as done by~\citet{linwan08a,balduccini13a,barlee13a}.

\ifnum\VERSION=2
\setcounter{page}{0}
\else

\fi
\ifnum\SUPPLEMENTARY=1
\onecolumn

\ifnum\VERSION=2
\makeatletter
\let\c@aaai@eqfn\relax
\let\c@aaai@corrfn\relax
\let\titlearea\relax
\let\actualheight\relax
\let\@title\@TITLE
\let\@maketitle\@MAKETITLE

\def\maketitle{\par \begingroup \def\thefootnote{\fnsymbol{footnote}}
    \@maketitle
\long\def\@footnotetext##1{\insert\aaai@thanksins{\protect\footnotesize\interlinepenalty\interfootnotelinepenalty
        \splittopskip\footnotesep\splitmaxdepth\dp\strutbox
        \floatingpenalty\@MM\hsize\columnwidth\@parboxrestore
        \protected@edef\@currentlabel{\csname p@footnote\endcsname\@thefnmark}\color@begingroup
          \@makefntext{\rule\z@\footnotesep\ignorespaces##1\@finalstrut\strutbox}\color@endgroup}}\@thanks \endgroup \if T\copyright@on\insert\aaai@copyrightins{\noindent\footnotesize\copyright@text}\fi \setcounter{footnote}{0}\let\maketitle\relax \let\@maketitle\relax \gdef\@thanks{}\gdef\@author{}\gdef\@title{}\let\thanks\relax }\long\gdef\affiliations #1{ \def \aaai@affiliations{\if T\showauthors@on#1\fi}}\makeatother
\maketitle
\else\fi

\appendix
\pagestyle{plain}
\section{Many-sorted First-Order Logic with Partial Functions} \label{ssec:theories}

A \emph{(many-sorted) signature} consists of symbols of three
kinds---\emph{sorts}, \emph{function constants}, and
\emph{predicate constants}.  A reflexive and transitive \emph{subsort}
relation~$\preceq$  is defined on the set of sorts.
A tuple $s_1,\dots,s_n$ ($n\geq 0$) of \emph{argument sorts} is assigned
to every function constant and to every predicate constant; in addition, a
\emph{value sort} is assigned to every function constant.
Function constants with $n=0$ are called \emph{object constants}.

We assume that for every sort, an infinite sequence of \emph{object
  variables} of that sort is chosen.  \emph{Terms} over a
signature~$\sigma$ are defined recursively:
\begin{itemize}
\item
  object constants and object variables of a sort~$s$ are terms of sort~$s$;
\item
  if~$f$ is a function constant with argument sorts $s_1,\dots,s_n$
  ($n>0$) and value sort~$s$, and $t_1,\dots,t_n$ are terms
  such that the sort of $t_i$ is a subsort of~$s_i$ ($i=1,\dots,n$), then
  $f(t_1,\dots,t_n)$ is a term of sort~$s$.
\end{itemize}
The sort of a term~$t$ will be denoted by sort$(t)$.
\emph{Atomic formulas} over~$\sigma$ are
\begin{itemize}
\item
  expressions of the form $p(t_1,\dots,t_n)$, where~$p$ is a predicate
  constant with argument sorts~$s_1,\dots,s_n$, and $t_1,\dots,t_n$ are
  terms such that sort$(t_i)\preceq s_i$, and
\item
  expressions of the form $t_1=t_2$, where $t_1$ and~$t_2$ are terms.
\end{itemize}
\emph{Formulas} over~$\sigma$ are formed from atomic formulas
and the 0-place connective~$\bot$ (falsity) using the binary
connectives $\land$, $\lor$, $\to$ and the quantifiers $\forall$, $\exists$.
The other connectives are treated as abbreviations: $\neg F$ stands for
$F\to\bot$ and $F\lrar G$ stands for $(F\to G)\land (G\to F)$.

A \emph{sentence} is a formula without free variables.
A \emph{theory} over~$\sigma$ is a set~$\Gamma$ of sentences over~$\sigma$.

Interpretation are defined as in many-sorted first-order logic, but allowing function symbols to be mapped to partial functions.
Formally, an \emph{interpretation}~$I$ of a signature~$\sigma$ assigns
\begin{itemize}
  \item
  a non-empty \emph{domain} $|I|^s$ to every sort~$s$ of~$\sigma$, so that
  $|I|^{s_1}\subseteq |I|^{s_2}$ whenever~$s_1\preceq s_2$,
  \item
a partial function~$f^I$ from $|I|^{s_1}\times\cdots\times|I|^{s_n}$ to $|I|^s$ to
every function constant~$f$ with argument sorts $s_1,\dots,s_n$
\hbox{($n\geq 0$)} and value sort~$s$, and
\item a subset~$p^I$ of
$|I|^{s_1}\times\cdots\times|I|^{s_n}$ to every predicate constant~$p$
with argument sorts $s_1,\dots,s_n$.
\end{itemize}
This interpretation is extended to terms recursively as follows:
\begin{itemize}
  \item $f(t_1,\dots,t_k)^I$ is~$f^I(t_1^I,\dots,t_k^I)$ if every $t_i^I$ is defined with~${1 \leq i \leq k}$ and $f^I(t_1^I,\dots,t_k^I)$ is defined; and
  \item $f(t_1,\dots,t_k)^I$ is undefined otherwise.
\end{itemize}

The satisfaction relation~$\models$ between an interpretation of~$\sigma$ and a sentence over~$\sigma^I$ are defined recursively, in the usual
way \citep[Section~1.2.2]{limopl08a,fanlif23b} but for the case of atomic formulas, where we need to take into account that some terms may be undefined.
If~$I$ is an interpretation of a signature~$\sigma$ then
by~$\sigma^I$ we denote the signature
obtained from~$\sigma$ by adding, for every element $d$ of a domain $|I|^s$,
its \emph{name} $d_s^*$ as an object constant of sort~$s$.  The
interpretation~$I$ is extended to $\sigma^I$ by defining $(d_s^*)^I=d$.
We will drop the subscript~$s$ in~$d^*_s$ when it is clear from context.
We now define the satisfaction relation~$\modelsp$ for formulas over~$\sigma^I$ and interpretations of~$\sigma$ as follows:
\begin{itemize}
  \item $I \modelsp p(t_1,\dots,t_k)$ if $t_i^I$ is defined for all~$i \in \{1,\dotsc, k\}$ and~$(t_1^I,\dots,t_k^I) \in p^I$;
  \item $I \modelsp t_1 = t_2$ if $t_1^I$ and~$t_2^I$ are defined and are the same;
  \item $I \modelsp F \land G$  if $I \modelsp F$ and $I \modelsp G$;
  \item $I \modelsp F \lor G$  if $I \modelsp F$ or $I \modelsp G$;
  \item $I \modelsp F \rightarrow G$  if  $I \not\modelsp F$ or $I \modelsp G$;
  \item $I \modelsp \forall X\, F(X)^I$ if~$I \modelsp F(d^*)$ for all~$d \in |I|^s$, where \textit{s} is the sort of \textit{X};
  \item $I \modelsp \exists X\, F(X)^I$ if~$I \modelsp F(d^*)$ for some~$d \in |I|^s$, where \textit{s} is the sort of \textit{X};
\end{itemize}

 \section{Other Language Abbreviations}

Another common pattern in the language of ASP with functions is to define a function with the result of an aggregate operation.
This can be naturally expressed using an \emph{aggregate assignment rule} of the form
\begin{gather*}
    f(\mathbf{t}) \ \texttt{:=}\ \texttt{\#}\mathit{op}\{E\} \ruleo B_1, \dots, B_n,
\end{gather*}
where~$E$ is an aggregate element and~$\mathit{op}$ is an operation name (either~$\texttt{sum}$ or~$\texttt{count}$), and it is understood as an abbreviation for the normal rule
\begin{gather*}
    f(\mathbf{t}) \ \texttt{:=}\ X \ruleo B_1, \dots, B_n,\, \texttt{\#}\mathit{op}\{E\} = X.
\end{gather*}
where~$X$ is a fresh variable.
For example, we can use an aggregate assignment to define the total tax revenue of a country as the sum of the tax revenues of its residents as follows~\cite{cafascwa26a}:
\begin{align*}
    \texttt{\small tax(C)\,:=\,\#sum\{tax(P),P: resident}\texttt{(P,C)\}\,:- } \texttt{\small country(C).}
\end{align*}
 \section{Some Properties of Quantified Here-and-There with Partial Functions}
\label{subsec:helpful-lemmas}

In this section we present some useful properties of the quantified here-and-there logic with partial functions.

As usual in Quantified Here-and-There (without partial functions), the following properties are satisfied by all HT-interpretations:
\begin{proposition}\label{prop:persistence}
$\tuple{H, I} \modelsht F$ implies $I \modelsp F$,\\ and
$\tuple{H, I} \modelsht \neg F$ iff $I \not\modelsp F$.
\end{proposition}

\begin{proof}
We prove the first part by induction on the size of~$F$.
If~$F$ is an atomic formula or a formula of the form~$F_1 \to F_2$, then the result follows immediately from the definition of satisfaction.
If~$F$ is of the form~$F_1 \wedge F_2$ or~$F_1 \vee F_2$, then the result follows from the definition of satisfaction and the induction hypothesis applied to~$F_1$ and~$F_2$.
If~$F$ is of the form~$\forall X\, G(X)$ or~$\exists X\, G(X)$, recall that~$H$ and~$I$ have the same domains and interpret every name~$d^*$ as~$d$.
Then, $\tuple{H,I} \modelsht \forall X\, G(X)$ (resp.~$\exists X\, G(X)$) iff~$\tuple{H,I} \modelsht G(d^*)$ for every (resp.~some) element~$d$ of the domain of the sort of~$X$.
By the induction hypothesis applied to~$G(d^*)$, which has smaller size than~$F$, this implies~$I \modelsp G(d^*)$ for every (resp.~some) such~$d$, that is, $I \modelsp F$.
For the second part, by definition, we have:
\begin{align*}
  \tuple{H, I} \modelsht \neg F
  & \text{ iff } \tuple{H, I} \modelsht F \rightarrow \bot \\
  & \text{ iff } I \modelsp F \rightarrow \bot \text{ and either } \tuple{H, I} \not\modelsht F \text{ or } \tuple{H, I} \modelsht \bot \\
  & \text{ iff } I \not\modelsp F \text{ and } \tuple{H, I} \not\modelsht F
\end{align*}
By the first part, the latter is equivalent to $I \not\modelsp F$.
\end{proof}

\begin{lemma}\label{lem:ht.equal.worlds}
For every interpretation~$I$ and every sentence~$F$ over~$\sigma^I$, $\tuple{I,I} \modelsht F$ iff~$I \modelsp F$.
\end{lemma}

\begin{proof}
Note first that~$\tuple{I,I}$ is an HT-interpretation, because~$\lesseq$ is reflexive.
The proof is by induction on~$F$.
For atomic formulas, conjunctions, disjunctions and quantifiers, the result follows immediately from the definitions of satisfaction and the induction hypothesis, because the domains of both worlds are those of~$I$.
For an implication~$F_1 \to F_2$, $\tuple{I,I} \modelsht F_1 \to F_2$ iff~$I \modelsp F_1 \to F_2$ and either~$\tuple{I,I} \not\modelsht F_1$ or~$\tuple{I,I} \modelsht F_2$.
By the induction hypothesis, the second condition is equivalent to~$I \modelsp F_1 \to F_2$, so the conjunction of both conditions is equivalent to~$I \modelsp F_1 \to F_2$.
\end{proof}

\begin{lemma}
  \label{lem:ht-biconditional}
  $\langle H, I\rangle\modelsht F \lrar G$ iff both $I \modelsp F \lrar G$ and
  \\$\langle H, I\rangle \modelsht F$ iff $\langle H, I \rangle \modelsht G$.
\end{lemma}

\begin{proof}
  $$\tuple{H, I} \modelsht (F \leftrightarrow G)$$
  is equivalent to
  \begin{align*}
    \tuple{H, I} \modelsht (F \rightarrow G) \text{ and } \tuple{H, I} \modelsht (G \rightarrow F)
  \end{align*}
  which, in turn, is equivalent to
  \begin{itemize}
    \item $I \modelsp (F \rightarrow G) \text{ and either } \tuple{H, I} \not\modelsht F \text{ or } \tuple{H, I} \modelsht G$, and
    \item $I \modelsp (G \rightarrow F) \text{ and either } \tuple{H, I} \not\modelsht G \text{ or } \tuple{H, I} \modelsht F$.
  \end{itemize}
  The latter can be rewritten as
  \begin{itemize}
    \item $I \modelsp (F \leftrightarrow G)$, and
    \item $\tuple{H, I} \modelsht G \text{ if } \tuple{H, I} \modelsht F$, and
    \item $\tuple{H, I} \modelsht F \text{ if } \tuple{H, I} \modelsht G$,
  \end{itemize}
  which is equivalent to the statement of the lemma.
\end{proof}

\begin{proposition}
    \label{prop:some.properties}
    Let~$f\backslash k$ be a function constant and~$\mathbf{t}$ be a tuple of ground terms of length~$k$.
    The following properties hold:
    \begin{itemize}
    \item $\tuple{H,I}$ satisfies~$f(\mathbf{t}) = f(\mathbf{t})$ iff~$f^H(\mathbf{t}^H)$ and~$f^I(\mathbf{t}^I)$ are both defined.
\item $\tuple{H,I}$ satisfies~$\exists X (X = f(\mathbf{t}))$ iff~$f^H(\mathbf{t}^H)$ and~$f^I(\mathbf{t}^I)$ are both defined and equal.
    \end{itemize}
\end{proposition}

\begin{proof}
For the first item, $\tuple{H, I}$ satisfies~$f(\mathbf{t}) = f(\mathbf{t})$ iff
\begin{align*}
H \modelsp f(\mathbf{t}) = f(\mathbf{t}) \text{ and } I \modelsp f(\mathbf{t}) = f(\mathbf{t})
\end{align*}
which is equivalent to say that both~$f^H(\mathbf{t}^H)$ and~$f^I(\mathbf{t}^I)$ are defined.
Note that the definedness of~$f^I(\mathbf{t}^I)$ does not follow from that of~$f^H(\mathbf{t}^H)$, because~$\mathbf{t}^H$ and~$\mathbf{t}^I$ may differ.
\\[5pt]
For the proof of the second item, $\tuple{H, I}$ satisfies~$\exists X (X = f(\mathbf{t}))$ iff, there is some domain element~$d$ of the sort of~$X$ such that
\begin{align*}
& \phantom{ iff } \tuple{H, I} \modelsht d^* = f(t)\\
& \text{ iff } H \modelsp d^* = f(t) \text{ and } I \modelsp d^* = f(t) \\
& \text{ iff both } f^H(t^H) \text{ and } f^I(t^I) \text{ are defined and equal to } d^*. \qedhere
\end{align*}
\end{proof} \section{Proof of Theorem~\ref{thm:related}}

In this section, we compare our language with other approaches that allow non-Herbrand functions in ASP~\citep{peaval08a,linwan08a,cabalar11a,balduccini13a,barlee19a}.
These approaches can be classified into three groups depending on the type of functions they allow for: \emph{denoting functions}, \emph{partial functions} and \emph{total functions}.

\paragraph{Approaches with denoting functions.}

In Quantified Here-and-There (QHT; \citealt{peaval08a}), all functions denote a domain element for every combination of arguments, and that domain element is the same across~$H$ and~$I$.
Formally, we say that a function constant~$f\backslash k$ is \emph{denoting} with respect to an HT\nobreakdash-interpretation~$\tuple{H,I}$ if $f\backslash k$ is total w.r.t.\ both~$H$ and~$I$ and, for every list of domain elements~$d_1,\dotsc,d_k$ of appropriate lengths and sorts, $f^H(d_1,\dotsc,d_k)$ is the same as~$f^I(d_1,\dotsc,d_k)$.
We define a QHT\nobreakdash-interpretation as an HT\nobreakdash-interpretation~$\tuple{H,I}$ where every function constant is denoting with respect to it.
\citet{linwan08a} also defined a semantics for logic programs with denoting functions, but using a grounding-and-reduct style instead.
\citet[Theorem~3]{cabalar11a} showed that the answer sets of a program in the sense of~\citet{linwan08a} correspond to the equilibrium models, in the semantics by~\citet{cabalar11a} discussed below, of a translation~$\hat{\Pi}$ of the program that adds sort predicates and choice rules making every function total.
These choice rules are satisfied exactly when each function has a defined value that is the same in both worlds~\citep[Lemma~2]{cabalar11a}, that is, when every function is denoting.
This is because, in the semantics by~\citet{cabalar11a}, a function that is defined in the here world has the same value in the there world, so a function that is total in both worlds is denoting.
Neither~\citet{peaval08a} nor~\citet{linwan08a} distinguish between intensional and extensional predicates: all predicates are minimized.
Hence, for this comparison, we assume that all predicate symbols are intensional; whether function symbols are intensional does not matter, because they are denoting.
The functions that~\citet{linwan08a} call pre-interpreted correspond to extensional functions, and their sorts are finite sets of constants.
We say that a total model~$I$ of a set~$\Gamma$ of sentences is a \emph{PVLW\nobreakdash-stable model} if there is no QHT\nobreakdash-interpretation~$\tuple{H, I}$ such that $H \less I$ and~$\tuple{H,I} \modelsht \Gamma$.
A total interpretation~$I$ is a PVLW\nobreakdash-stable model of~$\Gamma$ iff~$\tuple{I,I}$ is an equilibrium model of~$\Gamma$ as defined by~\citet{peaval08a}.
The semantics by~\citet{linwan08a} is only defined for normal logic programs with functions and finite type definitions, which~\citet{cabalar11a} calls FASP programs.
For such a program~$\Pi$, by~\citet[Theorem~3]{cabalar11a}, the answer sets of~$\Pi$ as defined by~\citet{linwan08a} correspond to the equilibrium models of~$\hat{\Pi}$ in the semantics by~\citet{cabalar11a}.
Every rigid HT\nobreakdash-interpretation (defined below) that satisfies~$\hat{\Pi}$ satisfies its choice rules and, thus, is a QHT\nobreakdash-interpretation~\citep[Lemma~2]{cabalar11a}, so these equilibrium models are the PVLW\nobreakdash-stable models of~$\hat{\Pi}$.

We can characterize the set of interpretations such that function constant~$f\backslash k$ is denoting with respect to, by adding an axiom of the form
\begin{align}
    \tag{\ref{eq:axiom.denoting}}
    \forall \mathbf{X} \exists Y (f(\mathbf{X}) = Y)
\end{align}
where~$\mathbf{X} = X_1, \ldots, X_k$ is a list of distinct variables of appropriate sorts and~$Y$ is a variable of the value sort of~$f\backslash k$ different from the ones in~$\mathbf{X}$.
By~$\mathit{DEN}$ we denote the set of all axioms~\eqref{eq:axiom.denoting} for every function constant~$f\backslash k$ of the signature.

\begin{proposition}
    \label{thm:QHT-SM}
    An interpretation~$I$ is a PVLW\nobreakdash-stable model of~$\Gamma$ iff~$I$ is a stable model of~$\Gamma \cup \mathit{DEN}$.
\end{proposition}

\paragraph{Approaches with partial functions.}

\citeauthor{cabalar11a}'s semantics was originally defined in terms of the Quantified equilibrium Logic with Evaluable Functions~\citep{cabalar11a} and later reformulated in terms of the Free Logic of Quantified HT~\citep[Theorems~1 and~2]{cafapeva14a}.
The original definition fixes the domain to the Herbrand universe of a set of constructors, which are interpreted as themselves, and only allows the remaining (evaluable) functions to be partial and to vary between~$H$ and~$I$.
The reformulation by~\citet{cafapeva14a} allows an arbitrary domain and drops the distinction between constructors and evaluable functions.
In both cases, all predicates are minimized.
Hence, for this comparison, we assume that all predicate symbols are intensional.
For the reformulation, we also assume that all function symbols are intensional.
For the original definition, we assume that evaluable functions are intensional, that constructors are extensional, and that the domain is the Herbrand universe of the constructors, which are interpreted as themselves.
\citet{balduccini13a} also defined a semantics for logic programs with partial functions, but using a grounding-and-reduct style instead.
\citet[Theorem~9]{barlee13b} showed that the semantics by~\citet{balduccini13a} is a special case of the one by~\citet{cabalar11a}.
The definition given by~\citet{cabalar11a} differs from the one in Section~\ref{sec:ht} in that the ordered relation, ${f \preceq g}$ is defined as follows:
\begin{gather*}
\text{if $f(d_1, ..., d_k)$ is defined, then $f(d_1, ..., d_k)$ is the same as $g(d_1, ..., d_k)$.}
\end{gather*}
This can be captured in our framework by enforcing function constants to have the same value in both here and there when defined in the here world.
Formally,
a function constant~$f\backslash k$ is \emph{rigid} w.r.t. an HT\nobreakdash-interpretation~$\tuple{H,I}$ if $f^H(d_1,\dotsc,d_k)$ being defined implies that ${f^H(d_1,\dotsc,d_k)}$ is the same as~${f^I(d_1,\dotsc,d_k)}$ for any list of domain elements~$d_1,\dotsc,d_k$ of appropriate lengths and sorts.
An HT\nobreakdash-interpretation is said to be \emph{rigid} if every function constant is rigid with respect to it.
A model~$I$ of a set~$\Gamma$ of sentences is a \emph{CB\nobreakdash-stable model} if there is no rigid HT\nobreakdash-interpretation~$\tuple{H, I}$ such that $H \less I$ and~$\tuple{H,I} \modelsht \Gamma$.
Under the assumptions above, CB\nobreakdash-stable models coincide with the stable models as defined by~\citet{cabalar11a}.
For ground programs without strong negation,
\citet[Theorem~9]{barlee13b} showed that they also coincide with the answer sets as defined by~\citet{balduccini13a}.
\citet[Theorem~10]{barlee13b} extended this to programs with strong negation by eliminating it.

We can characterize the set of interpretations such that function constant~$f\backslash k$ is rigid with respect to, by adding an axiom of the form
\begin{align}
    \tag{\ref{eq:axiom.cabalar}}
    \forall \mathbf{X} (f(\mathbf{X}) = f(\mathbf{X}) &\to \exists Y (f(\mathbf{X}) = Y))
\end{align}
where~$\mathbf{X}$ is a list $X_1, \ldots, X_k$ of distinct variables of appropriate sorts and~$Y$ is a variable of the value sort of~$f\backslash k$ different from the ones in~$\mathbf{X}$.
By~$\mathit{RIG}$ we denote the set of all axioms~\eqref{eq:axiom.cabalar} for every function constant~$f\backslash k$ of the signature.

\begin{proposition}
    \label{thm:CAB-SM}
    An interpretation~$I$ is a CB\nobreakdash-stable model of~$\Gamma$ iff~$I$ is a stable model of~$\Gamma \cup \mathit{RIG}$.
\end{proposition}

\paragraph{Total functions.}

\citeauthor{barlee19a}'s semantics (BL semantics) was originally defined in terms of the SM operator~\citep{barlee12a,barlee19a} and later reformulated using HT\nobreakdash-interpretations~\citep[Theorem~4]{barlee13b}.
Both definitions are relative to a list~$\mathbf{c}$ of intensional predicate and function constants: the here world must agree with the there world on all constants not in~$\mathbf{c}$, and the extension of each predicate in~$\mathbf{c}$ can only shrink.
This is our ordering~$H \less I$ restricted to total interpretations, with~$\mathbf{c}$ the list of constants in~$\mathcal{P} \cup \mathcal{F}$, so no assumption on intensional and extensional symbols is needed for this comparison.
It is easy to see that this later reformulation can be captured in our framework by restricting our attention to total interpretations.
A total model~$I$ of a set~$\Gamma$ of sentences is a \emph{BL\nobreakdash-stable model} if there is no total interpretation~$H$ such that~$H \less I$ and~$\tuple{H,I} \modelsht \Gamma$.
This definition is analogous to the definition of stable model in Section~\ref{sec:ht}, with the additional restriction that both~$I$ and~$H$ are total interpretations.
Note however that the HT\nobreakdash-interpretation~$\tuple{H,I}$ used in the minimality condition is also required to be total in the here world, and therefore BL\nobreakdash-stable models are not just stable models that are total interpretations.
For example, the sentence
\begin{gather}
    x = x \to x = 1
    \label{eq:example.lee.total.sm}
\end{gather}
where~$x$ is an function constant of arity~$0$, has a unique BL-stable model~$I$, which interprets~$x$ as~$1$, because there is no total interpretation~$H$ that maps~$x$ to an element different from~$1$ such that~$\tuple{H,I}$ satisfies~\eqref{eq:example.lee.total.sm}.
However, sentence~\eqref{eq:example.lee.total.sm} has a unique stable model~$I$ and it leaves~$x$ undefined.
Hence, sentence~\eqref{eq:example.lee.total.sm} has no stable model that is total.

We can characterize the set of interpretations such that function constant~$f\backslash k$ is total with respect to, by adding an axiom of the form
\begin{align}
    \tag{\ref{eq:axiom.total}}
    \forall \mathbf{X} (f(\mathbf{X}) = f(\mathbf{X}) )
\end{align}
where~$\mathbf{X}$ is a list~$X_1, \ldots, X_k$ of variables of appropriate sorts.
By~$\mathit{TOT}$ we denote the set of all axioms~\eqref{eq:axiom.total} for every function constant~$f\backslash k$ of the signature.

\begin{proposition}
    \label{thm:BL-SM}
    An interpretation~$I$ is a BL\nobreakdash-stable model of~$\Gamma$ iff~$I$ is a stable model of~$\Gamma \cup \mathit{TOT}$.
\end{proposition}

\noindent
Propositions~\ref{thm:QHT-SM}-\ref{thm:BL-SM} show that the semantics of QHT, \citet{linwan08a}, \citet{cabalar11a}, \citet{balduccini13a} and \citet{barlee19a} can be captured in our framework by adding appropriate axioms to the theories.
Besides the theoretical interest of showing that these semantics can be captured in a common framework, these results are important for the  Section~\ref{sec:lp}, where each type of function is used to capture a different aspect of the semantics of our logic programming language, denoting functions are used for Herbrand style constructors, partial functions are used for user defined functions and total functions are used for representing aggregates.

\subsection{Proof of Propositions~\ref{thm:QHT-SM}-\ref{thm:BL-SM}}

\begin{lemma}
    \label{lem:denoting.classical}
    A function constant~$f\backslash k$ is total with respect to an interpretation~$I$ iff~$I$ satisfies~\eqref{eq:axiom.denoting}.
\end{lemma}

\begin{proof}
    We start by showing that if~$f\backslash k$ is total with respect to~$I$, then~$I$ satisfies~\eqref{eq:axiom.denoting}.
Assume that~$f\backslash k$ is total with respect to~$I$.
We need to show that~$I \models \forall \mathbf{X}\exists Y (f(\mathbf{X}) = Y)$.
Let~$\mathbf{d}$ be an arbitrary list of domain elements of appropriate sorts.
Since~$f\backslash k$ is total with respect to~$I$, we have that~$f^I(\mathbf{d})$ is defined, and therefore, we can take~$Y$ to be~$f^I(\mathbf{d})$ and~${I \models \exists Y (f(\mathbf{d}^*) = Y)}$.
Since~$\mathbf{d}$ is an arbitrary list of domain elements, we conclude that~$I \models \forall \mathbf{X}\exists Y (f(\mathbf{X}) = Y)$.
    \\[5pt]
Now we show that if~$I$ satisfies~\eqref{eq:axiom.denoting}, then~$f\backslash k$ is total with respect to~$I$.
Assume that~$I$ satisfies~\eqref{eq:axiom.denoting} and let~$\mathbf{d}$ be a list of domain elements of appropriate sorts.
Since~$I$ satisfies~\eqref{eq:axiom.denoting}, it follows that~$I \models \exists Y (f(\mathbf{d}^*) = Y)$, and therefore, there is a domain element~$e$ such that~$I \models f(\mathbf{d}^*) = e$, and therefore, $f^I(\mathbf{d}) = e$, and thus, $f\backslash k$ is total with respect to $I$.
\end{proof}

\begin{lemma}
    \label{lem:denoting.ht}
    A function constant~$f\backslash k$ is denoting with respect to an HT-interpretation~$\tuple{H,I}$ iff~$\tuple{H,I}$ satisfies~\eqref{eq:axiom.denoting}.
\end{lemma}

\begin{proof}
    We start by showing that if~$f\backslash k$ is denoting with respect to~$\tuple{H,I}$, then~$\tuple{H,I}$ satisfies~\eqref{eq:axiom.denoting}.
Assume that~$f\backslash k$ is denoting with respect to~$\tuple{H,I}$.
We need to show that~$\tuple{H,I} \modelsht \forall \mathbf{X}\exists Y (f(\mathbf{X}) = Y)$.
Let~$\mathbf{d}$ be an arbitrary list of domain elements of appropriate sorts.
Since~$f\backslash k$ is denoting with respect to~$\tuple{H,I}$, we have that~$f^I(\mathbf{d}) = f^H(\mathbf{d})$ is defined, and therefore, we can take~$Y$ to be~$f^I(\mathbf{d})$ and~$\tuple{H,I} \modelsht \exists Y (f(\mathbf{d}^*) = Y)$.
Since~$\mathbf{d}$ is an arbitrary list of domain elements, we conclude that~$\tuple{H,I} \modelsht \forall \mathbf{X}\exists Y (f(\mathbf{X}) = Y)$.
    \\[5pt]
Now we show that if~$\tuple{H,I}$ satisfies~\eqref{eq:axiom.denoting}, then~$f\backslash k$ is denoting with respect to~$\tuple{H,I}$.
Assume that~$\tuple{H,I}$ satisfies~\eqref{eq:axiom.denoting} and let~$\mathbf{d}$ be a list of domain elements of appropriate sorts.
Since~$\tuple{H,I}$ satisfies~\eqref{eq:axiom.denoting}, we have that~$\tuple{H,I} \modelsht \exists Y (f(\mathbf{d}^*) = Y)$, and therefore, there is a domain element~$e$ such that~$\tuple{H,I} \modelsht f(\mathbf{d}^*) = e$.
This implies that~$f^I(\mathbf{d}) = e$ and~$f^H(\mathbf{d}) = e$, and therefore,~$f\backslash k$ is denoting with respect to~$\tuple{H,I}$.
\end{proof}

\begin{proof}[{\rm\textbf{Proof of Proposition~\ref{thm:QHT-SM}}}]
First note that, by Lemma~\ref{lem:denoting.classical}, an interpretation~$I$ is total iff it satisfies~$\mathit{DEN}$, and therefore, the set of total models of~$\Gamma$ coincides with the set of models of~$\Gamma \cup \mathit{DEN}$.
Let~$I$ be a total model of~$\Gamma$.
Then, $I$ is a PVLW\nobreakdash-stable model of~$\Gamma$ iff\
\begin{align*}
    \text{there is no QHT\nobreakdash-interpretation~$\tuple{H, I}$ such that $H \less I$ and~$\tuple{H,I} \modelsht \Gamma$}
\end{align*}
iff (Lemma~\ref{lem:denoting.ht})
\begin{align*}
    &\text{there is no HT\nobreakdash-interpretation~$\tuple{H, I}$ such that $H \less I$}
    \\
    &\text{and~$\tuple{H,I} \modelsht \Gamma \cup \mathit{DEN}$}
\end{align*}
iff~$I$ is a stable model of~$\Gamma \cup \mathit{DEN}$.
\end{proof}

\begin{lemma}\label{lem:rigid.classical}
    Every interpretation~$I$ satisfies~\eqref{eq:axiom.cabalar}.
\end{lemma}

\begin{proof}
    Let~$I$ be an arbitrary interpretation and let~$\mathbf{d}$ be an arbitrary list of domain elements of appropriate sorts.
Assume that~$I \models f(\mathbf{d}^*) = f(\mathbf{d}^*)$. Then~$f^I(\mathbf{d})$ is defined, and therefore, we can take~$Y$ to be~$f^I(\mathbf{d})$.
Hence, $I \models \exists Y (f(\mathbf{d}^*) = Y)$, and therefore, $I \models \forall \mathbf{X} (f(\mathbf{X}) = f(\mathbf{X}) \to \exists Y (f(\mathbf{X}) = Y))$.
\end{proof}

\begin{lemma}\label{lem:rigid.ht}
    A function constant~$f\backslash k$ is rigid with respect to an HT-interpretation $\tuple{H,I}$ iff~$\tuple{H,I}$ satisfies~\eqref{eq:axiom.cabalar}.
\end{lemma}

\begin{proof}
    We start by showing that if~$f\backslash k$ is rigid with respect to~$\tuple{H,I}$, then~$\tuple{H,I}$ satisfies~\eqref{eq:axiom.cabalar}.
Assume that~$f\backslash k$ is rigid with respect to~$\tuple{H,I}$.
We need to show that ${\tuple{H,I} \modelsht \eqref{eq:axiom.cabalar}}$.
Let~$\mathbf{d}$ be an arbitrary list of domain elements of appropriate sorts and assume that
    ${\tuple{H,I} \modelsht f(\mathbf{d}^*) = f(\mathbf{d}^*)}$.
Hence, $f^H(\mathbf{d})$ is defined.
Since~$f\backslash k$ is rigid with respect to~$\tuple{H,I}$, we have that if~$f^H(\mathbf{d})$ is defined, then~$f^I(\mathbf{d}) = f^H(\mathbf{d})$ is defined, and therefore, we can take~$Y$ to be~$f^I(\mathbf{d})$, and $\tuple{H,I} \modelsht \exists Y (f(\mathbf{d}^*) = Y)$ holds.
Since~$\mathbf{d}$ is an arbitrary list of domain elements, we conclude that~$\tuple{H,I} \modelsht \eqref{eq:axiom.cabalar}$.
    \\[5pt]
Now we show that if~$\tuple{H,I}$ satisfies~\eqref{eq:axiom.cabalar}, then~$f\backslash k$ is rigid with respect to~$\tuple{H,I}$.
Assume that~$\tuple{H,I}$ satisfies~\eqref{eq:axiom.cabalar} and let~$\mathbf{d}$ be a list of domain elements of appropriate sorts such that~$f^H(\mathbf{d})$ is defined.
Then, $f^I(\mathbf{d})$ is also defined and, thus, $\tuple{H,I} \modelsht f(\mathbf{d}^*) = f(\mathbf{d}^*)$.
Since~$\tuple{H,I}$ satisfies~\eqref{eq:axiom.cabalar}, it follows that~$\tuple{H,I} \modelsht \exists Y (f(\mathbf{d}^*) = Y)$, and therefore, there is a domain element~$e$ such that~$\tuple{H,I} \modelsht f(\mathbf{d}^*) = e$.
This implies that~$f^H(\mathbf{d}) = e$ and~$f^I(\mathbf{d}) = e$, and therefore,~$f\backslash k$ is rigid with respect to~$\tuple{H,I}$.
\end{proof}

\begin{proof}[{\rm\textbf{Proof of Proposition~\ref{thm:CAB-SM}}}]
Every interpretation satisfies~$\mathit{RIG}$ (Lemma~\ref{lem:rigid.classical}), and therefore, the set of models of~$\Gamma$ coincides with the set of models of~$\Gamma \cup \mathit{RIG}$.
Let~$I$ be a model of~$\Gamma$.
Then, $I$ is a CB\nobreakdash-stable model of~$\Gamma$ iff\
\begin{align*}
    \text{there is no rigid HT\nobreakdash-interpretation~$\tuple{H, I}$ such that $H \less I$ and~$\tuple{H,I} \modelsht \Gamma$}
\end{align*}
iff (Lemma~\ref{lem:rigid.ht})
\begin{align*}
    &\text{there is no HT\nobreakdash-interpretation~$\tuple{H, I}$ such that $H \less I$}
    \\
    &\text{and~$\tuple{H,I} \modelsht \Gamma \cup \mathit{RIG}$}
\end{align*}
iff~$I$ is a stable model of~$\Gamma \cup \mathit{RIG}$.
\end{proof}

\begin{lemma}\label{lem:total.classical}
    A function constant~$f\backslash k$ is total with respect to an interpretation~$I$ iff~$I$ satisfies~\eqref{eq:axiom.total}.
\end{lemma}

\begin{proof}
    Let~$I$ be an arbitrary interpretation and let~$\mathbf{d}$ be an arbitrary list of domain elements of appropriate sorts.
Assume that~$I$ satisfies~\eqref{eq:axiom.total}.
Then, $I \models f(\mathbf{d}^*) = f(\mathbf{d}^*)$, and therefore, $f^I(\mathbf{d})$ is defined.
Since~$\mathbf{d}$ is an arbitrary list of domain elements, we conclude that~$f\backslash k$ is total with respect to~$I$.
Now assume that~$f\backslash k$ is total with respect to~$I$.
Then, $f^I(\mathbf{d})$ is defined, and therefore, $I \models f(\mathbf{d}^*) = f(\mathbf{d}^*)$.
Since~$\mathbf{d}$ is an arbitrary list of domain elements, we conclude that~$I \models \forall \mathbf{X} (f(\mathbf{X}) = f(\mathbf{X}))$.
\end{proof}

\begin{lemma}\label{lem:total.ht}
    A function constant~$f\backslash k$ is total with respect to~$H$ and~$I$ iff~$\tuple{H,I}$ satisfies~\eqref{eq:axiom.total}.
\end{lemma}

\begin{proof}
    Note first that~$\tuple{H,I}$ satisfies~\eqref{eq:axiom.total} implies that~$I$ satisfies~\eqref{eq:axiom.total}, and therefore, by Lemma~\ref{lem:total.classical}, $f\backslash k$ is total with respect to~$I$.
We show now that~$f \backslash k$ is total with respect to~$H$ as well.
Let~$\mathbf{d}$ be an arbitrary list of domain elements of appropriate sorts.
Since~$\tuple{H,I}$ satisfies~\eqref{eq:axiom.total}, it follows that~$\tuple{H,I} \modelsht f(\mathbf{d}^*) = f(\mathbf{d}^*)$, and therefore, $f^H(\mathbf{d})$ is defined.
Since~$\mathbf{d}$ is an arbitrary list of domain elements, we conclude that~$f\backslash k$ is total with respect to~$H$.
    \\[5pt]
    Now assume that~$f\backslash k$ is total with respect to~$H$ and~$I$ and let~$\mathbf{d}$ be an arbitrary list of domain elements of appropriate sorts.
Then, $f^H(\mathbf{d})$ and~$f^I(\mathbf{d})$ are defined, and therefore, $H \models f(\mathbf{d}^*) = f(\mathbf{d}^*)$ and~$I \models f(\mathbf{d}^*) = f(\mathbf{d}^*)$, and thus, $\tuple{H,I} \modelsht f(\mathbf{d}^*) = f(\mathbf{d}^*)$.
Since~$\mathbf{d}$ is an arbitrary list of domain elements, we conclude that~$\tuple{H,I} \modelsht \forall \mathbf{X} (f(\mathbf{X}) = f(\mathbf{X}))$.
\end{proof}

\begin{proof}[{\rm\textbf{Proof of Proposition~\ref{thm:BL-SM}}}]
By Lemma~\ref{lem:total.classical}, an interpretation~$I$ is total iff it satisfies~$\mathit{TOT}$, and therefore, the set of total models of~$\Gamma$ coincides with the set of models of~$\Gamma \cup \mathit{TOT}$.
Let~$I$ be a total model of~$\Gamma$.
Then, $I$ is a BL\nobreakdash-stable model of~$\Gamma$ iff\
\begin{align*}
    \text{there is no total interpretation~$H$ such that $H \less I$ and~$\tuple{H,I} \modelsht \Gamma$}
\end{align*}
iff (Lemma~\ref{lem:total.ht})
\begin{align*}
    &\text{there is no HT\nobreakdash-interpretation~$\tuple{H, I}$ such that $H \less I$}
    \\
    &\text{and~$\tuple{H,I} \modelsht \Gamma \cup \mathit{TOT}$}
\end{align*}
iff~$I$ is a stable model of~$\Gamma \cup \mathit{TOT}$.
\end{proof}

Theorem~\ref{thm:related} immediately follows from Propositions~\ref{thm:QHT-SM}-\ref{thm:BL-SM}, where, for each approach, intensional and extensional symbols are as in its original definition, as described above. 
\section{Proof of Propositions~\ref{prop:clingo.sets2}}

In particular, sentence~\eqref{eq:set.ht.inclusion} ensures the following persistence property:

\begin{proposition}\label{prop:clingo.sets}
    If~$\tuple{H,I}$ is a standard HT-interpretation of~$\sigma_0$ that satisfies~\eqref{eq:set.ht.inclusion}, then for every tuple~$\mathbf{g}$ of precomputed terms and every term~$t$ of the form~$\mathit{tuple}(\mathbf{d})$ with~$\mathbf{d}$ a tuple of precomputed terms,
    ${H \models t \in s_{E/\mathbf{X}}(\mathbf{g})}$ implies~${I \models t \in s_{E/\mathbf{X}}(\mathbf{g})}$.
\end{proposition}

\begin{proof}
By our convention, $\mathbf{g}$ and~$\mathbf{d}$ are tuples of names, so~$\mathbf{g}^H = \mathbf{g}^I = \mathbf{g}$ and, since~$H$ and~$I$ are standard, $t^H = t^I = t$.
Hence, $t$ can be identified with the name of this domain element.
Assume~${H \models t \in s_{E/\mathbf{X}}(\mathbf{g})}$.
Since predicate constant~${\in\!\!/2}$ and the tuple function constants are extensional, we get ${I \models t \in (s_{E/\mathbf{X}}(\mathbf{g})^H)^*}$.
Since $\tuple{H,I}$ is standard, this implies ${I \not\models t \notin (s_{E/\mathbf{X}}(\mathbf{g})^H)^*}$.
Then, since predicate constant~${\in\!\!/2}$ is extensional, we get~${H \not\models t \notin s_{E/\mathbf{X}}(\mathbf{g})}$.
This implies that ${\tuple{H,I} \not\models t \notin s_{E/\mathbf{X}}(\mathbf{g})}$.
Then, since~$\tuple{H,I}$ satisfies~\eqref{eq:set.ht.inclusion}, it also follows that ${\tuple{H,I} \not\models \neg t \in s_{E/\mathbf{X}}(\mathbf{g})}$.
By Proposition~\ref{prop:persistence}, this implies~${I \models t \in s_{E/\mathbf{X}}(\mathbf{g})}$.
\end{proof}

The property stated by Proposition~\ref{prop:clingo.sets} is important to ensure that the semantics of aggregates coincides with the one of \texttt{Abstract Gringo}~\citep{fanhan25a}.
This property is, in general, not satisfied by Bartholomew-Lee semantics, and, thus, the necesity of adding axiom~\eqref{eq:set.ht.inclusion}.

\begin{proof}[Proof of Proposition~\ref{prop:clingo.sets2}]
Let~$\tuple{H,I}$ be a standard HT-interpretation of~$\sigma_0$ that satisfies \mbox{\eqref{eq:axiom.set.definition}--\eqref{eq:set.ht.inclusion}}.
By our convention, $\mathbf{g}$ and~$\mathbf{d}$ are tuples of names, so~$\mathbf{g}^H = \mathbf{g}^I = \mathbf{g}$ and, since~$H$ and~$I$ are standard, $t^H = t^I = t$.
Hence, $t$ can be identified with the name of this domain element, and we can instantiate the universally quantified variables~$T$ and~$\mathbf{X}$ of~\eqref{eq:axiom.set.definition} with them.
By Lemma~\ref{lem:ht-biconditional}, it follows that~$I \modelsp \eqref{eq:axiom.set.definition}$ and, thus, ${I \models t \in s_{E/\mathbf{X}}(\mathbf{g})}$ iff~$I$ satisfies~\eqref{eq:1:prop:clingo.sets2}.
By the same lemma, it also follows that
\begin{align}
    \tuple{H,I} \models t \in s_{E/\mathbf{X}}(\mathbf{g}) \text{ iff } \tuple{H,I} \models \eqref{eq:1:prop:clingo.sets2}
    \label{eq:2:prop:clingo.sets2}
\end{align}
By definition, the left-hand side of~\eqref{eq:2:prop:clingo.sets2} is equivalent to
\begin{gather*}
\text{$H \models t \in s_{E/\mathbf{X}}(\mathbf{g})$ and $I \models t \in s_{E/\mathbf{X}}(\mathbf{g})$}
\end{gather*}
Since~$\tuple{H,I}$ satisfies~\eqref{eq:set.ht.inclusion}, by Proposition~\ref{prop:clingo.sets}, the latter is equivalent to~$H \models t \in s_{E/\mathbf{X}}(\mathbf{g})$.
\end{proof}

 \section{Connecting Semantics to Abstract Gringo}

The semantics of Abstract Gringo~\citep{gehakalisc15a} is defined by a syntactic transformation~$\tau$ that
maps gringo rules to infinitary propositional formulas~\citep{truszczynski12a}.
We start by reviewing infinitary logic extended with intensional functions~\citep{fanhan25a}, and then we show how to connect it to the semantics of Abstract Gringo.

\subsection{Review of Infinitary Logic}

Let~$\sigma$ be a first order signature.
Let~$\mathcal{F}_s$ be the set of intensional functions symbols from set functions. Then for every nonnegative integer~$r$, infinitary ground formulas of rank~$r$
are defined recursively:
\begin{itemize}
    \item every precomputed atom in~$\sigma$ is a formula of rank 0,
    \item if~$\mathfrak{F}$ is a set of formulas, and~$r$ is the smallest nonnegative integer
    that is greater than the ranks of all elements of~$\mathfrak{F}$, then~$\mathfrak{F}^{\wedge}$ and~$\mathfrak{F}^{\vee}$ are formulas of rank~$r$,
    \item if~$F_1$ and~$F_2$ are formulas, and~$r$ is the smallest nonnegative integer that is greater than the ranks of~$F_1$ and~$F_2$, then~$F_1\rightarrow F_2$ is a formula of rank~$r$.
\end{itemize}
We use~$F_1 \wedge F_2$ as a shorthand for~$\{F_1, F_2\}^{\wedge}$ and~$F_1 \vee F_2$ as shorthand for~$\{F_1, F_2\}^{\vee}$.
Symbols~$\top$ and $\bot$ are abbreviations for $\emptyset^{\wedge}$ and $\emptyset^{\vee}$ respectively.
With this notation every ground first-order formula (Section~\ref{sec:first-order}) can be seen as an infinitary formula.
We also use the following abbreviations as in the case of first-order formulas:
$\neg P$ stands for $P \rightarrow \bot$,
and~$F_1 \leftrightarrow F_2$ is shorthand for $(F_1 \rightarrow F_2)\wedge(F_2 \rightarrow F_1)$.

\subsubsection{HT Satisfaction of Infinitary Formulas}

Satisfaction of an infinitary formula~$F$ by HT\nobreakdash-interpretations~$\tuple{H, I}$ over signature~$\sigma$ is defined by replacing in the recursive definition in Section~\ref{sec:ht} with clauses for conjunction and disjunction with the following two clauses for their infinitary versions:
\begin{itemize}
    \item $\tuple{H, I} \modelsht \mathfrak{F}^{\wedge} \text{ if, for every formula } F \text{ in } \mathfrak{F} \text{, } \tuple{H, I} \modelsht F$;
    \item $\tuple{H, I} \modelsht \mathfrak{F}^{\vee} \text{ if there is a formula } F \text{ in } \mathfrak{F} \text{, such that } \tuple{H, I} \modelsht F$;
\end{itemize}
An interpretation~$I$ satisfies an infinitary formula~$F$ if~$\tuple{I, I}\modelsht F$.
If~$I$ satisfies a set of infinitary formulas~$\mathfrak{F}$, then we say that~$I$ is a \emph{model} of~$\mathfrak{F}$.
The definitions of \emph{model} and \emph{stable model} of sets of infinitary formulas carry over from the first-order case:
If~$I$ is a model of~$\mathfrak{F}$, and there is no interpretation~$H$ such that~$H \less I$ and~$\tuple{H, I}\modelsht \mathfrak{F}$, then we say that~$I$ is a \emph{stable model} of~$\mathfrak{F}$.

\subsubsection{Propositional Infinitary Formulas}

An infinitary formula that does not contain intensional functions from~$\mathcal{F}_s$ is called an \emph{infinitary propositional formula}.
A propositional signature~$\sigma^{p}$ denotes the set of all precomputed atoms~$p(\mathbf{t})$ over a first-order signature~$\sigma$ such that~$p$ is an intensional predicate constant and~$p(\mathbf{t})$ does not contain intensional functions from~$\mathcal{F}_s$.
Unlike in~$\sig$, atoms formed with the comparison symbols, $\in$ or~$\notin$ do not belong to~$\sigma^{p}$: the translation~$\tau$ evaluates comparisons to~$\top$ or~$\bot$, and it produces no atoms with~$\in$ or~$\notin$.
\emph{Propositional interpretations} are subsets of~$\sigma^{p}$.
The satisfaction relation of infinitary propositional formulas with respect to a propositional interpretation~$\mathcal{I}$ over signature~$\sigma$ is defined recursively:
\begin{itemize}
    \item for every ground atom~$A$ from~$\sigma$,~$\mathcal{I}\models A$ if~$A$ belongs to~$\mathcal{I}$,
    \item $\mathcal{I} \models \mathfrak{F}^{\wedge}$ if for every formula~$F$ in~$\mathfrak{F}$,~$\mathcal{I}\models F$,
    \item $\mathcal{I} \models \mathfrak{F}^{\vee}$ if there is a formula~$F$ in~$\mathfrak{F}$ such that~$\mathcal{I}\models F$,
    \item $\mathcal{I} \models F \rightarrow G$ if~$\mathcal{I} \not \models F$ or~$\mathcal{I} \models G$.
\end{itemize}
If~$I$ is an interpretation over signature~$\sigma$, then by~$\mathcal{I}$ we denote the set of all precomputed atoms from~$\sigma^p$ that are satisfied by~$I$.
With this notation, $I \models F$ iff~$\mathcal{I} \models F$ for every infinitary propositional formula~$F$ (Lemma~\ref{lem:single_interpretation_infinitary}).

For an infinitary formula~$F$ with respect to a propositional interpretation~$\mathcal{I}$,
the \emph{reduct}~$F^\mathcal{I}$ is defined recursively as follows. If~$\mathcal{I} \not\models F$ then~$F^\mathcal{I}$ is~$\bot$; otherwise:
\begin{itemize}
    \item for every ground atom~$A$,~$A^{\mathcal{I}}$ is~$A$,
    \item $(\mathfrak{F}^{\wedge})^\mathcal{I}$ is $\{F^{\mathcal{I}} \mid F \in \mathfrak{F}\}^{\wedge}$,
    \item $(\mathfrak{F}^{\vee})^\mathcal{I}$ is $\{F^{\mathcal{I}} \mid F \in \mathfrak{F}\}^{\vee}$,
    \item $(F_1 \rightarrow F_2)^{\mathcal{I}}$ is $F_1^{\mathcal{I}} \rightarrow F_2^{\mathcal{I}}$.
\end{itemize}
We say that a propositional interpretation~$\mathcal{I}$ is a~\emph{stable model} of an infinitary propositional formula~$F$ if it is a~$\subseteq$-minimal model of~$F^{\mathcal{I}}$.

 \subsection{$\tau$ Translation}

This section reviews the semantics of abstract gringo
which are defined using the syntactic transformation $\tau$.
For every ground term $t$, the set of precomputed terms $[t]$ is defined as:
\begin{itemize}
    \item if $t$ is a numeral, symbolic constant, $\mathit{inf}\backslash 0$ or $\mathit{sup}\backslash 0$, then $[t]$ is $\{t\}$;
    \item if $t$ is $f(t_1, \dots, t_k)$ with~$k > 0$ and~$f$ a symbolic constant, then $[t]$ is the set of terms $f(r_1, \dots, r_k)$ for all $r_1 \in [t_1], \dots, r_k \in [t_k]$;
\item if $t$ is $(t_1 + t_2)$, then $[t]$ is the set of numerals $\overline{n_1 + n_2}$ for all integers $n_1, n_2$ such that $\overline{n_1}\in[t_1]$ and $\overline{n_2}\in[t_2]$;
    \item if $\mathbf{t}$ is a tuple of terms $t_1, \dots, t_n \ n>0$ then $[\mathbf{t}]$ is the set of tuples $\tuple{r_1, \dots, r_n}$ for all $r_1 \in [t_1], \dots, r_n\in[t_n]$.
\end{itemize}

A literal is closed if it contains no global variables.
The translation $\tau$ is recursively defined as follows:
\begin{itemize}
    \item $\tau(\bot)$ is $\bot$;

    \item $\tau(p(\mathbf{t}))$ is the disjunction of atoms $p(\mathbf{r})$ over all tuples $\mathbf{r}$ in $[\mathbf{t}]$ for any ground atom $p(\mathbf{t})$;

    \item for closed literal of the form~$\mathit{not}\ \mathbf{L}$ occurring in the body of rule, ${\tau(\mathit{not}\ \mathbf{L})}$ is the conjunction of the formulas $\tau(\mathbf{L^Y_y} ) \rightarrow \bot$ where $\mathbf{Y}$ is the list of variables occurring in~$\mathbf{L}$, over all tuples $\mathbf{y}$ of precomputed terms of the same length as $\mathbf{Y}$;

    \item $\tau(not\ not\ p(\mathbf{t}))$ is the disjunction of formulas $\neg\neg p(\mathbf{r})$ over all tuples $\mathbf{r}$ in $[\mathbf{t}]$ for any ground atom $p(\mathbf{t})$;

    \item $\tau(t_1 \prec t_2)$ is $\top$ if the relation $\prec$ holds between the terms $r_1, r_2$ for some $r_1, r_2$ such that $r_1 \in [t_1]$ and $r_2 \in [t_2]$, and $\bot$ otherwise;

    \item $\tau(\mathbf{L})$ is $\tau(l_1)\wedge \dots \wedge \tau(l_m)$ for a list $\mathbf{L} = l_1, \dots, l_m$ of basic or conditional literals;

    \item for a closed aggregate element $E$ of the form~\eqref{eq:agel:2} with $\mathbf{Y}$ the set of local variables occurring on it, $\Psi_E$ denotes the set of tuples $\mathbf{y}$
    of precomputed program terms of the same length as $\mathbf{Y}$.
We say that a subset $\Delta$ of $\Psi_E$ \emph{justifies} aggregate atom $op(E)\prec u$ if there is some~$v \in [u]$ such that the relation $\prec$ holds between $\hat{op}[\Delta]$ and~$v$, where $[\Delta] = \bigcup \{ \, [\mathbf{t^Y_y}] \mid \mathbf{y}\in \Delta \, \}$ and $\mathbf{t}$ is the list of terms in $E$.
$\tau(\texttt{\#}op(E)) \prec u$ is defined as:
    \begin{align}
        \label{eq:tau.star.agg.formula}
        \bigwedge_{\Delta \in \mathcal{X}}(\bigwedge_{y\in \Delta} \tau(\mathbf{l^{Y}_{y}}) \rightarrow \bigvee_{y \in \Psi_{E} \backslash \Delta} \tau(\mathbf{l^{Y}_{y}}))
    \end{align}
    where $\mathcal{X}$ is the set of subsets $\Delta$ of $\Psi_E$ that do not justify aggregate atom $op\{E\}\prec u$ and $\mathbf{l}$ is the list of literals in $E$.

    \item Let~$Body$ be the closed literals~$B_1 \wedge \dots \wedge B_n$.
    Then,~$\tau(Body)$ is~$\tau(B_1) \wedge \dots \wedge \tau(B_n)$

    \item An instance $\rho$ of a rule $R$ is obtained by replacing all of the global variables in $R$ with precomputed terms.
    $\tau(\rho)$ is defined as follows depending on the form of $R$:
    \begin{itemize}

        \item if $R$ is a basic rule of the form $p(\mathbf{t}) \ruleo Body$, the translation $\tau(\rho)$ is
        \begin{equation*}
            \tau(Body) \rightarrow
            \bigwedge_{r \in [t]} p(r);
        \end{equation*}

        \item if $R$ is a constraint of the form $\bot \ruleo Body$, the translation $\tau(\rho)$ is
        \[
            \neg \tau(Body).
        \]
    \end{itemize}

    \item For any rule~$R$,~$\tau(R)$ is the conjunction of all the formula~$\tau(\rho)$ for all instances~$\rho$ of~$R$.
    \item For a program~$\Pi$,~$\tau(\Pi)$ is the set of formulas $\tau(R)$ for each rule $R \in \Pi$.
\end{itemize}
We  say that a set~$\mathcal{I}$ of precomputed atoms of~$\sigma^p$ is an \emph{answer set} of a program~$\Pi$ if~$\mathcal{I}$ is a stable model of $\tau(\Pi)$.
 \subsection{Grounding to Infinitary Propositional Logic}

The \emph{grounding} of a first-order sentence eliminates
quantifiers in favor of infinitary conjunctions and disjunctions,
facilitating a connection to the formulas produced by $\tau$.
Formally, the grounding of a first-order sentence $F$
with respect to an interpretation $\there$
and sets $\P$ and $\F$
is defined as follows:
\begin{itemize}
    \item $\grdstd{\bot} = \bot$;
    \item for an atomic sentence~$A$, that is, an atom~$p(\boldt)$ or an equality~$t_1 = t_2$:
    \begin{itemize}
        \item if it contains symbols from~$\P \cup \F$, then $\grdstd{A}$ is $A$
        \item otherwise
        \begin{itemize}
            \item $\grdstd{A}$ is $\top$ if $\there \models A$
            \item $\grdstd{A}$ is $\bot$ if $\there \not\models A$
        \end{itemize}
    \end{itemize}
    \item $\grdstd{F \odot G} = \grdstd{F} \odot \grdstd{G}$ if $\odot$ is $\wedge, \vee, \text{ or } \rightarrow$;
\item $\grdstd{\exists X F(X)} = \{\grdstd{F(u^*)} \mid u \in |I|^s \}^\vee$ if $X$ is a variable of sort $s$;
    \item $\grdstd{\forall X F(X)} = \{\grdstd{F(u^*)} \mid u \in |I|^s \}^\wedge$ if $X$ is a variable of sort $s$;
    \item $\grdstd{\neg F} = \neg \grdstd{F}$;
\end{itemize}

\noindent
The following two Lemmas are generalizations of Lemma 16 and Proposition~2 by~\citet{fanhan25a}.
In both proofs, recall that~$\neg F$ stands for~$F \to \bot$ and that, by definition, $\grdstd{\neg F} = \neg\grdstd{F} = \grdstd{F} \to \grdstd{\bot}$, so negation is covered by the case of implication.

\begin{lemma}
\label{lem:single_interpretation_grdstd}
An interpretation~$I$ satisfies a sentence~$F$ over a signature~$\sigma^I$ iff~$I$ satisfies~$\grdstd{F}$
\end{lemma}

\begin{proof}
By induction on~$F$.
\\\\\noindent\emph{Case 1}. $F$ is~$\bot$. Then $\grdstd{F} = \bot$ and the result is immediate.
\\\\\noindent\emph{Case 2}. $F$ is an atomic sentence that contains symbols from~$\P\cup\F$.
Then $\grdstd{F} = F$ and the result is immediate.
\\\\\noindent\emph{Case 3}. $F$ is an atomic sentence that does not contain symbols from~$\P\cup\F$.
Then $\grdstd{F} = \top$ if~$I \modelsp F$ and $\grdstd{F} = \bot$ otherwise.
The result follows immediately.
\\\\\noindent\emph{Case 4}. $F$ is of the form~$G_1 \odot G_2$ with~$\odot$ one of~$\wedge$, $\vee$ or~$\to$.
Then $\grdstd{G_1 \odot G_2} = \grdstd{G_1} \odot \grdstd{G_2}$ and the result follows by induction.
\\\\\noindent\emph{Case 5}. $F$ is of the form~$\exists X\, G(X)$ with~$X$ a variable of sort~$s$.
Then $\grdstd{\exists X\, G(X)} = \{\grdstd{G(d^*)} \mid d \in |I|^s \}^\vee$ and
\begin{align*}
    I \modelsp \exists X\, G(X)
    & \text{ iff } I \modelsp G(d^*) \text{ for some } d\in |I|^s \\
    & \text{ iff } I \modelsp \grdstd{G(d^*)} \text{ for some } d\in |I|^s \text{ (by induction) }\\
    & \text{ iff } I \modelsp \grdstd{\exists X\, G(X)}.
\end{align*}
\noindent\emph{Case 6}. $F$ is of the form~$\forall X\, G(X)$ with~$X$ a variable of sort~$s$.
Then $\grdstd{\forall X\, G(X)} = \{\grdstd{G(d^*)} \mid d \in |I|^s \}^\wedge$ and
\begin{align*}
    I \modelsp \forall X\, G(X)
    & \text{ iff } I \modelsp G(d^*) \text{ for each } d\in |I|^s \\
    & \text{ iff } I \modelsp \grdstd{G(d^*)} \text{ for each } d\in |I|^s \text{ (by induction) }\\
    & \text{ iff } I \modelsp \grdstd{\forall X\, G(X)}.\qedhere
\end{align*}
\end{proof}

\begin{lemma}
\label{lem:ht_interpretation_grdstd}
    An HT-interpretation~$\tuple{H, I}$ satisfies a sentence~$F$ over a signature~$\sigma^I$ iff~$\tuple{H, I}$ satisfies~$\grdstd{F}$
\end{lemma}

\begin{proof}
By induction on~$F$.
\\\\\noindent\emph{Case 1}. $F$ is~$\bot$. Then $\grdstd{F} = \bot$ and the result is immediate.
\\\\\noindent\emph{Case 2}. $F$ is an atomic sentence that contains symbols from~$\P\cup\F$.
Then $\grdstd{F} = F$ and the result is immediate.
\\\\\noindent\emph{Case 3}. $F$ is an atomic sentence that does not contain symbols from~$\P\cup\F$.
Then no predicate or function constant of~$F$ belongs to~$\P\cup\F$, and thus $H$ and~$I$ interpret every symbol of~$F$ in the same way.
Hence, $H \modelsp F$ iff $I \modelsp F$, and thus~$\tuple{H, I} \modelsht F$ iff~$I \modelsp F$.
Since~$\grdstd{F}$ is~$\top$ if~$I \modelsp F$ and~$\bot$ otherwise, it follows that~$\tuple{H, I} \modelsht F$ iff~$\tuple{H, I} \modelsht \grdstd{F}$.
\\\\\noindent\emph{Case 4}. $F$ is of the form~$G_1 \odot G_2$ with~$\odot$ one of~$\wedge$ or~$\vee$.
Then $\grdstd{G_1 \odot G_2} = \grdstd{G_1} \odot \grdstd{G_2}$ and the result follows by induction.
\\\\\noindent\emph{Case 5}. $F$ is of the form~$G_1 \to G_2$.
Then $\grdstd{G_1 \to G_2} = \grdstd{G_1} \to \grdstd{G_2}$ and
\begin{align*}
    \tuple{H, I} \modelsht G_1 \rightarrow G_2
    & \text{ iff } I \modelsp G_1 \rightarrow G_2 \text{ and either } \\
    & \text{\phantom{ iff }}\tuple{H, I} \not\modelsht G_1 \text{ or } \tuple{H, I} \modelsht G_2 \\
    & \text{ iff } I \modelsp \grdstd{G_1 \rightarrow G_2} \text{ and either } \\
    & \text{\phantom{ iff }} \tuple{H, I} \not\modelsht G_1 \text{ or } \tuple{H, I} \modelsht G_2 \text{ (by Lemma~\ref{lem:single_interpretation_grdstd})}\\
    & \text{ iff } I \modelsp \grdstd{G_1 \rightarrow G_2} \text{ and either } \\
    & \text{\phantom{ iff }} \tuple{H, I} \not\modelsht \grdstd{G_1} \text{ or } \tuple{H, I} \modelsht \grdstd{G_2} \text{ (by induction)}\\
    & \text{ iff } \tuple{H, I} \modelsht \grdstd{G_1 \rightarrow G_2}.
\end{align*}
\noindent\emph{Case 6}. $F$ is of the form~$\exists X\, G(X)$ with~$X$ a variable of sort~$s$.
Then $\grdstd{\exists X\, G(X)} = \{\grdstd{G(d^*)} \mid d \in |I|^s \}^\vee$.
Since~$H$ and~$I$ have the same domains, quantifiers in~$\tuple{H, I}$ range over~$|I|^s$, and
\begin{align*}
    \tuple{H, I} \modelsht \exists X\, G(X)
    & \text{ iff } \tuple{H, I} \modelsht G(d^*) \text{ for some } d\in |I|^s \\
    & \text{ iff } \tuple{H, I} \modelsht \grdstd{G(d^*)} \text{ for some } d\in |I|^s \text{ (by induction) }\\
    & \text{ iff } \tuple{H, I} \modelsht \grdstd{\exists X\, G(X)}.
\end{align*}
\noindent\emph{Case 7}. $F$ is of the form~$\forall X\, G(X)$ with~$X$ a variable of sort~$s$.
Then $\grdstd{\forall X\, G(X)} = \{\grdstd{G(d^*)} \mid d \in |I|^s \}^\wedge$ and
\begin{align*}
    \tuple{H, I} \modelsht \forall X\, G(X)
    & \text{ iff } \tuple{H, I} \modelsht G(d^*) \text{ for each } d\in |I|^s \\
    & \text{ iff } \tuple{H, I} \modelsht \grdstd{G(d^*)} \text{ for each } d\in |I|^s \text{ (by induction) }\\
    & \text{ iff } \tuple{H, I} \modelsht \grdstd{\forall X\, G(X)}.\qedhere
\end{align*}
\end{proof}
 \subsection{Lemmas and Proofs for the translation $\taustar$}

An \emph{asp\nobreakdash-term} is a term that only contains decidable and constructor function symbols other than those of the from~$\mathit{tuple}\backslash k$.
A precomputed term is \emph{\simple} if it is either a numeral, $\mathit{inf}$, $\mathit{sup}$, or a symbolic constant $f()$ (typically written $f$).
In the following lemmas, we assume that~$t$ is an asp\nobreakdash-term and~$I$ is a standard interpretation.

\begin{lemma}\label{lem:constructor.of.defined.terms}
Let~$I$ be a standard interpretation and~$f(t_1,\dots,t_k)$ be an asp\nobreakdash-ground term with~$k > 0$ such that~$f\backslash k$ is a constructor and all~$t_1^I,\dots,t_k^I$ are defined.
Then, $f(t_1,\dots,t_k)^I$ is defined and equal to~$f(t_1^I,\dots,t_k^I)$.
\end{lemma}

\begin{proof}
    Since each~$t_i^I$ is defined, it is an element of the universe of the sort program.
By the definition of standard interpretation, $f^I(t_1^I,\dots,t_k^I)$ is defined and equal to~$f(t_1^I,\dots,t_k^I)$.
Then, by the definition of interpretation, it follows that~$f(t_1,\dots,t_k)^I$ is defined and equal to~$f^I(t_1^I,\dots,t_k^I) = f(t_1^I,\dots,t_k^I)$.
\end{proof}

\begin{lemma}\label{lem:defined_term}
    Let~$t$ be a ground asp\nobreakdash-term.
    If~$t^I$ is defined, then~$[t] = \{t^I\}$.
\end{lemma}
\begin{proof}
    Assume that~$t^I$ is defined.
We proceed by induction on the structure of~$t$.
\emph{Base Case.} $t$ is a \simple term.
Since~$I$ is standard, $t^I$ is equal to~$t$.
    By definition, $[t]$ for a \simple term $t$ is $\{t\}$.
    Hence, $[t] = \{t\} = \{t^I\}$.
\\[3pt]
    \noindent\emph{Induction Step.}
    We proceed by cases on the form of~$t$.
\emph{Case 1.}
    Term~$t$ has the form $f(t_1,\dots,t_k)$  with~$k > 0$ and~$f$ a symbolic constant.
From the assumption that $f(t_1,\dots,t_k)^I$ is defined, it follows that each $t_1^I,\dots,t_k^I$ are defined.
By the induction hypothesis, it follows that~$[t_1] = \{t_1^I\}, \dots, [t_k] = \{t_k^I\}$.
Since~$t$ is an asp\nobreakdash-term, $f\backslash k$ is a constructor and, by Lemma~\ref{lem:constructor.of.defined.terms},
    \begin{align*}
        \{ f(t_1,\dots,t_k)^I \}
        & = \{ f(t_1^I,\dots,t_k^I) \} \\
        & = \{ f(r_1, \dots , r_k) \mid r_1 = t_1^I, \dots , r_k  = t_k^I  \}\\
        & = \{ f(r_1, \dots , r_k) \mid r_1 \in \{t_1^I\}, \dots ,r_k \in \{t_k^I\}  \}\\
        & = \{ f(r_1, \dots , r_k) \mid r_1 \in [t_1], \dots ,r_k \in [t_k] \} &&\text{ (IH)} \\
        & = [f(t_1,\dots,t_k)]
    \end{align*}
    \noindent\emph{Case 2.}
    $t$ has the form $t_1 + t_2$.
From the assumption that $t^I$ is defined,
    it follows that $t_1^I$ and $t_2^I$ are defined and are numerals~$\overline{n_1}$ and~$\overline{n_2}$, respectively.
Then,
    \begin{align*}
        \{ (t_1 + t_2)^I \}
        & = \{ \overline{n_1} + \overline{n_2} \}\\
        & = \{\overline{n_1 + n_2} \mid \overline{n_1} \in \{t_1^I\} \text{ and } \overline{n_2} \in \{t_2^I\} \} \\
        & = \{\overline{n_1 + n_2} \mid \overline{n_1} \in [t_1] \text{ and } \overline{n_2} \in [t_2]  \} &&\text{(IH)}\\
        & = [t_1 + t_2] &&\qedhere
    \end{align*}
\end{proof}

\begin{lemma}\label{lem:undefined_term}
    Let $t$ be a ground asp\nobreakdash-term.
    Then, $t^I$ is defined iff $[t] \neq \emptyset$.
\end{lemma}
\begin{proof}
We proceed by induction on the structure of~$t$, by cases on its form.
\emph{Case 1.} $t$ is a \simple term.
    Then, $t^I$ is defined, because~$I$ is standard, and $[t] = \{t\} \neq \emptyset$.
\noindent{\emph{Case 2.}}
    $t$ has the form $f(t_1,\dots,t_k)$ with~$k > 0$ and~$f$ a symbolic constant.
Since~$t$ is an asp\nobreakdash-term, $f\backslash k$ is a constructor.
\emph{Left-to-right.}
Assume that~$f(t_1, \dots, t_k )^I$ is defined.
Then, each~$t_1^I, \dots, t_k^I$ are defined and~$f^I(t_1^I, \dots, t_k^I)$ is defined.
By Lemma~\ref{lem:defined_term}, it follows that~$[t_i] = \{t_i^I\}$ for all $i = 1, \dots, k$.
Thus, \begin{align*}
        [f(t_1,\dots,t_k)]
        & = \{ f(r_1, \dots , r_k) \mid r_1 \in [t_1], \dots ,r_k \in [t_k] \} \\
        & = \{ f(r_1, \dots , r_k) \mid r_1 \in \{ t_1^I \}, \dots , r_k  \in \{ t_k^I \}  \} \\
        & = \{ f(t_1^I,\dots,t_k^I) \} \neq \emptyset
    \end{align*}
    \emph{Right-to-left.}
Assume that~$[f(t_1, \dots, t_k )]$ is not empty.
Then, there exist~${r_1 \in [t_1]}$, $\dots$, ${r_k \in [t_k]}$ such that~$f(r_1, \dots , r_k)$ belongs to~$[f(t_1,\dots,t_k)]$.
Hence, each~$[t_i]$ is not empty and, by the induction hypothesis, each~$t_i^I$ is defined.
By Lemma~\ref{lem:constructor.of.defined.terms}, this implies that~$f(t_1,\dots,t_k)^I$ is defined.
\noindent{\emph{Case 3.}}
    $t$ has the form $t_1 + t_2$.
\emph{Left-to-right.}
Assume that~$(t_1 + t_2 )^I$ is defined.
Then, both~$t_1^I$ and~$t_2^I$ are defined and numerals~$\overline{n_1}$ and~$\overline{n_2}$, respectively.
By Lemma~\ref{lem:defined_term}, it follows that~$[t_1] = \{\overline{n_1}\}$ and~$[t_2] = \{\overline{n_2}\}$.
Thus,
    $$[t_1 + t_2] \ = \ \{\overline{n_1 +n_2} \mid \overline{n_1} \in [t_1] \text{ and } \overline{n_2} \in [t_2]  \} \ \neq \ \emptyset$$
    \emph{Right-to-left.}
Assume that~$[t_1 + t_2]$ is not empty.
Then, there exist numerals~${\overline{n_1} \in [t_1]}$ and~${\overline{n_2} \in [t_2]}$ such that~$\overline{n_1 + n_2}$ belongs to~$[t_1 + t_2]$.
Hence, $[t_1]$ and~$[t_2]$ are not empty and, by the induction hypothesis, both~$t_1^I$ and~$t_2^I$ are defined.
Thus, by Lemma~\ref{lem:defined_term}, both~$[t_1] = \{ t_1^I \}$ and~$[t_2] = \{t_2^I\}$.
Hence, $t_1^I = \overline{n_1}$ and~$t_2^I = \overline{n_2}$ and, thus, they are numerals.
Therefore, $(t_1 + t_2 )^I$ is defined.
\end{proof}

\begin{lemma}
\label{lem:standard_interpretation_value}
    For any ground asp-term~$t$ under a standard interpretation $I$, one of the following holds:
    \begin{itemize}
        \item $t^I$ is defined and $[t] = \{t^I\}$, or
        \item $t^I$ is undefined and $[t] = \emptyset$.
    \end{itemize}
\end{lemma}

\begin{proof}
    If~$t^I$ is defined, then, from Lemma~\ref{lem:defined_term}, it follows that~$[t] = \{t^I\}$.
If~$t^I$ is undefined, then, from Lemma~\ref{lem:undefined_term}, it follows that~$[t] = \emptyset$.
\end{proof}

If~$\mathbf{t}$ is a tuple of terms and~$I$ is an interpretation,
by~$\mathbf{t}^I$, we denote the tuple of terms obtained by applying the interpretation~$I$ to each term in~$\mathbf{t}$.
We say that~$\mathbf{t}^I$ is defined if each term in~$\mathbf{t}$ is defined under~$I$.
$\mathbf{t}^I$ is undefined if at least one term in~$\mathbf{t}$ is undefined under~$I$.

\begin{lemma}
\label{lem:standard_interpretation_tuple_value}
    For any tuple of ground asp-terms~$\mathbf{t}$ under a standard interpretation $I$, one of the following holds:
    \begin{itemize}
        \item $\mathbf{t}^I$ is defined and $[\mathbf{t}] = \{\mathbf{t}^I\}$, or
        \item $\mathbf{t}^I$ is undefined and $[\mathbf{t}] = \emptyset$.
    \end{itemize}
\end{lemma}

\begin{proof}
If $\mathbf{t^I}$ is defined, then
\begin{gather*}
\{\mathbf{t^I}\} \ = \ \{ \tuple{r_1, \dots r_n} \mid r_1 \in \{t_1^I\}, \dots r_n \in \{t_n^I\}  \}
\end{gather*}
By Lemma~\ref{lem:standard_interpretation_value}, for each $i = 1, \dots, n$,
$\{t_i^I\} = [t_i]$ and, thus,
\begin{gather*}
\{\mathbf{t^I}\} \ = \ \{ \tuple{r_1, \dots r_n} \mid r_1 \in [t_1], \dots r_n \in [t_n]  \} \ = \ [\mathbf{t}]
\end{gather*}
Thus, if $\mathbf{t^I}$ is defined, $[\mathbf{t^I}] = \{\mathbf{t^I}\}$.
Otherwise, $\mathbf{t^I}$ is undefined and, thus, at least one $t_i^I$ is undefined.
By Lemma~\ref{lem:standard_interpretation_value}, for each $i = 1, \dots, n$,
it follows that~$t_i^I$ being undefined implies that $[t_i] = \emptyset$.
Hence
\begin{gather*}
    [\mathbf{t}] \ = \ \{ \tuple{r_1, \dots r_n} \mid r_1 \in [t_1], \dots r_n \in [t_n]  \} \ = \ \emptyset\qedhere
\end{gather*}
\end{proof}

\begin{lemma}
\label{lem:ht_standard_interpretation_value}
    For any ground asp-term~$t$ and standard HT-interpretation~$\tuple{H,I}$, one of the following holds:
    \begin{itemize}
        \item Both $t^H$ and $t^I$ are defined and $[t] = \{t^H\} = \{t^I\}$, or
        \item Both $t^H$ and $t^I$ are undefined and $[t] = \emptyset$.
    \end{itemize}
\end{lemma}

\begin{proof}
    Since~$H$ and~$I$ are standard interpretations, Lemma~\ref{lem:standard_interpretation_value} applies to both, and the set~$[t]$ does not depend on the interpretation.
If~$[t] = \emptyset$, then both~$t^H$ and~$t^I$ are undefined, because otherwise~$[t]$ would be~$\{t^H\}$ or~$\{t^I\}$.
Otherwise, both~$t^H$ and~$t^I$ are defined and~$[t] = \{t^H\} = \{t^I\}$.
\end{proof}

\begin{lemma}
\label{lem:ht_standard_interpretation_tuple_value}
    For any ground asp-term~$\mathbf{t}$ under a standard HT-interpretation, one of the following holds:
    \begin{itemize}
        \item Both $\mathbf{t}^H$ and $\mathbf{t}^I$ are defined and $[\mathbf{t}] = \{\mathbf{t}^H\} = \{\mathbf{t}^I\}$, or
        \item Both $\mathbf{t}^H$ and $\mathbf{t}^I$ are undefined and $[\mathbf{t}] = \emptyset$.
    \end{itemize}
\end{lemma}

\begin{proof}
    The proof is as for Lemma~\ref{lem:ht_standard_interpretation_value}, using Lemma~\ref{lem:standard_interpretation_tuple_value} instead of Lemma~\ref{lem:standard_interpretation_value}.

\end{proof}

\begin{lemma}
\label{lem:tau.star.atom}
    Let $\tuple{H, I}$ be a standard HT-interpretation. For any ground atom $p(\mathbf{t})$, where $\mathbf{t}$ is a tuple of ground-asp-terms, $\tuple{H, I} \modelsht \grdstd{\taustar(p(\mathbf{t}}))$ iff $\tuple{H, I} \modelsht \tau(p(\mathbf{t}))$.
\end{lemma}

\begin{proof}
    We consider the cases of $p$.
\emph{Case 1}. Let $p$ be the atom $p(\mathbf{t})$ which contains intensional symbols.
    \begin{align*}
        \tuple{H, I} \modelsht \grdstd{\taustar(p(\mathbf{t}}))
        & \text{ iff } \tuple{H, I} \modelsht \grdstd{p(\mathbf{t})} \\
        & \text{ iff } \tuple{H, I} \modelsht p(\mathbf{t}) \\
        & \text{ iff } \tuple{H, I} \modelsht \{(p(\mathbf{r})) \mid \mathbf{t}^I \text{ is defined and }\mathbf{r}\in\{\mathbf{t}^I\} \}^\vee  \text{ (Lemma~\ref{lem:ht_standard_interpretation_tuple_value})}\\
        & \text{ iff } \tuple{H, I} \modelsht \{(p(\mathbf{r})) \mid \mathbf{r}\in[\mathbf{t}]\}^\vee  \text{ (Lemma~\ref{lem:standard_interpretation_tuple_value})}\\
        & \text{ iff } \tuple{H, I} \modelsht \tau(p(\mathbf{t}))
    \end{align*}
    \emph{Case 2}. Let $p$ be an atom that does not contain intensional symbols. This means $p$ must be an extensional predicate. Since $p$ is an asp-term, $p$ must be comparison of the form $\prec(t_1, t_2)$; when~$\prec$ is~$=$, this is the equality~$t_1 = t_2$, which~$\grdstd{\cdot}$ treats in the same way.
    $\tuple{H, I}$ satisfies $\grdstd{\taustar(\prec(t_1, t_2}))$ if and only if:
    \begin{align*}
        & \text{ \phantom{iff} } \tuple{H, I} \modelsht \grdstd{\prec(t_1, t_2)} \\
        & \text{ iff } I \modelsp \prec(t_1, t_2) \\
        & \text{ iff $t_1^I$ and~$t_2^I$ are both defined and~$\prec(r_1, r_2)$ holds between some pair} \\
        & \text{ \phantom{iff} of terms $r_1$, $r_2$ such that $r_1 \in \{t_1^I\}$ and $r_2 \in \{t_2^I\}$} \\
        & \text{ iff } \prec(r_1, r_2) \text{ holds between some pair of terms $r_1$, $r_2$ such that}\\
        & \text{ \phantom{iff} $r_1 \in [t_1]$ and $r_2 \in [t_2]$ (Lemma~\ref{lem:standard_interpretation_value})} \\
        & \text{ iff } \tuple{H, I} \modelsht \tau(\prec(t_1, t_2))\qedhere
    \end{align*}
\end{proof}

\begin{lemma}
    \label{lem:tau.star.negation}
    Let~$\tuple{H, I}$ be a standard HT-interpretation, $\mathbf{Z}$ a list of variables, and~$\mathbf{z}$ a list of precomputed terms of the same length~$\mathbf{Z}$.
For any literal of the form
    \begin{align*}
        not\ (A_1, \dots, A_n) \text{ for } n>0,
    \end{align*}
    where each $A_i$ is an atomic formula
    \begin{align*}
    \tuple{H, I} \modelsht \grdstd{\taustar(not\ (A_1, \dots, A_n))^\mathbf{Z}_\mathbf{z}} \text{ iff } \tuple{H, I} \modelsht \tau((\bot : A_1, \dots, A_n)^\mathbf{Z}_\mathbf{z})
    \end{align*}
    where $\mathbf{z}$ is a list of precomputed terms of the same length~$\mathbf{Z}$.
\end{lemma}

\begin{proof}

Let~$\mathbf{Y}$ be the list of all variables in~$A_1, \dots, A_n$ that do not occur in~$\mathbf{Z}$ and~$k$ be the length of~$\mathbf{Y}$.
Then,
    \begin{align}
        \tuple{H, I} \modelsht \ &\grdstd{\taustar(not\ (A_1, \dots, A_n))^\mathbf{Z}_\mathbf{z}}
        \notag
        \\
        & \text{ iff } \tuple{H, I} \modelsht \grdstd{(\neg \exists \mathbf{Y}(A_1\wedge \dots \wedge A_n))^\mathbf{Z}_\mathbf{z}}
        \notag
        \\
        & \text{ iff } \tuple{H, I} \modelsht \neg \grdstd{\exists \mathbf{Y}(A_1\wedge \dots \wedge A_n)^\mathbf{Z}_\mathbf{z}}
        \notag
        \\
        & \text{ iff } \tuple{H, I} \modelsht \neg \{(A_1)^\mathbf{YZ}_\mathbf{yz}\wedge \dots \wedge (A_n)^\mathbf{YZ}_\mathbf{yz} \mid \mathbf{y} \in |I| \}^\vee
        \label{eq:1:lem:tau.star.negation}
\\[5pt]
    \tuple{H, I} \modelsht & \tau((\bot: A_1, \dots, A_n)^\mathbf{Z}_\mathbf{z})
    \notag
        \\
         & \text{ iff } \tuple{H, I} \modelsht \tau((\bot: A_1, \dots, A_n)^\mathbf{Z}_\mathbf{z})
         \notag
         \\
         & \text{ iff } \tuple{H, I} \modelsht \neg\{ \tau((A_1, \dots, A_n)^\mathbf{YZ}_\mathbf{yz})  \mid \mathbf{y} \in |I| \}^\vee
         \notag
        \\
        & \text{ iff } \tuple{H, I} \modelsht \neg\{ \tau((A_1)^\mathbf{YZ}_\mathbf{yz}) \wedge \dots \wedge \tau((A_n)^\mathbf{YZ}_\mathbf{yz})  \mid \mathbf{y} \in |I| \}^\vee
        \label{eq:2:lem:tau.star.negation}
    \end{align}
    Finally, by Lemma~\ref{lem:tau.star.atom}, conditions~\eqref{eq:1:lem:tau.star.negation} and~\eqref{eq:2:lem:tau.star.negation} are equivalent and, thus, the lemma holds.
\end{proof}

\begin{lemma}
\label{lem.tau.star.double.negation}
    Let~$\tuple{H, I}$ be a standard HT-interpretation and $\mathbf{Z}$ a list of global variables.
For any literal of the form
    \begin{align*}
        not\ not\ A,
    \end{align*}
    where $A$ is an atomic formula, $\tuple{H, I} \modelsht \grdstd{\taustar(not\ not\ A)}$ iff $\tuple{H, I} \modelsht \tau(not\ not\ A)$.
\end{lemma}

\begin{proof}
    \begin{align}
        \tuple{H, I} \modelsht \ &\grdstd{\taustar(not\ not\ A)}
        \notag
        \\
        & \text{ iff } \tuple{H, I} \modelsht \grdstd{\neg\neg A}
        \notag
        \\
        & \text{ iff } \tuple{H, I} \modelsht \neg \neg \grdstd{A}
        \label{eq:1:lem:tau.star.double.negation}
\\[5pt]
    \tuple{H, I} \modelsht \ &\tau(not\ not\ A)
        \notag
        \\
        & \text{ iff } \tuple{H, I} \modelsht \neg \neg \tau(A)
        \label{eq:2:lem:tau.star.double.negation}
    \end{align}
    Finally, by Lemma~\ref{lem:tau.star.atom}, conditions~\eqref{eq:1:lem:tau.star.double.negation} and~\eqref{eq:2:lem:tau.star.double.negation} are equivalent and, thus, the lemma holds.
\end{proof}

In Lemmas~\ref{lem:tau.star.agg.single.interpretation} and~\ref{lem:tau.star.agg.ht.interpretation} below, every condition of an aggregate element, after its variables are replaced by precomputed terms, is a ground atomic formula~$A$ whose terms are asp\nobreakdash-terms.
Since~$\taustar(A)$ is~$A$, by Lemmas~\ref{lem:ht_interpretation_grdstd} and~\ref{lem:tau.star.atom}, every standard HT\nobreakdash-interpretation~$\tuple{H,I}$ satisfies~$A$ iff it satisfies~$\tau(A)$.
Applying this to~$\tuple{I,I}$, by Lemma~\ref{lem:ht.equal.worlds}, every standard interpretation~$I$ satisfies~$A$ iff it satisfies~$\tau(A)$.
Hence, in the proofs of these lemmas, we can replace each formula~$\tau(\mathbf{l^{Y}_{y}})$ in~\eqref{eq:tau.star.agg.formula} by~$\mathbf{l^{Y}_{y}}$.

\begin{lemma}
    \label{lem:tau.star.agg.single.interpretation.aux}
    Let~$I$ be a standard model of~$\mathit{SET}(\Pi)$.
Let~$\texttt{\#}op\{E\}\prec u$ be an aggregate atom occurring in~$\Pi$, where $E$ is an aggregate element with list of conditions~$\mathbf{L}$, let~$\mathbf{X}$ be a list of variables in $E$, $\mathbf{x}$ a list of precomputed terms of the same length as~$\mathbf{X}$, and $\mathbf{Y}$ the list of variables in~$E$ that do not occur in~$\mathbf{X}$, in lexicographic order.
Let~$G$ be~$E^\mathbf{X}_\mathbf{x}$ and
    $$
    \Delta_I = \{ \mathbf{y}\in \Psi_G \mid I \modelsp \mathbf{L^{YX}_{yx}} \}.
    $$
    Then,
    \begin{align*}
        s_{E/\mathbf{X}}(\mathbf{x})^I
        \quad
        &= \quad \{ \ \mathit{tuple}(\mathbf{d}) \mid \mathbf{d} \in [\Delta_I] \ \}.
    \end{align*}
\end{lemma}

\begin{proof}
    Since~$I$ satisfies~$\mathit{SET}(\Pi)$ and~$\#op(E)\prec u$ occurs in~$\Pi$, it follows that~$I$ satisfies~\eqref{eq:axiom.set.definition}.
Therefore, for every domain element~$d_t$ of the sort tuple, we get
    \begin{gather*}
    d_t \in s_{E/\mathbf{X}}(\mathbf{x})^I
    \text{ iff there is a list~$\mathbf{y}$ of domain elements of the sort program}
    \\
    \text{such that } d_t = \mathit{tuple}(\mathbf{t}^{\mathbf{YX}}_{\mathbf{yx}})^I \text{ and }I \modelsp \mathbf{L^{YX}_{yx}}
    \end{gather*}
    and, thus,
    \begin{align*}
        s_{E/\mathbf{X}}(\mathbf{x})^I
        \quad &= \quad \{  \ \mathit{tuple}(\mathbf{t}^{\mathbf{YX}}_{\mathbf{yx}})^I \hspace{8pt} \mid \mathbf{y} \in \Delta_I \text{ and } \mathit{tuple}(\mathbf{t}^{\mathbf{YX}}_{\mathbf{yx}})^I \text{ is defined} \ \}
        \\
        &= \quad \{  \ \mathit{tuple}((\mathbf{t}^{\mathbf{YX}}_{\mathbf{yx}})^I) \mid \mathbf{y} \in \Delta_I \text{ and } (\mathbf{t}^{\mathbf{YX}}_{\mathbf{yx}})^I \text{ is defined} \ \}
    \end{align*}
    Note that
    $$
    [\Delta_I]
    \quad=\quad
    \bigcup\{ \ [(\mathbf{t}^{\mathbf{X}}_{\mathbf{x}})^{\mathbf{Y}}_{\mathbf{y}}] \mid \mathbf{y} \in \Delta_I \ \}
    \quad=\quad
    \bigcup\{ \ [\mathbf{t}^{\mathbf{YX}}_{\mathbf{yx}}] \mid \mathbf{y}\in \Delta_I \ \}
    $$
    and, by Lemma~\ref{lem:standard_interpretation_tuple_value}, the latter is equal to
    \begin{align*}
        \{ \ (\mathbf{t}^{\mathbf{YX}}_{\mathbf{yx}})^I \mid \mathbf{y} \in \Delta_I \text{ and } (\mathbf{t}^{\mathbf{YX}}_{\mathbf{yx}})^I \text{ is defined} \ \}
    \end{align*}
    Thus,
    \begin{align*}
        s_{E/\mathbf{X}}(\mathbf{x})^I
        \quad
        &= \quad \{ \ \mathit{tuple}(\mathbf{d}) \mid \mathbf{d} \in [\Delta_I] \ \}.
        \qedhere
    \end{align*}
\end{proof}

\begin{lemma}
    \label{lem:tau.star.agg.single.interpretation}
Let~$I$ be a standard model of~$\mathit{SET}(\Pi)$.
For any aggregate literal~$\texttt{\#}op\{E\}\prec u$
    occurring in~$\Pi$, where $E$ is an aggregate element, $\mathbf{X}$ is a list of  variables in $E$, $\mathbf{x}$ is a list of precomputed terms of the same length as~$\mathbf{X}$ and~$u$ is a ground term
    \begin{align}
    I \modelsp op(s_{E/\mathbf{X}}(\mathbf{x}))\prec u \text{ iff } I \modelsp \eqref{eq:tau.star.agg.formula}
    \label{eq:2:lem:tau.star.agg.single.interpretation}
    \end{align}
\end{lemma}

\begin{proof}
    Let~$\mathbf{Y}$, $G$ and~$\Delta_I$ be as in Lemma~\ref{lem:tau.star.agg.single.interpretation.aux}, and let~$F_I$ be the formula
    $$
    \bigwedge_{y\in \Delta_I} \mathbf{L^{YX}_{yx}} \rightarrow \bigvee_{y \in \Psi_{G} \backslash \Delta_I} \mathbf{L^{YX}_{yx}}
    $$
    Then, $I \not\modelsp F_I$.
Furthermore, by Lemma~\ref{lem:tau.star.agg.single.interpretation.aux}, we get
    \begin{align*}
        s_{E/\mathbf{X}}(\mathbf{x})^I
        \quad
        &= \quad \{ \ \mathit{tuple}(\mathbf{d}) \mid \mathbf{d} \in [\Delta_I] \ \}.
    \end{align*}
Consequently, we have
    \begin{align*}
        I  \modelsp \eqref{eq:tau.star.agg.formula} & \text{ iff } F_I \text{ is not a conjunctive term of \eqref{eq:tau.star.agg.formula}} \\
        & \text{ iff } \Delta_I \text{ justifies } op(E^\mathbf{X}_\mathbf{x})\prec u \\
        & \text{ iff } \hat{op}[\Delta_I] \prec v \text{ for some } v \in [u] \\
        & \text{ iff } \hat{op}(\{ \mathbf{t} \mid \mathit{tuple}(\mathbf{t}) \text{ belongs to } s_{E/\mathbf{X}}(\mathbf{x})^I \}) \prec v \text{ for some } v \in [u] \\
        & \text{ iff } \hat{op}(s_{E/\mathbf{X}}(\mathbf{x})^I) \prec v \text{ for some } v \in [u]
    \end{align*}
    By Lemma~\ref{lem:standard_interpretation_value}, the latter is equivalent to
    \begin{align*}
        \text{ iff $u^I$ is defined and } \hat{op}(s_{E/\mathbf{X}}(\mathbf{x})^I) \prec u^I
    \end{align*}
    which is equivalent to $I \modelsp op(s_{E/\mathbf{X}}(\mathbf{x})) \prec u$ since $u$ is a ground term.
\end{proof}

\begin{lemma}
    \label{lem:tau.star.agg.ht.interpretation}
    Let~$\tuple{H, I}$ be a standard model of~$\mathit{SET}(\Pi)$.
For any aggregate atom~$\texttt{\#}op\{E\}\prec u$
    occurring in~$\Pi$, where $E$ is an aggregate element, $\mathbf{X}$ is a list of  variables in $E$, $\mathbf{x}$ is a list of precomputed terms of the same length as~$\mathbf{X}$ and~$u$ is a ground term
    \begin{align}
    \tuple{H, I} \modelsht op(s_{E/\mathbf{X}}(\mathbf{x}))\prec u \text{ iff } \tuple{H, I} \modelsht \eqref{eq:tau.star.agg.formula}
    \label{eq:0:lem:tau.star.agg.ht.interpretation}
    \end{align}
\end{lemma}

\begin{proof}
    We will procede by cases.
\noindent\emph{Case 1. ${I\not \modelsp op(s_{E/\mathbf{X}}(\mathbf{x}))\prec u}$}.
By Lemma~\ref{lem:tau.star.agg.single.interpretation} it follows that $I \not \modelsp \eqref{eq:tau.star.agg.formula}$.
    Therefore, ${\tuple{H, I} \not \modelsht op(s_{E/\mathbf{X}}(\mathbf{x}))\prec u}$ and $\tuple{H, I} \not \modelsht \eqref{eq:tau.star.agg.formula}$.
\noindent\emph{Case 2. $I \modelsp op(s_{E/\mathbf{X}}(\mathbf{x}))\prec u$}.
By Lemma~\ref{lem:tau.star.agg.single.interpretation} it follows that $I \modelsp \eqref{eq:tau.star.agg.formula}$.
Let~$\mathbf{Y}$, $G$ and~$\Delta_I$ be as in Lemma~\ref{lem:tau.star.agg.single.interpretation.aux}, and let
    $$
    \Delta_{\tuple{H, I}} = \{ \mathbf{y}\in \Psi_G \mid \tuple{H, I} \modelsht \mathbf{L^{YX}_{yx}} \}
    $$
    and $F_{\tuple{H, I}}$ be the formula
    $$
    \bigwedge_{y\in \Delta_{\tuple{H, I}}} \mathbf{L^{YX}_{yx}} \rightarrow \bigvee_{y \in \Psi_{G} \backslash \Delta_{\tuple{H, I}}} \mathbf{L^{YX}_{yx}}
    $$
    Then, $\tuple{H, I} \not\modelsht F_{\tuple{H, I}}$.
Furthermore, since~$\tuple{H, I}$ satisfies~$\mathit{SET}(\Pi)$ and ${\#op(E)\prec u}$ occurs in~$\Pi$, it follows that~$\tuple{H, I}$ satisfies~\eqref{eq:axiom.set.definition}.
By Lemma~\ref{lem:ht-biconditional}, this implies that, for every domain element~$d_t$ of the sort tuple, we get
    \begin{gather}
        \begin{gathered}
               d_t \in s_{E/\mathbf{X}}(\mathbf{x})^I
    \text{ iff there is a list~$\mathbf{y}$ of domain elements}
    \\
    \text{of the sort program such that }
    d_t = \mathit{tuple}(\mathbf{t}^{\mathbf{YX}}_{\mathbf{yx}})^I \text{ and } I \modelsp \mathbf{L^{YX}_{yx}}
        \end{gathered}
        \label{eq:1:lem:tau.star.agg.ht.interpretation}
    \end{gather}
    and,
    \begin{gather}
        \begin{gathered}
                d_t \in s_{E/\mathbf{X}}(\mathbf{x})^H
    \text{ and } d_t \in s_{E/\mathbf{X}}(\mathbf{x})^I
    \text{ iff there is a list~$\mathbf{y}$ of domain}
    \\
    \text{elements of the sort program s.t. }
    d_t = \mathit{tuple}(\mathbf{t}^{\mathbf{YX}}_{\mathbf{yx}})^I \text{ and } \tuple{H,I} \modelsp \mathbf{L^{YX}_{yx}}
        \end{gathered}
        \label{eq:2:lem:tau.star.agg.ht.interpretation}
    \end{gather}
    From~\eqref{eq:1:lem:tau.star.agg.ht.interpretation} and Lemma~\ref{lem:standard_interpretation_tuple_value}, it follows that
    \begin{align*}
        s_{E/\mathbf{X}}(\mathbf{x})^I
        \quad
        &= \quad \{ \ \mathit{tuple}(\mathbf{d}) \mid \mathbf{d} \in [\Delta_I] \ \}.
    \end{align*}
    Furthermore, from Proposition~\ref{prop:clingo.sets}, it follows that~$s_{E/\mathbf{X}}(\mathbf{x})^H \subseteq s_{E/\mathbf{X}}(\mathbf{x})^I$.
Then, for every domain element~$d_t$ of the sort tuple such that~$d_t \in s_{E/\mathbf{X}}(\mathbf{x})^I$, we can simplify~\eqref{eq:2:lem:tau.star.agg.ht.interpretation} as follows:
    \begin{gather}
        \begin{gathered}
        d_t \in s_{E/\mathbf{X}}(\mathbf{x})^H
    \text{ iff there is a list~$\mathbf{y}$ of domain}
    \\
    \text{elements of the sort program s.t. }
    d_t = \mathit{tuple}(\mathbf{t}^{\mathbf{YX}}_{\mathbf{yx}})^I \text{ and } \tuple{H,I} \modelsp \mathbf{L^{YX}_{yx}}
        \end{gathered}
        \label{eq:3:lem:tau.star.agg.ht.interpretation}
    \end{gather}
    and, thus,
    \begin{align*}
        s_{E/\mathbf{X}}(\mathbf{x})^H
        & \quad = \quad \{ \mathit{tuple}(\mathbf{t}^{\mathbf{YX}}_{\mathbf{yx}})^H \mid \mathbf{y} \in \Delta_{\tuple{H, I}} \text{ and } \mathit{tuple}(\mathbf{t}^\mathbf{YX}_{\mathbf{yx}})^H \text{ is defined}\ \} \\
        & \quad = \quad \{ {tuple}((\mathbf{t}^{\mathbf{YX}}_{\mathbf{yx}})^H) \mid \mathbf{y} \in \Delta_{\tuple{H, I}} \text{ and } (\mathbf{t}^\mathbf{YX}_{\mathbf{yx}})^H \text{ is defined}\ \}
\end{align*}
Note that
    $$
    [\Delta_{\tuple{H, I}}]
    \quad=\quad
    \bigcup\{ \ [(\mathbf{t}^{\mathbf{X}}_{\mathbf{x}})^{\mathbf{Y}}_{\mathbf{y}}] \mid \mathbf{y} \in \Delta_{\tuple{H, I}} \ \}
    \quad=\quad
    \bigcup\{ \ [\mathbf{t}^{\mathbf{YX}}_{\mathbf{yx}}] \mid \mathbf{y}\in \Delta_{\tuple{H, I}} \ \}
    $$
    and, by Lemma~\ref{lem:ht_standard_interpretation_tuple_value}, the latter is equal to
    \begin{align*}
        \{ \ (\mathbf{t}^{\mathbf{YX}}_{\mathbf{yx}})^H \mid \mathbf{y} \in \Delta_{\tuple{H, I}} \text{ and } (\mathbf{t}^{\mathbf{YX}}_{\mathbf{yx}})^H \text{ is defined} \ \}
    \end{align*}
    Thus,
    \begin{align*}
        s_{E/\mathbf{X}}(\mathbf{x})^H
        \quad
        &= \quad \{ \ \mathit{tuple}(\mathbf{d}) \mid \mathbf{d} \in [\Delta_{\tuple{H, I}}] \ \}.
    \end{align*}
Consequently, we have
    \begin{align*}
        \tuple{H, I}  \modelsht \eqref{eq:tau.star.agg.formula} & \text{ iff } F_{\tuple{H, I}} \text{ is not a conjunctive term of \eqref{eq:tau.star.agg.formula}} \\
        & \text{ iff } \Delta_{\tuple{H, I}} \text{ justifies } op(E^\mathbf{X}_\mathbf{x})\prec u \\
        & \text{ iff } \hat{op}[\Delta_{\tuple{H, I}}] \prec v \text{ for some } v \in [u] \\
        & \text{ iff } \hat{op}(\{ \mathbf{t} \mid \mathit{tuple}(\mathbf{t}) \text{ belongs to } s_{E/\mathbf{X}}(\mathbf{x})^H \}) \prec v \text{ for some } v \in [u] \\
        & \text{ iff } \hat{op}(s_{E/\mathbf{X}}(\mathbf{x})^H) \prec v \text{ holds for some } v \in [u]
    \end{align*}
    By Lemma~\ref{lem:standard_interpretation_value}, the latter is equivalent to
    \begin{align*}
        \text{ iff $u^H$ is defined and } \hat{op}(s_{E/\mathbf{X}}(\mathbf{x})^H) \prec u^H \text{ holds}
    \end{align*}
    which is equivalent to $H \modelsp op(s_{E/\mathbf{X}}(\mathbf{x})) \prec u$ since $u$ is a ground term. From our assumption, $I \modelsp op(s_{E/\mathbf{X}}(\mathbf{x})) \prec u$.
Thus
    ${\tuple{H, I} \modelsht op(s_{E/\mathbf{X}}(\mathbf{x})) \prec u}$.\end{proof}

\begin{lemma}
    \label{lem:infinitary.implication.conjunction}
    Let $\tuple{H, I}$ be a standard HT-interperation.
    Let $F$ and $G$ be infinitary fomulas and let $\mathbf{v}$ be a tuple of
    precomputed terms, and let $\mathbf{t}$ be a tuple of ground terms of the same length as $\mathbf{v}$.
    Then for a tuple of precomputed terms $\mathbf{r}$ of the same length as~$\mathbf{t}$,
    $\tuple{H, I}$ satisfies
    \begin{align}
        \label{eq:infinitary_set_form}
        \{F \rightarrow G^\mathbf{v}_\mathbf{r} \mid \mathbf{r} \in [\mathbf{t}] \}^\wedge
    \end{align}
    iff~$\tuple{H, I}$ satisfies
    \begin{align}
        \label{eq:big_wedge_form}
        F \rightarrow \bigwedge_{\mathbf{r} \in [\mathbf{t}]} G^\mathbf{v}_\mathbf{r}
    \end{align}
\end{lemma}

\begin{proof}
\emph{Left-to-right.}
Assume $\tuple{H, I} \modelsht \eqref{eq:infinitary_set_form}$.
Then, every~$\mathbf{r}\in [\mathbf{t}]$ satisfies~$\tuple{H, I} \modelsht F \rightarrow G^\mathbf{v}_\mathbf{r}$.
This implies that every~$\mathbf{r}\in [\mathbf{t}]$ satisfies
\begin{itemize}
    \item $I \modelsp F \rightarrow G^{\mathbf{v}}_{\mathbf{r}}$, and
    \item $\tuple{H, I}\modelsht F$ implies~$\tuple{H, I}\modelsht G^{\mathbf{v}}_{\mathbf{r}}$
\end{itemize}
Assume $I \modelsp F$.
Since~$I \modelsp F \rightarrow G^{\mathbf{v}}_{\mathbf{r}}$ for every~$\mathbf{r}\in[\mathbf{t}]$, it follows that $I \modelsp G^{\mathbf{v}}_{\mathbf{r}}$ for every~$\mathbf{r}\in[\mathbf{t}]$.
Hence,~$I \modelsp \bigwedge_{\mathbf{r} \in [\mathbf{t}]} G^\mathbf{v}_\mathbf{r}$ and, thus, $I \modelsp \eqref{eq:big_wedge_form}$.
Assume now that~$\tuple{H, I}\modelsht F$.
Since $\tuple{H, I}\not\modelsht F$ or~$\tuple{H, I}\modelsht G^{\mathbf{v}}_{\mathbf{r}}$ for every~$\mathbf{r}\in[\mathbf{t}]$, it follows that $\tuple{H, I}\modelsht G^{\mathbf{v}}_{\mathbf{r}}$ for every~$\mathbf{r}\in[\mathbf{t}]$.
Thus,~$\tuple{H, I}\modelsht \bigwedge_{\mathbf{r} \in [\mathbf{t}]} G^\mathbf{v}_\mathbf{r}$ and, thus, $\tuple{H, I}\modelsht \eqref{eq:big_wedge_form}$.
\\\\\noindent\emph{Right-to-left.} Assume $\tuple{H, I} \modelsht \eqref{eq:big_wedge_form}$.
It follows that $I \modelsp \eqref{eq:big_wedge_form}$ and either
\begin{itemize}
    \item $\tuple{H, I}\modelsht F$ implies $\tuple{H, I}\modelsht \bigwedge_{\mathbf{r} \in [\mathbf{t}]} G^\mathbf{v}_\mathbf{r}$,
\end{itemize}
Assume~$I \modelsht F$. It follows that $I \modelsp \bigwedge_{\mathbf{r}\in[\mathbf{t}]}G^{\mathbf{v}}_{\mathbf{r}}$.
Assume now that~$\tuple{H, I}\modelsht F$.
It follows that~$\tuple{H, I}\modelsht \bigwedge_{\mathbf{r}\in[\mathbf{t}]}G^{\mathbf{v}}_{\mathbf{r}}$ and, thus, $\tuple{H, I}\modelsht G^{\mathbf{v}}_{\mathbf{r}}$ for every~$\mathbf{r}\in[\mathbf{t}]$.
Hence,~$\tuple{H, I}\modelsht F \rightarrow G^{\mathbf{v}}_{\mathbf{r}}$ for every~$\mathbf{r}\in[\mathbf{t}]$ and, thus, $\tuple{H, I} \modelsht \eqref{eq:infinitary_set_form}$.
\end{proof}

\begin{lemma}
    \label{lem:tau_star_normal_rule}
    Let $R$ be a rule in $\Pi$ of the form~\eqref{eq:rule.expression} where $Hd$ is an atom.
Let $\tuple{H, I}$ be a standard HT-interpretation that satisfies~$\mathit{SET}(\Pi)$.

    $\tuple{H, I} \modelsht \grdstd{\tau^*(R)}$ iff $\tuple{H, I} \modelsht \tau(R)$
\end{lemma}

\begin{proof}
    Let~$\mathit{Body}$ be the conjunction~$B_1 \wedge \dotsc \wedge B_n$ of the literals in the body of~$R$.
Then, we can rewrite~$\tau^*(R)$ as follows:
    \begin{gather*}
        \grdstd{\forall \mathbf{V}\mathbf{Z}(\taustar(\mathit{Body}) \wedge \mathbf{V} = \mathbf{t} \rightarrow p(\mathbf{V}))}
        \\
        \{\grdstd{\taustar(\mathit{Body})^{\mathbf{Z}}_{\mathbf{z}} \wedge (\mathbf{v} = \mathbf{t})^{\mathbf{Z}}_{\mathbf{z}} \rightarrow p(\mathbf{v})} \mid \mathbf{v} \in (|I|^{\sortprogram})^{|\mathbf{V}|},\, \mathbf{z} \in (|I|^{\sortprogram})^{|\mathbf{Z}|} \}^\wedge
        \\
        \{\grdstd{\taustar(\mathit{Body})^{\mathbf{Z}}_{\mathbf{z}}}  \wedge \grdstd{\mathbf{v} = \mathbf{t}^{\mathbf{Z}}_{\mathbf{z}}} \rightarrow \grdstd{p(\mathbf{v})}
        \mid \mathbf{v} \in (|I|^{\sortprogram})^{|\mathbf{V}|},\, \mathbf{z} \in (|I|^{\sortprogram})^{|\mathbf{Z}|} \}^\wedge
    \end{gather*}
where~$\mathbf{Z}$ is the list of global variables in~$R$ in lexicographic order, and
    $\mathbf{V}$ is a list of distinct fresh variables of the same length as $\mathbf{t}$.
These are all the free variables of~$\taustar(\mathit{Body}) \wedge \mathbf{V} = \mathbf{t} \rightarrow p(\mathbf{V})$:
    a variable of~$R$ that is not global occurs only in literals of the form~$\mathit{not}\ (A_1, \dotsc, A_l)$, where~$\taustar$ binds it by~$\exists\mathbf{Y}$, or in aggregate elements, where it does not occur in the translation~$\mathit{op}(s_{E/\mathbf{X}}(\mathbf{X})) \prec u$.
Hence, the instances of~$R$ used by~$\tau$, which replace the global variables of~$R$ by precomputed terms, correspond to the elements~$\mathbf{z}$ above.
Since~$\mathbf{v}$ and~$\mathbf{t}^{\mathbf{Z}}_{\mathbf{z}}$ are lists of ground terms that contain no symbols from~$\P \cup \F$, each equality in~$\grdstd{\mathbf{v} = \mathbf{t^Z_z}}$ is replaced by~$\top$ or~$\bot$, and thus~$\grdstd{\mathbf{v} = \mathbf{t^Z_z}}$ is satisfied by~$\tuple{H, I}$ iff~$I \modelsp \mathbf{v} = \mathbf{t^Z_z}$, that is, iff~$\mathbf{(t^Z_z)}^I$ is defined and equal to~$\mathbf{v}$.
By Lemma~\ref{lem:standard_interpretation_tuple_value},
    this holds iff~$\mathbf{v} \in [\mathbf{t^Z_z}]$.
Hence, $\tau^*(R)$ is equivalent to
    \begin{align*}
        \{\grdstd{\taustar(\mathit{Body})^{\mathbf{Z}}_{\mathbf{z}}} \rightarrow \grdstd{p(\mathbf{v})} \mid \mathbf{v} \in [\mathbf{t^{\mathbf{Z}}_{\mathbf{z}}}], \mathbf{z} \in (|I|^{\sortprogram})^{|\mathbf{Z}|} \}^\wedge
    \end{align*}
    Each literal~$B_i$ is an atomic formula, a literal of the form~$\mathit{not}\ (A_1, \dotsc, A_l)$ or~$\mathit{not}\ \mathit{not}\ A$, or an aggregate atom.
Hence, by Lemmas~\ref{lem:tau.star.atom}, \ref{lem:tau.star.negation}, \ref{lem.tau.star.double.negation} and~\ref{lem:tau.star.agg.ht.interpretation}, $\tuple{H,I}$ satisfies~$\grdstd{\taustar(\mathit{Body})^{\mathbf{Z}}_{\mathbf{z}}}$ iff it satisfies~$\tau({\mathit{Body}}^{\mathbf{Z}}_{\mathbf{z}})$.
Since these formulas occur in the antecedent of an implication, we also need that~$I$ satisfies one iff it satisfies the other.
By Proposition~\ref{prop:persistence}, $I$ satisfies~$\mathit{SET}(\Pi)$ and, by Lemma~\ref{lem:ht.equal.worlds}, so does the standard HT\nobreakdash-interpretation~$\tuple{I,I}$.
Then, the same lemmas applied to~$\tuple{I,I}$, together with Lemma~\ref{lem:ht.equal.worlds}, show that~$I$ satisfies~$\grdstd{\taustar(\mathit{Body})^{\mathbf{Z}}_{\mathbf{z}}}$ iff it satisfies~$\tau({\mathit{Body}}^{\mathbf{Z}}_{\mathbf{z}})$.
Therefore, the latter formula is equivalent to:
\begin{align*}
        \{\tau({\mathit{Body}}^{\mathbf{Z}}_{\mathbf{z}}) \rightarrow p(\mathbf{v}) \mid \mathbf{v} \in [\mathbf{t^{\mathbf{Z}}_{\mathbf{z}}}], \mathbf{z} \in (|I|^{\sortprogram})^{|\mathbf{Z}|} \}^\wedge
    \end{align*}
This can be rewritten as:
    \begin{align}
        \label{eq:tau.rule.equation.initial}
        \{\{\tau({\mathit{Body}}^{\mathbf{Z}}_{\mathbf{z}}) \rightarrow p(\mathbf{v}) \mid \mathbf{v} \in [\mathbf{t^{\mathbf{Z}}_{\mathbf{z}}}] \}^\wedge \mid \mathbf{z} \in (|I|^{\sortprogram})^{|\mathbf{Z}|} \}^\wedge
    \end{align}
The tau translation of the rule $R$ is the following:
    \begin{align*}
        \tau(R)
        & = \{\tau({\mathit{Body}}^\mathbf{Z}_\mathbf{z}  \rightarrow \bigwedge_{\mathbf{v} \in [\mathbf{t^Z_z}]} p(\mathbf{v}) \mid \mathbf{z} \in (|I|^{\sortprogram})^{|\mathbf{Z}|} \}^\wedge \\
        & = \{\tau({\mathit{Body}}^\mathbf{Z}_\mathbf{z}) \rightarrow \bigwedge_{\mathbf{v} \in [\mathbf{t^Z_z}]} p(\mathbf{v}) \mid \mathbf{z} \in (|I|^{\sortprogram})^{|\mathbf{Z}|} \}^\wedge \\
    \end{align*}
From Lemma~\ref{lem:infinitary.implication.conjunction}, the latter is equivalent to~\eqref{eq:tau.rule.equation.initial} and the lemma holds.
\end{proof}

\begin{lemma}
    \label{lem:tau_star_constraint_rule}
    Let $R$ be a rule in $\Pi$ of the form~\eqref{eq:rule.expression} where $Hd$ is $\bot$. Let $\tuple{H, I}$ be a standard HT-interpretation that satisfies~$\mathit{SET}(\Pi)$.

    $\tuple{H, I} \modelsht \grdstd{\taustar(R)}$ iff $\tuple{H, I} \modelsht \tau(R)$
\end{lemma}

\begin{proof}
Let~$\mathit{Body}$ be the conjunction~$B_1 \wedge \dotsc \wedge B_n$ of the literals in the body of~$R$.
As in the proof of Lemma~\ref{lem:tau_star_normal_rule}, both~$\tuple{H,I}$ and~$I$ satisfy~$\grdstd{\taustar(\mathit{Body})^{\mathbf{Z}}_{\mathbf{z}}}$ iff they satisfy~$\tau({\mathit{Body}}^{\mathbf{Z}}_{\mathbf{z}})$, which justifies the second equivalence below.
Then, $\tuple{H, I}$ satisfies~$\grdstd{\taustar(R)}$ if and only if:
\begin{align*}
& \phantom{ iff } \tuple{H, I} \modelsht \{ \grdstd{\taustar(Body)^{\mathbf{Z}}_{\mathbf{z}} \rightarrow \bot} \mid \mathbf{z} \in (|I|^{\sortprogram})^{|\mathbf{Z}|} \}^\wedge\\
    & \text{ iff } \tuple{H, I} \modelsht \{ \grdstd{\taustar(Body)^{\mathbf{Z}}_{\mathbf{z}}} \rightarrow \bot \mid \mathbf{z} \in (|I|^{\sortprogram})^{|\mathbf{Z}|} \}^\wedge\\
    & \text{ iff } \tuple{H, I} \modelsht \{ \tau({Body}^{\mathbf{Z}}_{\mathbf{z}}) \rightarrow \bot \mid \mathbf{z} \in (|I|^{\sortprogram})^{|\mathbf{Z}|} \}^\wedge\\
    & \text{ iff } \tuple{H, I} \modelsht \{ \neg (\tau({Body}^{\mathbf{Z}}_{\mathbf{z}}) \mid \mathbf{z} \in (|I|^{\sortprogram})^{|\mathbf{Z}|} \}^\wedge\\
    & \text{ iff } \tuple{H, I} \modelsht \tau(R)\qedhere
\end{align*}
\end{proof}

\begin{lemma}
    \label{lem:tau_star_general_rule}
    Let $R$ be an arbitrary rule in $\Pi$ of the form~\eqref{eq:rule.expression}. Let $\tuple{H, I}$ be a standard HT-interpretation that satisfies~$\mathit{SET}(\Pi)$.

    $\tuple{H, I} \modelsht \grdstd{\taustar(R)}$ iff $\tuple{H, I} \modelsht \tau(R)$
\end{lemma}
\begin{proof}
We procede on the cases of $R$.
\\\noindent\emph{Case 1.} $Hd$ is an atom. This follows directly from Lemma~\ref{lem:tau_star_normal_rule}.
\\\noindent\emph{Case 2.} $Hd$ is $\bot$. This follows directly from Lemma~\ref{lem:tau_star_constraint_rule}.
\\\noindent Thus the lemma holds.
\end{proof}

\begin{lemma}
\label{lem:program_with_tau}

    Let $\Pi$ be a regular program, $\mathcal{P}$ be the set of intensional predicate symbols (all predicate symbols other than comparison, $\in\!\!\!/2$, or $\not\in\!\!\!/2$),
    $\mathcal{F}$ be the set of function symbols corresponding to set symbols.
Let~$\tuple{H, I}$ be a standard HT-interpretation.
Then,
    $$
    \tuple{H, I} \modelsht \tau^* \Pi\text{ iff } \tuple{H, I} \modelsht \mathit{SET}(\Pi) \text{ and }  \tuple{H, I} \modelsht \tau \Pi
    $$
\end{lemma}

\begin{proof}
Since~$\Pi$ is regular, it does not contain rigid function symbols and, thus, $\mathit{RIG}(\Pi)$ is empty.
Hence,
\begin{align*}
    \tuple{H, I} \modelsht \tau^* \Pi
    &\text{ iff } \tuple{H, I} \modelsht \mathit{SET}(\Pi) \cup \{ \tau^* R \mid R \in \Pi \}
    \\
    &\text{ iff } \tuple{H, I} \modelsht \mathit{SET}(\Pi) \cup \{ \grdstd{\tau^* R} \mid R \in \Pi \}
    \\
    &\text{ iff } \tuple{H, I} \modelsht \mathit{SET}(\Pi) \text{ and }  \tuple{H, I} \modelsht \tau \Pi
\end{align*}
The second equivalence follows by Lemma~\ref{lem:ht_interpretation_grdstd}.
For the third, note that both sides require~$\tuple{H, I} \modelsht \mathit{SET}(\Pi)$; under this condition, Lemma~\ref{lem:tau_star_general_rule} applies to every rule~$R$ of~$\Pi$, and~$\tau\Pi$ consists of the formulas~$\tau(R)$ for all~$R$ in~$\Pi$.
\end{proof}
 \subsection{Lemmas and Proofs for Infinitary Logic}

In the following lemmas, for an interpretation~$I$ over a signature~$\sigma$,
let~$\mathcal{I}$ be the set of atomic formulas of~$\sigma^{p}$ satisfied by~$I$.

\begin{lemma}[Proposition~1 by~\citealt{fanhan25a}]
\label{lem:single_interpretation_infinitary}
    Let~$F$ be an infinitary propositional formula of $\sigma^p$.
    Then,~$I \modelsp F$ iff~$\mathcal{I} \models F$
\end{lemma}

\begin{lemma}[Proposition~3 by~\citealt{fanhan25a}]
    \label{lem:ht_to_infinitary}
    Let~$F$ be an infinitary propositional formula of $\sigma^p$. Then~$\tuple{H, I}\modelsht F$ iff~$\mathcal{H} \models F^{\mathcal{I}}$.
\end{lemma}

 \subsection{Lemmas and Proofs for Ordering}

Given interpretations~$H$ and~$I$ of~$\sigma_0$ such that~$H \lesseq I$, we write~$H <^{\mathcal{P\!R}} I$ if~$p^H \neq p^I$ for some intensional predicate symbol~$p$ or~$f^H \neq f^I$ for some rigid function symbol~$f$.

\begin{lemma}
\label{lem:strictly_less_null_f}
Let~$\tuple{H, I}$ be a standard HT-interpretation of~$\sigma_0$ that satisfies~$SET(\Pi)$.
Then,~$H \less I$ iff~$H <^{\mathcal{P\!R}} I$
\end{lemma}
\begin{proof}
\emph{Right-to-left} $H <^{\mathcal{P\!R}} I$ means that there is a predicate symbol~$p$ such that~$p^H \subset p^I$ or a rigid function symbol~$f$ such that~$f^H \neq f^I$, and thus,~$H \less I$.
\\\\\noindent\emph{Left-to-right} $H \less I$ means that either:
\begin{itemize}
    \item $p^H \subset p^I$ for some intensional predicate symbol~$p$, or
    \item $f^H \neq f^I$ for some intensional function symbol~$f$.
\end{itemize}
The first immediately implies that~$H <^{\mathcal{P\!R}} I$.
Similarly, if the intensional function symbol~$f$ such that~$f^H \neq f^I$ is a rigid function symbol, then~$H <^{\mathcal{P\!R}} I$ also holds.
Hence, we can assume that~$f$ is not a rigid function symbol.
Hence, $f$ must be of the form~$s_{E/\mathbf{X}}$ for some aggregate element~$E$ with a list of variables~$\mathbf{X}$.
Since~$\tuple{H,I}$ satisfies~$SET(\Pi)$, it satisfies the following sentences:
\begin{align*}
    &\forall\mathbf{X} T \left(
        \phantom{\neg} T \in s_{E/\mathbf{X}}(\mathbf{X}) \leftrightarrow \exists \mathbf{Y}
        \left(
            T = tuple(t_1, \dots, t_k) \wedge A_1 \wedge \dots \wedge A_l
        \right)
    \right)
    \tag{\ref{eq:axiom.set.definition}}
    \\
    &\forall \mathbf{X} T \left(\neg T \in s_{E/\mathbf{X}}(\mathbf{X}) \to T \notin s_{E/\mathbf{X}}(\mathbf{X}) \right)
    \tag{\ref{eq:set.ht.inclusion}}
\end{align*}
By Proposition~\ref{prop:clingo.sets}, the fact that~$\tuple{H, I}$ satisfies~\eqref{eq:set.ht.inclusion} implies~${s_{E/\mathbf{X}}^H(\mathbf{x}) \subseteq s_{E/\mathbf{X}}^I(\mathbf{x})}$
for every tuple~$\mathbf{x}$ of elements in the domain of~$H$ and~$I$ of the sort program.
Since~$\mathit{TOT}(\Pi) \subseteq \mathit{SET}(\Pi)$, $\tuple{H,I}$ satisfies~\eqref{eq:axiom.total} for~$s_{E/\mathbf{X}}$ and, thus, $s_{E/\mathbf{X}}^H(\mathbf{x})$ and~$s_{E/\mathbf{X}}^I(\mathbf{x})$ are defined for every such tuple~$\mathbf{x}$.
Furthermore, since~$f^H \neq f^I$, there is a tuple~$\mathbf{x}$ such that~$s_{E/\mathbf{X}}^H(\mathbf{x}) \subset s_{E/\mathbf{X}}^I(\mathbf{x})$.
Let~$t$ be an element of the sort tuple such that~$t \in s_{E/\mathbf{X}}^I(\mathbf{x})$ and~$t \notin s_{E/\mathbf{X}}^H(\mathbf{x})$.
Since~$\tuple{H, I}$ satisfies~\eqref{eq:axiom.set.definition}, there is a tuple of precomputed terms~$\mathbf{y}$ such that
${t = tuple((t_1)^{\mathbf{XY}}_{\mathbf{xy}}, \dots, (t_k)^{\mathbf{XY}}_{\mathbf{xy}})}$ and~$I$ satisfies~$A_1 \wedge \dots \wedge A_l$ but~$\tuple{H, I}$ does not satisfy~$A_1 \wedge \dots \wedge A_l$.
Hence, the formula~$t = \mathit{tuple}((t_1)^{\mathbf{XY}}_{\mathbf{xy}}, \dots, (t_k)^{\mathbf{XY}}_{\mathbf{xy}}) \wedge A_1 \wedge \dots \wedge A_l$ holds in~$I$ but not in~$H$.
This formula contains no set functions, so~$H$ and~$I$ must differ on some intensional predicate or rigid function symbol occurring in it and, thus,~$H <^{\mathcal{P\!R}} I$.
\end{proof}

\begin{lemma}\label{lem:ht.leq.atoms}
    Let~$\tuple{H, I}$ be a standard HT-interpretation of~$\sigma_0$ that satisfies~$SET(\Pi)$ and~$\mathit{RIG}(\Pi)$. Then,~$H \less  I$ iff~$H^\downarrow \subset I^\downarrow$.
\end{lemma}

\begin{proof}
By Lemma~\ref{lem:strictly_less_null_f}, since $\tuple{H,I}$ is a standard
HT-interpretation of $\sigma_0$ satisfying $SET(\Pi)$, we have
\[
    H \less I
    \quad\text{iff}\quad
    H <^{\mathcal{P\!R}} I .
\]
Thus, it is sufficient to show that
\[
    H <^{\mathcal{P\!R}} I
    \quad\text{iff}\quad
    H^\downarrow \subset I^\downarrow.
\]

\noindent \emph{Left-to-right.}
Assume $H <^{\mathcal{P\!R}} I$. Then, every ground atom satisfied by~$H$
is also satisfied by~$I$ (for atoms of the form~$f(\mathbf{t}) = t'$, this follows from~$\mathit{RIG}(\Pi)$ as explained below) and one of the following two conditions hold:
\begin{itemize}
    \item there is some intensional predicate symbol~$p$, $p^H \subset p^I$, or
    \item there is some rigid function symbol~$f$, $f^H \neq f^I$.
\end{itemize}
If the former holds, then for some tuple of ground terms
$\mathbf{t}$, we have $I \models_p p(\mathbf{t})$ and
$H \not\models_p p(\mathbf{t})$.
By definition, this implies that $p(\mathbf{t})$ belongs to $I^\downarrow$ but not to $H^\downarrow$, and $H^\downarrow \subset I^\downarrow$.
Similarly, if the latter holds, then for some tuple of ground terms $\mathbf{t}$ and some ground term~$t'$, we have $I \models_p f(\mathbf{t}) = t'$ and $H \not\models_p f(\mathbf{t}) = t'$ (note that, since~$\tuple{H,I}$ satisfies~$\mathit{RIG}(\Pi)$, by Lemma~\ref{lem:rigid.ht}, $H \models_p f(\mathbf{t}) = t'$ implies~$I \models_p f(\mathbf{t}) = t'$).
By definition, this implies that $f(\mathbf{t}) = t'$ belongs to $I^\downarrow$ but not to $H^\downarrow$, and $H^\downarrow \subset I^\downarrow$.
\\\\\noindent \emph{Right-to-left.}
Assume ${ H^\downarrow\subset I^\downarrow}$. Then every ground atom satisfied by~$H^\downarrow$ is also satisfied by~$I^\downarrow$
and there is some ground atom of the form~$p(\mathbf{t})$ or~$f(\mathbf{t}) = t'$ such that~$p(\mathbf{t})\in I^\downarrow$ and~$p(\mathbf{t})\notin H^\downarrow$, or~$f(\mathbf{t}) = t' \in I^\downarrow$ and~$f(\mathbf{t}) = t' \notin H^\downarrow$.
By definition, this implies that~$I \models_p p(\mathbf{t})$ and~$H \not\models_p p(\mathbf{t})$, or~$I \models_p f(\mathbf{t}) = t'$ and~$H \not\models_p f(\mathbf{t}) = t'$.
Hence, either~$p^H \subset p^I$ or~$f^H \neq f^I$ and, thus,~$H <^{\mathcal{P\!R}} I$.
\end{proof}

\begin{lemma}
\label{lem:aux_lemma_reg_programs}
Let~$\Pi$ be a regular program, let $I$ be a standard interpretation over signature~$\sigma$,
and let $\mathcal I$ be the set of precomputed atoms from $\sigma^p$
satisfied by $I$.
Then,~$I^{\downarrow} = \mathcal{I}$.
\end{lemma}

\begin{proof}
Since~$\Pi$ is a regular program it does not contain assignment rules and, thus, there are no rigid partial functions.
Hence, $I^{\downarrow}$ is the set of atoms~$p(\mathbf{t})$ satisfied by~$I$ such that~$p$ is a predicate symbol occurring in the program and~$\mathbf{t}$ is a tuple of precomputed terms.
The intensional predicate constants of~$\sig$ are exactly the predicate symbols occurring in the program, so this is the set of atoms of~$\sigma^p$ satisfied by~$I$, that is,~$\mathcal{I}$.
Note that atoms formed with comparison symbols are interpreted in the same way by every standard interpretation, but they belong neither to~$I^{\downarrow}$ nor to~$\sigma^p$.
\end{proof}

Let~$\Pi$ be a regular program.
For every set symbol~$E/\mathbf{X}$ of~$\Pi$, the formula~$\mathit{ELM}(T, \mathbf{X})$ contains no set function symbols.
We say that a standard interpretation~$I$ of~$\sigma_0$ is \emph{set-closed} if, for every set function symbol~$s_{E/\mathbf{X}}$ and every tuple~$\mathbf{x}$ of precomputed terms,
\begin{gather}
    s_{E/\mathbf{X}}^I(\mathbf{x}) = \{ d \in |I|^{\mathit{tuple}} \mid I \modelsp \mathit{ELM}(d^*, \mathbf{x}) \}.
    \label{eq:1:lem:set.closed}
\end{gather}
Given such an~$I$, we say that a standard interpretation~$H$ of~$\sigma_0$ is \emph{set-closed relative to}~$I$ if, for every such~$s_{E/\mathbf{X}}$ and~$\mathbf{x}$,
\begin{gather}
    s_{E/\mathbf{X}}^H(\mathbf{x}) = \{ d \in |I|^{\mathit{tuple}} \mid \tuple{H, I} \modelsht \mathit{ELM}(d^*, \mathbf{x}) \}.
    \label{eq:2:lem:set.closed}
\end{gather}
These definitions are not circular, because~$\mathit{ELM}$ contains no set function symbols.

\begin{lemma}
\label{lem:set.closed}
Let~$\Pi$ be a regular program, and let~$H$ and~$I$ be standard interpretations of~$\sigma_0$ that agree on all symbols other than intensional predicate and set function symbols, and such that~$p^H \subseteq p^I$ for every intensional predicate symbol~$p$.
If~$I$ is set-closed and~$H$ is set-closed relative to~$I$, then~$H \lesseq I$ and~$\tuple{H, I}$ satisfies~$\mathit{SET}(\Pi)$.
In particular, every set-closed interpretation satisfies~$\mathit{SET}(\Pi)$.
Furthermore, if~$\tuple{H, I}$ is an HT-interpretation of~$\sigma_0$ and~$I$ is standard, then~$H$ is standard.
\end{lemma}

\begin{proof}
By Proposition~\ref{prop:persistence}, $\tuple{H, I} \modelsht \mathit{ELM}(d^*, \mathbf{x})$ implies~$I \modelsp \mathit{ELM}(d^*, \mathbf{x})$, so~$s_{E/\mathbf{X}}^H(\mathbf{x}) \subseteq s_{E/\mathbf{X}}^I(\mathbf{x})$.
Hence, $\tuple{H, I} \modelsht d^* \in s_{E/\mathbf{X}}(\mathbf{x})$ iff~$H \modelsp d^* \in s_{E/\mathbf{X}}(\mathbf{x})$ iff~$\tuple{H, I} \modelsht \mathit{ELM}(d^*, \mathbf{x})$.
Since~$I \modelsp d^* \in s_{E/\mathbf{X}}(\mathbf{x}) \leftrightarrow \mathit{ELM}(d^*, \mathbf{x})$ by~\eqref{eq:1:lem:set.closed}, Lemma~\ref{lem:ht-biconditional} implies that~$\tuple{H, I}$ satisfies~\eqref{eq:axiom.set.definition}.
For~\eqref{eq:set.ht.inclusion}, if~$\tuple{H, I} \modelsht \neg\, d^* \in s_{E/\mathbf{X}}(\mathbf{x})$, then~$d \notin s_{E/\mathbf{X}}^I(\mathbf{x})$ and, thus, $d \notin s_{E/\mathbf{X}}^H(\mathbf{x})$; therefore, both~$H$ and~$I$ satisfy~$d^* \notin s_{E/\mathbf{X}}(\mathbf{x})$.
Since~$\notin$ is the complement of~$\in$ in every standard interpretation, $I$ also satisfies~\eqref{eq:set.ht.inclusion}.
Set functions are total in~$H$ and~$I$, so~$\tuple{H, I}$ satisfies~$\mathit{TOT}(\Pi)$ and~$s_{E/\mathbf{X}}^H \preceq s_{E/\mathbf{X}}^I$.
Together with~$p^H \subseteq p^I$ for every intensional predicate symbol~$p$, this shows that~$H \lesseq I$.
Taking~$H = I$, it follows that every set-closed interpretation satisfies~$\mathit{SET}(\Pi)$.
For the last statement, the conditions in the definition of standard interpretation only concern the domains and extensional symbols, and~$H \lesseq I$ implies that~$H$ and~$I$ agree on both.
\end{proof}

\begin{proof}[Proof of Theorem~\ref{thm:regular_programs}]
Let $\Pi$ be a regular program, let $I$ be a standard interpretation over signature~$\sigma$,
and let $\mathcal I$ be the set of precomputed atoms from $\sigma^p$
satisfied by $I$.
To show that the answer sets of a regular program~$\Pi$ are exactly its stable models as defined by {\rm\texttt{Abstract Gringo}},
we can show that
$I^\downarrow$ is an answer set of $\Pi$
iff $\mathcal{I}$ is a stable model of $\tau \Pi$.

\emph{Left-to-right.} Assume that~$\mathcal{I}$ is an answer set of~$\Pi$.
Then, there is a model~$I$ of~$\tau^*\Pi$ such that~${I^\downarrow = \mathcal{I}}$, and there does not exist a standard HT-interpretation~$\tuple{H, I}$ that satisfies~$\tau^*\Pi$ with~$H \less I$.
By Lemmas~\ref{lem:program_with_tau} and~\ref{lem:single_interpretation_infinitary},
this implies that~$\mathcal{I} \models \tau\Pi$.
Assume, for the sake of contradiction, that there is an~$\mathcal{H}\subset\mathcal{I}$ such that~$\mathcal{H}\models (\tau\Pi)^{\mathcal{I}}$.
Since~$I$ satisfies~$\mathit{SET}(\Pi)$, by Proposition~\ref{prop:clingo.sets2}, $I$ is set-closed.
Let~$H$ be the standard interpretation that agrees with~$I$ on all symbols other than intensional predicate and set function symbols, such that~$p^H = \{ \mathbf{t} \mid p(\mathbf{t}) \in \mathcal{H} \}$ for every intensional predicate symbol~$p$, and that is set-closed relative to~$I$.
By Lemma~\ref{lem:set.closed}, $\tuple{H, I}$ is a standard HT-interpretation that satisfies~$\mathit{SET}(\Pi)$.
By Lemma~\ref{lem:ht_to_infinitary},
this implies
$\tuple{H, I} \modelsht \tau\Pi$ and, by Lemma~\ref{lem:program_with_tau}, it follows that~$\tuple{H, I} \modelsht \tau^*\Pi$.
By Lemmas~\ref{lem:ht.leq.atoms} and~\ref{lem:aux_lemma_reg_programs}, we get that~$\mathcal{H} \subset \mathcal{I}$ implies~$H \less I$, which is a contradiction with the fact that there is no standard HT-interpretation~$\tuple{H, I}$ that satisfies~$\tau^*\Pi$ with~$H \less I$.

\emph{Right-to-left.} Assume that~$\mathcal{I}$ is a stable model of $\tau \Pi$. Then,~$\mathcal{I}$ is a model of~$\tau\Pi$
and there is no model~$\mathcal{H}$ of~$(\tau\Pi)^{\mathcal{I}}$ with~$\mathcal{H} \subset \mathcal{I}$.
Let~$I$ be the standard interpretation such that~$p^I = \{ \mathbf{t} \mid p(\mathbf{t}) \in \mathcal{I} \}$ for every intensional predicate symbol~$p$ and that is set-closed.
By Lemmas~\ref{lem:aux_lemma_reg_programs} and~\ref{lem:single_interpretation_infinitary}, $I^\downarrow = \mathcal{I}$ and~$I$ satisfies~$\tau\Pi$.
By Lemma~\ref{lem:set.closed},~$I$ satisfies~$SET(\Pi)$.
By Lemma~\ref{lem:program_with_tau}, this implies that~$I$ satisfies~$\tau^*\Pi$.
Assume for the sake of contradiction that there is some HT-interpretation~$\tuple{H, I}$ that satisfies~$\tau^*\Pi$ with~$H \less I$.
By Lemma~\ref{lem:set.closed}, $H$ is standard.
Then since~$\tuple{H, I}$ satisfies~$SET(\Pi)$, by Lemma~\ref{lem:ht.leq.atoms},~$H^{\downarrow}\subset I^{\downarrow} = \mathcal{I}$.
By Lemmas~\ref{lem:program_with_tau} and~\ref{lem:ht_to_infinitary}, it follows
$H^{\downarrow} \models \tau\Pi^{\mathcal{I}}$, which is a contradiction.
\end{proof} \section{Proof of Proposition~\ref{prop:plattening}}
\label{sec:deductive}

In this section, we provide a proof of Proposition~\ref{prop:plattening}.
We relay on a sound natural deduction system for the logic of here-and-there with functions and equality, which is described in the next section.
Then, the soundness of this system is proved in Section~\ref{sec:proof-soundness}.

\subsection{A Natural Deduction System for Quantified Here-and-There with Intensional Functions}
\begin{figure*}
\small
\hrule\medskip
$$\begin{array}{ll}
\!(\forall I)\;\r{\Gamma \seq F(X)}
		{ \ \ \Gamma \seq \forall X\,F(X) \ \ }
&\quad
(\forall E)\;\r	{ \ \ \Gamma \seq \forall X\,F(X) \quad \Delta \seq \E{t} \ \ }
		{\Gamma, \Delta \seq F(t)}
\\ \\
\hbox{where $X$ is not free in~$\Gamma$}
\\ \\
\!(\exists I)\;\r{\ \Gamma \seq F(t) \quad \Delta \seq \E{t}  \ }
		{\Gamma,\Delta \seq \exists X\,F(X)}
&\quad
\!(\exists E)\;\r	{\Gamma \seq \exists X\,F(X) \quad \Delta,F(X) \seq G}
		{\Gamma,\Delta \seq G}
\\ \\
\hbox{where sort$(t)\preceq\;$sort}(X)
    &\quad\hbox{where $X$ is not free in~$\Delta,G$}\\
    \hbox{and $t$ is free for $X$ in $F(X)$}
\end{array}
$$
$$\begin{array}{c}
(Eq)\quad
		\r {\Gamma \seq t_1=t_2 \quad \Delta \seq F(t_1)}
		   {\Gamma,\Delta\seq F(t_2)}
\quad
		\r {\Gamma \seq t_1=t_2 \quad \Delta \seq F(t_2)}
                {\Gamma,\Delta\seq F(t_1)}
\\ \\
\hbox{where $F(t_i)$ is the result of substituting $t_i$ for $X$ in $F(X)$,}\\
\hbox{sort$(t_1)\preceq\;$sort}(X),
\hbox{ sort$(t_2)\preceq\;$sort}(X),
\hbox{and $t_1$, $t_2$ are free for $X$ in $F(X)$}
\end{array}$$
\medskip\hrule\medskip
\caption{Inference rules for quantifiers and equality.}
\label{fig1}
\end{figure*}
In this section, we present a sound natural deduction calculus~$\HTF$ for the language described in Section~\ref{sec:first-order}.
The derivable objects of this system are \emph{sequents\/}\,---\,expressions $\Gamma\seq F$, in which $\Gamma$ is a
finite set of formulas over $\sigma$ (``assumptions''), and~$F$ is a
formula over~$\sigma$.
We write sets of assumptions as lists.
A sequent of the form $\seq F$ will be identified with the formula~$F$.
We use~$\E{t}$ as an abbreviation for~$\exists X\,(t = X)$, where~$X$ is a variable not free in~$t$.

The axioms schemata of~$\HTF$ are
\begin{align}
	&F\seq F,
	\label{axiom:reflexive.seq}
	\\
	&\E{X},
	\label{axiom:existential.var}
	\\
	&A(t) \to t = t,
	\label{axiom:atomic}
	\\
	&\neg\neg t=t \to \neg\neg\E{t}
	\label{axiom:existence.of.value.from.double.negation}
	\\
	&F \vee (F \to G) \vee \neg G,
	\label{axiom:hosoi}
	\\
	&\exists X(F\to \forall X\,F),
	\label{axiom:sqht}
	\\
	&X = Y \vee \neg(X = Y),
	\label{axiom:decidable.equality}
\end{align}
for every formulas~$F,G$; every variables~$X,Y$; every term~$t$; and every atomic formula~$A(t)$
plus the axiom schemata
\begin{align}
	&\forall \boldX\,(p(\boldX) \vee \neg p(\boldX))
	\label{axiom:extensionality.predicates}
	\\
	&\forall \boldX\,( \exists Y\, f(\boldX) = Y \vee \neg \exists Y\, f(\boldX) = Y )
	\label{axiom:extensionality.functions}
\end{align}
for every extensional predicate constant~$p$ and every extensional function constant~$f$.
The inference rules of~$\HTF$ are the usual inference rules of propositional intuitionistic logic~\parencite[Figure~1.1]{lifschitz08a} and rules for quantifiers and equality shown in Figure~\ref{fig1}.
Axiom~\eqref{axiom:existential.var} states that every variable has a value, which is not derivable from the rule ($\exists I$), as it is the case in intuitionistic logic.
Axiom~\eqref{axiom:atomic} states that if an atomic formula is true, then its arguments cannot be undefined.
It is a weaker axiom than the usual ``\emph{truth implies existence}'' principle of negative free logics ($A(t) \to \E{t}$), which is not valid in our setting.
Note also that axiom~\eqref{axiom:atomic} is not valid either if we replace its antecedent by an arbitrary formula.
For instance, $\neg c=c \to c=c$ is not satisfied by an HT\nobreakdash-interpretation where both~$c^H$ and~$c^I$ are undefined.
Axiom~\eqref{axiom:hosoi} and~\eqref{axiom:sqht} are standard axioms of Quantified Here-and-There logic, while axiom~\eqref{axiom:decidable.equality} states that equality is decidable, though only between variables.

A restricted version of the reflexivity of equality axiom, which applies only to variables,
\begin{gather}
X = X,
\label{axiom:reflexive.var}
\end{gather}
and not to arbitrary terms can be derived in~$\HTF$ as follows:
\begin{align}
X = Y &\seq X = Y \tag*{axiom~\eqref{axiom:reflexive.seq}}
\\
X = Y &\seq X = X \tag*{$(\mathit{Eq})$}
\\
&\seq \exists Y\,(X = Y) \tag*{axiom~\eqref{axiom:existential.var}}
\\
&\seq X = X \tag*{$(\exists E)$}
\end{align}

\begin{theorem}
\label{theorem:soundness}
If a formula~$F$ is derivable in~$\HTF$ from a set of formulas~$\Gamma$,
then every HT\nobreakdash-interpretation satisfying~$\Gamma$ also satisfies~$F$.
\end{theorem}

\subsubsection*{Proof of Theorem~\ref{theorem:soundness}}
\label{sec:proof-soundness}

To prove the soundness of~$\HTF$,
we extend the definition of entailment to sequents as follows: we
write
$$\tuple{H,I}\models\Gamma\seq F$$
if
$$\tuple{H,I}\models\uc(\Gamma^\land\to F),$$
where $\Gamma^\land$ is the conjunction of all
formulas in~$\Gamma$, and $\uc$ denotes universal closure.  The soundness of~$\HTF$ is proved by verifying that
\begin{itemize}
\item[(i)]
  every axiom of~$\HTF$ is satisfied by all HT\nobreakdash-interpretations,
  and
\item[(ii)]
  whenever a sequent~$S$ is derived from sequents $S_1,\dots,S_k$ by
  one application of an inference rule of~$\HTF$, every HT\nobreakdash-interpretation
  satisfying $S_1,\dots,S_k$ satisfies~$S$ also.
\end{itemize}
We start by showing that~(i) holds.
It is easy to see that axioms~\eqref{axiom:reflexive.seq}--\eqref{axiom:existential.var}, and~\eqref{axiom:hosoi} are satisfied by all HT\nobreakdash-interpretations.
\\[5pt]
Let us now consider axiom~\eqref{axiom:atomic}.
We use the following lemma, which can be easily verified by induction:

\begin{lemma}\label{lem:subterms.must.have.value}
If~$r^I$ is defined, then $t^I$ is defined for every subterm~$t$ of~$r$.
\end{lemma}
Since the antecedent of~\eqref{axiom:atomic} is an atomic formula, we have two cases to consider.
\emph{Case 1}. Assume that~$\tuple{H,I} \models p(\dots,r,\dots)$ with~$t$ a subterm of~$r$,
then~$r^I$ and~$r^H$ are defined.
Therefore~$t^I$ and~$t^H$ are defined (Lemma~\ref{lem:subterms.must.have.value}) and, thus, $\tuple{H,I} \models t = t$.
\emph{Case 2}. Assume that~$\tuple{H,I} \models r_1 = r_2$ with~$t$ a subterm of~$r_1$ or~$r_2$,
then~$r_1^I$, $r_2^I$, $r_1^H$ and~$r_2^H$ are all defined, $r_1^I$ is equal to~$r_2^I$, and~$r_1^H$ is equal to~$r_2^H$.
Therefore~$t^I$ and~$t^H$ are defined (Lemma~\ref{lem:subterms.must.have.value}) and, thus, $\tuple{H,I} \models t = t$.
\\[5pt]
Let us consider axiom~\eqref{axiom:existence.of.value.from.double.negation}.
Assume that~${\tuple{H,I} \models \neg\neg t=t}$.
By Proposition~\ref{prop:persistence}, it follows that~${I \models t=t}$ and, thus, that $t^I$ is defined.
Hence, there is a domain element~$d$ of the sort of~$t$ such that~$t^I = d$.
Therefore,~$I \models \E{t}$ and, consequently,~$\tuple{H,I} \models \neg\neg \E{t}$ (Proposition~\ref{prop:persistence}).
\\[5pt]
To show that axiom~\eqref{axiom:sqht} is satisfied by all HT\nobreakdash-interpretations,
consider any HT\nobreakdash-interpretation $\tuple{H,I}$.
We show that there is an element~$d$ of the domain of~$I$ of the sort of~$X$ such that
$$\tuple{H,I}\models F(d^*) \to \forall X\,F,$$
that is, such that~$I \models F(d^*) \to \forall X\,F$ and either~$\tuple{H,I}\not\models F(d^*)$ or~$\tuple{H,I}\models \forall X\,F$.
We consider three cases.
\emph{Case 1}. Assume that~$I \not\models \forall X\,F$.
Then, there is an element~$d$ of the domain of~$I$ of the sort of~$X$ such that~$I \not\models F(d^*)$.
Hence, $I \models F(d^*) \to \forall X\,F$ and, by Proposition~\ref{prop:persistence}, $\tuple{H,I}\not\models F(d^*)$.
\emph{Case 2}. Assume that~$\tuple{H,I} \models \forall X\,F$.
Then, $I \models \forall X\,F$ by Proposition~\ref{prop:persistence} and, thus, any element~$d$ of the domain of~$I$ of the sort of~$X$ satisfies the condition.
\emph{Case 3}. Assume that~$I \models \forall X\,F$ and~$\tuple{H,I} \not\models \forall X\,F$.
Then, there is an element~$d$ of the domain of~$I$ of the sort of~$X$ such that~$\tuple{H,I}\not\models F(d^*)$.
Since~$I \models \forall X\,F$, we also have~$I \models F(d^*) \to \forall X\,F$.
\\[5pt]
Let us consider axiom~\eqref{axiom:decidable.equality}.
For any HT\nobreakdash-interpretation $\tuple{H,I}$ and domain elements~$d_1,d_2$ of the sort of~$X$ and~$Y$, respectively,
either~$d_1 = d_2$ or~$d_1 \neq d_2$.
Hence, either~$\tuple{H,I} \models X = Y$ or~$\tuple{H,I} \models \neg(X = Y)$.
\\[5pt]
For axioms~\eqref{axiom:extensionality.predicates} and~\ref{axiom:extensionality.functions}, recall that for extensional symbols both~$H$ and~$I$ interpret them in the same way, thus, it is easy to see these axioms are satisfied by all HT\nobreakdash-interpretations.

\medskip

Let us now show that~(ii) holds.
The proof for the propositional rules is standard.
The proof of~(ii) for the rules for quantifiers and equality uses the following lemma.

\begin{lemma}\label{lem:models.equality.terms.ht}
Let~$F(X)$ be a formula that has no free variables other than~$X$,
and let~$r_1$ and~$r_2$ be ground terms such that
\hbox{{\rm sort}$(r_1)\preceq\;${\rm sort}$(X)$} and
\hbox{{\rm sort}$(r_2)\preceq\;${\rm sort}$(X)$}.
\begin{enumerate}
\item For any interpretation~$J$ such that~$r_1^J$ and~$r_2^J$ are defined and equal,
$J \models F(r_1)$ iff $J \models F(r_2)$.
\item For any HT\nobreakdash-interpretation~$\tuple{H,I}$ such that~$r_1^H$ and~$r_2^H$ are defined and equal, and~$r_1^I$ and~$r_2^I$ are defined and equal,
$\tuple{H,I} \models F(r_1)$ iff $\tuple{H,I} \models F(r_2)$.
\end{enumerate}
\end{lemma}

\begin{proof}
For the first item, a straightforward induction on terms shows that, for every term~$u(X)$ whose only variable is~$X$, $u(r_1)^J$ is defined iff~$u(r_2)^J$ is defined, and if so both are equal.
Hence, $J \models A(r_1)$ iff~$J \models A(r_2)$ for every atomic formula~$A(X)$.
The induction on~$F$ is then standard for the connectives.
For the quantifiers, let~$F(X)$ be~$\forall Y\,G(X,Y)$ or~$\exists Y\,G(X,Y)$.
If~$Y$ is~$X$, then~$F(r_1)$ and~$F(r_2)$ are both~$F$.
Otherwise, since~$r_1$ and~$r_2$ are ground, $F(r_i)$ is~$\forall Y\,G(r_i,Y)$ or~$\exists Y\,G(r_i,Y)$, respectively.
Thus, the result follows by applying the induction hypothesis to the formulas~$G(X,d^*)$ for every element~$d$ of the domain of~$J$ of the sort of~$Y$.

We prove the second item by induction on~$F$.
If~$F$ is an atomic formula, then~$\tuple{H,I} \models F(r_i)$ iff~$H \models F(r_i)$ and~$I \models F(r_i)$, and the result follows from the first item applied to~$H$ and to~$I$.
The cases of conjunction and disjunction follow from the induction hypothesis.
If~$F$ is~$G \to G'$, then~$\tuple{H,I} \models F(r_i)$ iff~$I \models F(r_i)$ and either~$\tuple{H,I} \not\models G(r_i)$ or~$\tuple{H,I} \models G'(r_i)$.
The result follows from the first item applied to~$I$ and the induction hypothesis.
The cases of quantifiers are as in the first item.
\end{proof}

The proof of~(ii) for rules~($\forall E$) and~($\exists I$) uses the following particular case of Lemma~\ref{lem:models.equality.terms.ht}.

\begin{lemma}\label{lem:models.equality.terms}
For any formula $F(X)$ that has no free variables other than~$X$,
for any ground term~$t$ such that
\hbox{{\rm sort}$(t)\preceq\;${\rm sort}$(X)$},
and for any HT\nobreakdash-interpretation $\tuple{H,I}$,
such that~$t^I$ and~$t^H$ are defined and equal,
$$\tuple{H,I} \models F(t)\ \hbox{ iff }
\tuple{H,I} \models F\left(\left(t^I\right)^*\right).$$
\end{lemma}

\begin{proof}
Let~$d = t^I$ and let~$d^*$ be the name of~$d$ of the sort of~$t$.
Since names are interpreted as themselves in both~$H$ and~$I$, we have~$(d^*)^H = (d^*)^I = d$.
Hence, $t^H$ and~$(d^*)^H$ are defined and equal, and so are~$t^I$ and~$(d^*)^I$.
The result follows from the second item of Lemma~\ref{lem:models.equality.terms.ht} with~$r_1 = t$ and~$r_2 = d^*$.
\end{proof}

Let us now consider the rules for quantifiers and equality.
For each of these rules, let~$\Gamma \seq F$ be the conclusion and let~$\boldd$ be a tuple of domain elements for its free variables.
By the definition of satisfaction, $\tuple{H,I} \models \Gamma^\wedge(\boldd^*) \to F(\boldd^*)$ iff
\begin{itemize}
\item[(a)] $I \models \Gamma^\wedge(\boldd^*) \to F(\boldd^*)$, and
\item[(b)] $\tuple{H,I} \models \Gamma^\wedge(\boldd^*)$ implies~$\tuple{H,I} \models F(\boldd^*)$.
\end{itemize}
Below, we show~(b) for every HT\nobreakdash-interpretation~$\tuple{H,I}$ that satisfies the premises of the rule.
Condition~(a) follows from it.
Indeed, by Proposition~\ref{prop:persistence}, $I$ satisfies the premises, and so does~$\tuple{I,I}$ by Lemma~\ref{lem:ht.equal.worlds}.
Then, (b) applied to~$\tuple{I,I}$ shows that~$\tuple{I,I} \models \Gamma^\wedge(\boldd^*)$ implies~$\tuple{I,I} \models F(\boldd^*)$, which, by Lemma~\ref{lem:ht.equal.worlds}, is~(a).
We start with rule~($\forall I$).
Assume that $\tuple{H,I} \models \uc\ \forall X(\Gamma^\wedge \to F(X))$.
Let~$d$ be any element of the domain of~$I$ of the sort of~$X$ and~$\boldd$ be the elements of the domain of~$I$ corresponding to the free variables in~$\Gamma$ and~$F(X)$ other than~$X$.
We need to show
$\tuple{H,I} \models \Gamma^\wedge(\boldd^*) \to \forall X\, F(X,\boldd^*)$.
Assume~$\tuple{H,I} \models \Gamma^\wedge(\boldd^*)$.
Then, $\tuple{H,I} \models F(d,\boldd^*)$ follows for every element~$d$ of the domain of~$I$ of the sort of~$X$ from our assumption.
Therefore, $\tuple{H,I} \models \forall X\, F(X,\boldd^*)$.
\\[5pt]
Let us now consider rule~($\forall E$).
Assume that $\tuple{H,I} \models \uc(\Gamma^\wedge \to \forall X\,F(X))$
and $\tuple{H,I} \models \uc(\Delta^\wedge \to \E{t})$.
Let~$t$ be any ground term such that sort$(t)\preceq\;$sort$(X)$
and~$\boldd$ be the elements of the domain of~$I$ corresponding to the free variables in~$\Gamma,\Delta$ and~$F(X)$ other than~$X$.
We need to show that
$$\tuple{H,I} \models  \Gamma^\wedge(\boldd^*) \wedge \Delta^\wedge(\boldd^*) \to F(r,\boldd^*)$$
where~$r$ is the result of replacing the free variables in~$t$ by their corresponding domain element names.
Assume that~$\tuple{H,I} \models \Gamma^\wedge(\boldd^*) \wedge \Delta^\wedge(\boldd^*)$.
Then,
\begin{gather}
\tuple{H,I} \models \forall X\,F(X,\boldd^*)
\quad\text{and}\quad
\tuple{H,I} \models \E{r}
	\label{eq:thm:soundness:forallE}
\end{gather}
The latter implies that there is an element~$d$ of the domain of~$I$ of the sort of~$r$ such that~$t^I = t^H = d$.
Then, by Lemma~\ref{lem:models.equality.terms}, we get
$\tuple{H,I} \models F(r,\boldd^*)$ iff $\tuple{H,I} \models F(d^*,\boldd^*)$.
An the latter holds because of the left-hand side of~\eqref{eq:thm:soundness:forallE}.
\\[5pt]
Let us now consider rule~($\exists I$).
Assume that $\tuple{H,I} \models \uc(\Gamma^\wedge \to F(t))$
and $\tuple{H,I} \models \uc(\Delta^\wedge \to \E{t})$.
Let~$\boldd$ be the elements of the domain of~$I$ corresponding to the free variables in~$\Gamma,\Delta$ and~$F(X)$ other than~$X$.
We need to show that
$$\tuple{H,I} \models  \Gamma^\wedge(\boldd^*) \wedge \Delta^\wedge(\boldd^*) \to \exists X\,F(X,\boldd^*).$$
Assume that~$\tuple{H,I} \models \Gamma^\wedge(\boldd^*) \wedge \Delta^\wedge(\boldd^*)$.
Then,
\begin{gather}
\tuple{H,I} \models F(r,\boldd^*)
\quad\text{and}\quad
\tuple{H,I} \models \E{r}
	\label{eq:thm:soundness:existsI}
\end{gather}
where~$r$ is the result of replacing the free variables in~$t$ by their corresponding domain element names.
The latter implies that there is an element~$d$ of the domain of~$I$ of the sort of~$r$ such that~$t^I = t^H = d$.
Then, by Lemma~\ref{lem:models.equality.terms}, we get
$\tuple{H,I} \models F(r,\boldd^*)$ iff $\tuple{H,I} \models F(d^*,\boldd^*)$.
An the former holds because of the left-hand side of~\eqref{eq:thm:soundness:existsI}.
Hence, $\tuple{H,I} \models \exists X\,F(X,\boldd^*)$.
\\[5pt]
Let us now consider rule~($\exists E$).
Assume that $\tuple{H,I} \models \uc(\Gamma^\wedge \to \exists X\,F(X))$
and $\tuple{H,I} \models \uc(\Delta^\wedge,F(X) \to G)$.
Let~$\boldd$ be the elements of the domain of~$I$ corresponding to the free variables in~$\Gamma,\Delta$ and~$F(X),G$ other than~$X$.
We need to show that
$$\tuple{H,I} \models  \Gamma^\wedge(\boldd^*) \wedge \Delta^\wedge(\boldd^*) \to G(\boldd^*).$$
Assume that~$\tuple{H,I} \models \Gamma^\wedge(\boldd^*) \wedge \Delta^\wedge(\boldd^*)$.
Then,
\begin{gather}
\tuple{H,I} \models F(d^*,\boldd^*)
\quad\text{and}\quad
\tuple{H,I} \models F(d^*,\boldd^*) \to G(\boldd^*)
	\label{eq:thm:soundness:existsE}
\end{gather}
for some element~$d$ of the domain of~$I$ of the sort of~$X$.
Thus,~$\tuple{H,I} \models G(\boldd^*)$.
\\[5pt]
Finally, let us consider rule~(Eq).
Assume that $\tuple{H,I} \models \uc(\Gamma^\wedge \to t_1=t_2)$
and $\tuple{H,I} \models \uc(\Delta^\wedge \to F(t_1))$.
Let~$\boldd$ be the elements of the domain of~$I$ corresponding to the free variables in~$\Gamma,\Delta$ and~$F(t_1)$.
We need to show that
$$\tuple{H,I} \models  \Gamma^\wedge(\boldd^*) \wedge \Delta^\wedge(\boldd^*) \to F(r_2,\boldd^*).$$
where~$r_2$ is the result of replacing the free variables in~$t_2$ by their corresponding domain element names.
Assume that~$\tuple{H,I} \models \Gamma^\wedge(\boldd^*) \wedge \Delta^\wedge(\boldd^*)$.
Then,
\begin{gather}
\tuple{H,I} \models r_1 = r_2
\quad\text{and}\quad
\tuple{H,I} \models F(r_1,\boldd^*)
	\label{eq:thm:soundness:eq}
\end{gather}
where~$r_1$ is the result of replacing the free variables in~$t_1$ by their corresponding domain element names.
The former implies that~$H \models r_1 = r_2$ and~$I \models r_1 = r_2$, that is, $r_1^H$ and~$r_2^H$ are defined and equal, and~$r_1^I$ and~$r_2^I$ are defined and equal.
Since~$F(X,\boldd^*)$ has no free variables other than~$X$,
Lemma~\ref{lem:models.equality.terms.ht} and the latter imply~$\tuple{H,I} \models F(r_2,\boldd^*)$.
The other (Eq) rule is proved in the same way, using the lemma from right to left.

\subsection{Proof of Proposition~\ref{prop:plattening}}

\begin{lemma}
	\label{lem:some.basic.derivations}
	The following formulas are valid in~$\HTF$:
	\begin{align}
	X = t &\to \E{t},
	\label{eq:1:lem:some.basic.derivations}
	\\
	F \wedge \exists X G &\leftrightarrow \exists X (F \wedge G) &\quad\text{with $X$ is not free in~$F$},
	\label{eq:2:lem:some.basic.derivations}
	\end{align}
\end{lemma}

\begin{proof}
\eqref{eq:1:lem:some.basic.derivations} is derived as follows:
\begin{flalign*}
	&\Rightarrow \E{X} & \text{axiom~\eqref{axiom:existential.var}}\\
	X = t &\Rightarrow X = t & \text{axiom~\eqref{axiom:reflexive.seq}}\\
	&\Rightarrow X = X & \eqref{axiom:reflexive.var}\\
	X = t &\Rightarrow t = X & (\mathit{Eq})\\
	X = t &\Rightarrow \exists Y (t = Y) & (\exists I)\\
	&\Rightarrow X = t \to \exists Y (t = Y) & (\to I)
\end{flalign*}
Finally, since~$Y$ is not free in~$t$, $\exists Y (t = Y)$ can be rewritten as~$\E{t}$.
For~\eqref{eq:2:lem:some.basic.derivations}, left-to-right direction is derived as follows:
\begin{flalign*}
\exists X G &\Rightarrow \exists X G & \text{axiom~\eqref{axiom:reflexive.seq}}\\
	F &\Rightarrow F & \text{axiom~\eqref{axiom:reflexive.seq}}\\
	G &\Rightarrow G & \text{axiom~\eqref{axiom:reflexive.seq}}\\
	F,\, G &\Rightarrow F \wedge G \\
	&\Rightarrow \E{X} & \text{axiom~\eqref{axiom:existential.var}}\\
	F,\, G &\Rightarrow \exists X (F \wedge G) & (\exists I)\\
	F,\, \exists X G &\Rightarrow \exists X (F \wedge G) & (\exists E)\\
	&\Rightarrow F \wedge \exists X G \to \exists X (F \wedge G)
\end{flalign*}
The right-to-left direction is derived as follows:
\begin{flalign*}
	\exists X (F \wedge G) &\Rightarrow \exists X (F \wedge G) & \text{axiom~\eqref{axiom:reflexive.seq}}\\
	F \wedge G &\Rightarrow F \wedge G  & \text{axiom~\eqref{axiom:reflexive.seq}}\\
	F \wedge G &\Rightarrow F \\
	F \wedge G &\Rightarrow G \\
	&\Rightarrow \E{X} &\text{axiom~\eqref{axiom:existential.var}}\\
	F \wedge G &\Rightarrow \exists X G & (\exists I)\\
	F \wedge G &\Rightarrow F \wedge \exists X G & (\wedge I)\\
	\exists X (F \wedge G) &\Rightarrow F \wedge \exists X G & (\exists E)\\
	&\Rightarrow \exists X (F \wedge G) \to F \wedge \exists X G &\qedhere
\end{flalign*}
\end{proof}

\begin{lemma}\label{lem:cabalar.existence.of.value}
Let~$f \backslash k$ be a function symbol and $A(f(\mathbf{t}))$
be an atomic formula of which~$f(\mathbf{t})$ is subterm.
Then, sentence
$$\uc\big(\eqref{eq:axiom.cabalar} \wedge \E{\mathbf{t}} \to (A(f(\mathbf{t})) \to \E{f(\mathbf{t})})\big)$$
is satisfied by all HT-interpretations.
\end{lemma}

\begin{proof}
Assume~$\eqref{eq:axiom.cabalar}$, $A(f(\mathbf{t}))$ and~$\E{\mathbf{t}}$.
By axiom~\eqref{axiom:atomic}, we get~$f(\mathbf{t}) = f(\mathbf{t})$.
By axiom~$\eqref{eq:axiom.cabalar}$ for~$f\backslash k$ and~$\E{\mathbf{t}}$, we get
\begin{gather*}
	f(\mathbf{t}) = f(\mathbf{t}) \to \exists Y f(\mathbf{t}) = Y
\end{gather*}
using the rule~$(\forall E)$.
This can be rewritten as~$f(\mathbf{t})=f(\mathbf{t}) \to \E{f(\mathbf{t})}$, and since~$f(\mathbf{t})=f(\mathbf{t})$ holds, we get~$\E{f(\mathbf{t})}$.
\end{proof}

\begin{lemma}\label{lem:cabalar.existence.of.value2}
Let~$A(t)$ be an atomic formula of which~$t$ is subterm.
Then, sentence
$$G \to\uc(A(t) \to \E{t})$$
is satisfied by all HT-interpretations, where~$G$ is the conjunction of~\eqref{eq:axiom.cabalar} for all function symbols occurring in~$t$.
\end{lemma}

\begin{proof}
	Assume~$G$ and~$A(t)$.
The proof is by induction on the structure of~$t$ assuming~$\E{t'}$ for every subterm~$t'$ of~$t$.
If~$t$ is a variable, then the result follows from axiom~\eqref{axiom:existential.var}.
If~$t$ is an object constant, by axiom~\eqref{axiom:atomic}, we get~$t=t$.
Consider axiom~\eqref{eq:axiom.cabalar} for~$t$, which is one of the conjuncts of~$G$:
	\begin{gather*}
		t = t \to \exists Y t = Y
	\end{gather*}
	Then, $\exists Y t = Y$ follows.
This can be rewritten as~$\E{t}$.
If~$t$ is of the form~$f(\mathbf{t})$, by the induction hypothesis, we get~$\E{\mathbf{t}}$.
The result then follows from Lemma~\ref{lem:cabalar.existence.of.value}.
\end{proof}

\begin{proof}[Proof of Proposition~\ref{prop:plattening}]
	By the~$(\mathit{EQ})$ rule, we can rewrite~\eqref{eq:1:lem:cabalar.unnesting}
	\begin{gather*}
	G \to\uc(A(t) \leftrightarrow \exists X (A(t) \wedge t = X))
	\end{gather*}
	Furthermore, since~$X$ occurs neither in~$A(t)$ nor in~$t$, this can be further rewritten as
	\begin{gather*}
	G \to\uc(A(t) \leftrightarrow (A(t) \wedge \E{t}))
	\end{gather*}
	Hence, it is clear that the right-hand side of the equivalence implies its left-hand side.
The converse follows from Lemma~\ref{lem:cabalar.existence.of.value2}.
\end{proof}

 \section{Proof of Theorem~\ref{thm:plain}}

\begin{lemma}
\label{lem:plattening}
Let~$\Pi$ be a program,
let~$A(X)$ be an atomic formula of which~$X$ is subterm, $f(\mathbf{t})$ be a term that does not contain~$X$ and that does not contain set functions.
Then, sentence\:
\begin{gather}
\uc(A(f(\mathbf{t})) \leftrightarrow \exists X (A(X) \wedge f(\mathbf{t}) = X))
	\label{eq:1:lem:an}
\end{gather}
is satisfied by all HT-interpretations that satisfy~$\mathit{RIG}(\Pi)$.
\end{lemma}

\begin{proof}
The result follows directly from Proposition~\ref{prop:plattening} if we prove that all HT-interpretations that satisfy~$\mathit{RIG}(\Pi)$ also satisfy~$G$, where~$G$ is the conjunction of all formulas~\eqref{eq:axiom.cabalar} for all function symbols that occur in~$f(\mathbf{t})$.
Since~$f(\mathbf{t})$ does not contain set functions, it only contains decidable functions, constructors, and rigid partial functions.
Decidable functions and constructors are extensional, so they satisfy~\eqref{eq:axiom.cabalar}.
For rigid partial functions, \eqref{eq:axiom.cabalar} belongs to~$\mathit{RIG}(\Pi)$.
\end{proof}

\begin{lemma}
    \label{lem:plain.rule}
    Let~$\Pi$ be a program, let~$R$ be a rule in~$\Pi$ and let~$R'$ be the rule obtained from~$R$ by removing one rough occurrence~$f(\mathbf{t})$ of a rigid function symbol that is not in an aggregate element as explained in Section~\ref{sec:translation}.
Then,
    \begin{gather*}
        \tau^*(R) \leftrightarrow \tau^*(R')
    \end{gather*}
    is satisfied by all HT-interpretations that satisfy~$\mathit{RIG}(\Pi)$.
\end{lemma}

\begin{proof}
Let~$\mathbf{Z}$ be the list of all global variables in~$R$, let~$W$ be a fresh variable not occurring in~$R$.
We proceed by cases depending on the context of the rough occurrence~$f(\mathbf{t})$.
\emph{Case 1:} The rough occurrence is in the head of a rule, that is, the rule has the form~$g(\mathbf{r}) \, \texttt{:=}\ t \ruleo \mathit{Body}$ or~$H(\mathbf{r}) \ruleo \mathit{Body}$ with~$f(\mathbf{t})$ occurring in~$\mathbf{r}$ or~$t$.
Then, $\tau^*(R)$ is the universal closure of one of the following sentences, respectively:
\begin{align}
\tau^*_\mathbf{Z}(\mathit{Body}) \wedge \mathbf{V} = \mathbf{r} \wedge Y = t &\to g(\mathbf{V}) = Y
\label{eq:2:lem:plain}
\\
\tau^*_\mathbf{Z}(\mathit{Body}) \wedge \mathbf{V} = \mathbf{r} &\to H(\mathbf{V})
\end{align}
Assume that the rule is of the first form and that occurrence~$f(\mathbf{t})$ is in~$\mathbf{r}$ (the other cases are similar).
Assume also, without loss of generality, that~$f(\mathbf{t})$ occurs in~$r_1$ (the other cases are similar), where~$r_1$ is the first term in the list~$\mathbf{r}$ and let~$\mathbf{r}_2$ be the list of the remaining terms in~$\mathbf{r}$.
Similarly, let~$V_1$ be the first variable in the list~$\mathbf{V}$ and let~$\mathbf{V}_2$ be the list of the remaining variables in~$\mathbf{V}$.
Thus, we can rewrite~\eqref{eq:2:lem:plain} as
\begin{align}
\tau^*_\mathbf{Z}(\mathit{Body}) \wedge V_1 = r_1 \wedge \mathbf{V}_2 = \mathbf{r}_2 \wedge Y = t &\to g(V_1, \mathbf{V}_2) = Y.
\label{eq:2b:lem:plain}
\end{align}
In this case, $\tau^*(R')$ is the universal closure of
\begin{align}
\tau^*_\mathbf{W}(\mathit{Body}) \wedge V_1 = r_1' \wedge \mathbf{V}_2 = \mathbf{r}_2 \wedge Y = t \wedge f(\mathbf{t}) = W &\to g(V_1, \mathbf{V}_2) = Y
\label{eq:3:lem:plain}
\end{align}
where~$W$ is a fresh variable, $\mathbf{W}$ is the list of global variables in~$R'$, that is, the list of global variables in~$R$ plus~$W$, and where~$r_1'$ is the result of replacing the rough occurrence by~$W$ in~$r_1$.
By Lemma~\ref{lem:plattening},
we get
\begin{gather*}
    \forall V_1 (V_1 = r_1 \leftrightarrow \exists W (V_1 = r_1' \wedge f(\mathbf{t}) = W))
\end{gather*}
where~$r_1'$ is the result of replacing the rough occurrence by~$W$ in~$r_1$.
Hence, \eqref{eq:2b:lem:plain} is equivalent to
\begin{align*}
\tau^*_\mathbf{Z}(\mathit{Body}) \wedge \exists W (V_1 = r_1' \wedge f(\mathbf{t}) = W) \wedge \mathbf{V}_2 = \mathbf{r}_2 \wedge Y = t &\to g(V_1, \mathbf{V}_2) = Y.
\end{align*}
Since~$W$ only occurs in~$r_1'$,
we can further rewrite the above formula as
\begin{align*}
\tau^*_\mathbf{Z}(\mathit{Body}) \wedge V_1 = r_1' \wedge \mathbf{V}_2 = \mathbf{r}_2 \wedge Y = t \wedge f(\mathbf{t}) = W &\to g(V_1, \mathbf{V}_2) = Y
\end{align*}
Since~$W$ does not occur in~$\mathit{Body}$, $\tau^*_\mathbf{Z}(\mathit{Body})$ and~$\tau^*_\mathbf{W}(\mathit{Body})$ are the same formula and, thus, the above formula is equivalent to~\eqref{eq:3:lem:plain}.
\\[5pt]
\emph{Case 2:} The rough occurrence is in an atomic formula in the body of a rule.
Assume that the rule has the form~$\texttt{:-}\; B_1, \dotsc, B_n$, that~$B_1$ is an atomic formula and that occurrence~$f(\mathbf{t})$ is in~$B_1$ (the other cases are similar).
Then, $\tau^*(R)$ and~$\tau^*(R')$ respectively are the universal closure of the following sentences:
\begin{align*}
B_1 \wedge \tau^*_\mathbf{Z}(B_2)\wedge \dots \wedge \tau^*_\mathbf{Z}(B_n) &\rightarrow \bot
\\
W = f(\mathbf{t}) \wedge B_1' \wedge \tau^*_\mathbf{Z}(B_2)\wedge \dots \wedge \tau^*_\mathbf{Z}(B_n) &\rightarrow \bot
\end{align*}
where~$B_1'$ is the result of replacing~$f(\mathbf{t})$ in~$B_1$ by~$W$.
The proof that these two sentences are equivalent follows using Lemma~\ref{lem:plattening} analogously to Case~1.
\\
\emph{Case 3:} The rough occurrence occurs in the guard of an aggregated.
We assume that the rule has the form~$\texttt{:-}\; B_1, \dotsc, B_n$, that~$B_1$ is an aggregate of the form~${\texttt{\#}\mathit{op}\{E\} \prec u}$ and that the occurrence~$f(\mathbf{t})$ is in~$u$ (the other cases are similar).
Hence, $\tau^*(R)$ and~$\tau^*(R')$ respectively are the universal closure of the following sentences:
\begin{align*}
\mathit{op}(s_{E/\mathbf{X}}(\mathbf{X})) \prec u \wedge \tau^*_\mathbf{Z}(B_2)\wedge \dots \wedge \tau^*_\mathbf{Z}(B_n) &\rightarrow \bot
\\
W = f(\mathbf{t}) \wedge \mathit{op}(s_{E/\mathbf{X}}(\mathbf{X})) \prec u' \wedge \tau^*_\mathbf{Z}(B_2)\wedge \dots \wedge \tau^*_\mathbf{Z}(B_n) &\rightarrow \bot
\end{align*}
where~$u'$ is the result of replacing~$f(\mathbf{t})$ in~$u$ by~$W$.
The rest of the proof is analogous to Case~1.
\\[5pt]
\emph{Case 4:} The rough occurrence is in a literal of the form~$\mathit{not\ not}\ A$.
We assume again that the rule has the form~$\texttt{:-}\; B_1, \dotsc, B_n$, that~$B_1$ is ~$\mathit{not\ not}\ A$ (the other cases are similar).
Then, $\tau^*(R)$ and~$\tau^*(R')$ respectively are the universal closure of the following sentences:
\begin{align}
\neg \neg A \wedge \tau^*_\mathbf{Z}(B_2)\wedge \dots \wedge \tau^*_\mathbf{Z}(B_n) &\rightarrow \bot
\label{eq:10:lem:plain}
\\
\neg\neg W = f(\mathbf{t}) \wedge \neg \neg A' \wedge \tau^*_\mathbf{Z}(B_2)\wedge \dots \wedge \tau^*_\mathbf{Z}(B_n) &\rightarrow \bot
\end{align}
where~$A'$ is the result of replacing~$f(\mathbf{t})$ in~$A$ by~$W$.
Variable~$W$ is global in~$R'$ because it occurs in a literal of the form~$\mathit{not}\ \mathit{not}\ A'$, and the variables of~$\mathbf{t}$ are global in both~$R$ and~$R'$.
Hence, the global variables of~$R'$ are those of~$R$ plus~$W$, and since~$W$ does not occur in~$B_2, \dotsc, B_n$, the formulas~$\tau^*_{\mathbf{Z}}(B_i)$ and~$\tau^*_{\mathbf{Z}W}(B_i)$ are the same for~$2 \leq i \leq n$.
By Lemma~\ref{lem:plattening}, we get that we can replace~$\neg\neg A$ in~\eqref{eq:10:lem:plain} by
\begin{gather}
\neg\neg \exists W (A' \wedge W = f(\mathbf{t}))
\label{eq:11:lem:plain}
\end{gather}
without changing the meaning of the formula.
Furthermore, \eqref{eq:11:lem:plain} is equivalent to~$\exists W (\neg\neg A' \wedge \neg\neg W = f(\mathbf{t}))$.
Indeed, by Proposition~\ref{prop:persistence}, $\tuple{H,I} \modelsht \neg\neg F$ iff~$I \modelsp F$ for every formula~$F$.
Hence, $\tuple{H,I}$ satisfies~\eqref{eq:11:lem:plain} iff~$I \modelsp A'(d^*) \wedge d^* = f(\mathbf{t})$ for some domain element~$d$, iff~$\tuple{H,I} \modelsht \neg\neg A'(d^*) \wedge \neg\neg d^* = f(\mathbf{t})$ for some domain element~$d$, where~$A'(d^*)$ is the result of replacing~$W$ by~$d^*$ in~$A'$.
The rest of the proof is analogous to Case~1.
\\[5pt]
\emph{Case 5:} The rough occurrence is in a literal of the form~$\mathit{not}\ (A_1, \dotsc, A_l)$.
We assume without loss of generality that the occurrence~$f(\mathbf{t})$ is in~$A_1$ (the other cases are similar).
Then, $\tau_{\mathbf{Z}}^*(\mathit{not}\ (A_1, \dotsc, A_l))$ and~$\tau^*_{\mathbf{Z}}(\mathit{not}\ (A_1', \dotsc, A_l, f(\mathbf{t}) = W))$ respectively are the formulas:
\begin{align*}
    &\neg \exists \mathbf{Y} (A_1 \wedge A_2 \wedge \dotsc \wedge A_l)
    \\
    &\neg \exists \mathbf{Y} W (A_1' \wedge A_2 \wedge \dotsc \wedge A_l \wedge f(\mathbf{t}) = W)
\end{align*}
where~$\mathbf{Y}$ is the list of variables occurring in~$A_1, \dotsc, A_l$ that do not occur in~$\mathbf{Z}$.
Variable~$W$ is not global in~$R'$ because it only occurs in a literal of the form~$\mathit{not}\ (\dots)$, and so the global variables of~$R'$ are the same as those of~$R$.
By Lemma~\ref{lem:plattening}, we get that these two formulas are equivalent.
\end{proof}

\begin{lemma}
    \label{lem:plain.agg.element}
    Let~$E$ be an aggregate element of the form~$t_1, \dotsc, t_k : A_1, \dots, A_l$, let~$E'$ be the aggregate element obtained from~$E$ by removing one rough occurrence~$f(\mathbf{t})$ of a rigid function symbol as explained in Section~\ref{sec:translation}.
Then, every standard (HT-)interpretation that satisfies~$\mathit{RIG}(\Pi)$ and the following sentences:
    \begin{align}
    &\forall\mathbf{X} T (
        T \in s_{E / \mathbf{X}}(\mathbf{X}) \leftrightarrow \exists \mathbf{Y}
        (
            T = tuple(t_1, \dots, t_k) \wedge A_1 \wedge \dots \wedge A_l
        )
    )
    \tag{\ref{eq:axiom.set.definition}}
    \\
    &\forall \mathbf{X} T (\neg T \in s_{E/\mathbf{X}}(\mathbf{X}) \to T \notin s_{E/\mathbf{X}}(\mathbf{X}) )
    \tag{\ref{eq:set.ht.inclusion}}
    \\
    &\forall\mathbf{X} T (
    T \!\in\! s_{E' / \mathbf{X}}(\mathbf{X}) \leftrightarrow \exists \mathbf{Y}'
    (
        T \!=\! tuple(t_1', \dots, t_k') \!\wedge\! A_1' \!\wedge\! \dots \!\wedge\! A_l' \!\wedge\! f(\mathbf{t}) \!=\! W
    )
    )
    \label{eq:1:lem:plain.agg.element}
    \\
    &\forall \mathbf{X} T (\neg T \in s_{E'/\mathbf{X}}(\mathbf{X}) \to T \notin s_{E'/\mathbf{X}}(\mathbf{X}) )
    \label{eq:2:lem:plain.agg.element}
    \end{align}
    where~$t_i'$ and~$A_i'$ is either~$t_i$ or~$A_i$ (respectively) if the occurrence is not in that position, and the result of replacing~$f(\mathbf{t})$ by a fresh variable~$W$, where~$\mathbf{Y}$ is the list of variables occurring in~$t_1, \dotsc t_k, A_1, \dotsc, A_l$ that do not occur in~$\mathbf{X}$, and where~$\mathbf{Y}'$ is the list of variables obtained from~$\mathbf{Y}$ by appending~$W$ to the list, satisfies~$\forall \mathbf{X} (s_{E / \mathbf{X}}(\mathbf{X}) = s_{E' / \mathbf{X}}(\mathbf{X}))$.
\end{lemma}

\begin{proof}
By the $(\mathit{Eq})$ rule, \eqref{eq:1:lem:plain.agg.element} is equivalent to
\begin{align}
&\forall\mathbf{X} T (
T \!\in\! s_{E' / \mathbf{X}}(\mathbf{X}) \leftrightarrow \exists \mathbf{Y}'
(
    T \!=\! tuple(t_1, \dots, t_k) \!\wedge\! A_1 \!\wedge\! \dots \!\wedge\! A_l \!\wedge\! f(\mathbf{t}) \!=\! W
)
)
\label{eq:3:lem:plain.agg.element}
\end{align}
and, by Lemma~\ref{lem:plattening}, we get that the right hand-side of~\eqref{eq:3:lem:plain.agg.element} is equivalent to the right hand-side of~\eqref{eq:axiom.set.definition}.
Hence,
\begin{gather}
\forall \mathbf{X} T (T \in s_{E / \mathbf{X}}(\mathbf{X}) \leftrightarrow T \in s_{E' / \mathbf{X}}(\mathbf{X}))
\label{eq:4:lem:plain.agg.element}
\end{gather}
follows.
Thus, any standard interpretation~$I$ that satisfies the above sentences also satisfies
\begin{gather}
\forall \mathbf{X} (s_{E / \mathbf{X}}(\mathbf{X}) = s_{E' / \mathbf{X}}(\mathbf{X}))
\label{eq:5:lem:plain.agg.element}
\end{gather}
It remains to show that every HT-interpretation~$\tuple{H,I}$ that satisfies the above sentences also that satisfies~$s_{E / \mathbf{X}}(\mathbf{x})^H$ is equal to~$s_{E' / \mathbf{X}}(\mathbf{x})^H$, for every tuple of of domain elements~$\mathbf{x}$.
Pick any domain element~$t$ of the sort tuple such that~$t$ belongs to~$s_{E / \mathbf{X}}(\mathbf{x})^H$.
By Proposition~\ref{prop:clingo.sets}, this implies that~$t$ belongs to~$s_{E / \mathbf{X}}(\mathbf{x})^I$.
By~\eqref{eq:5:lem:plain.agg.element}, we get that~$t$ belongs to~$s_{E' / \mathbf{X}}(\mathbf{x})^I$.
Hence, by~\eqref{eq:4:lem:plain.agg.element}, we get that~$t$ belongs to~$s_{E' / \mathbf{X}}(\mathbf{x})^H$.
The other direction is analogous.
\end{proof}

In the following,
we use the notation~$\sigma_0(\Pi)$ to denote the signature~$\sigma_0$ (Section~\ref{sec:lp}) corresponding to a program~$\Pi$ when we want to make explicit the program~$\Pi$ that is used to obtain the signature.
We also define a combined signature~$\sigma_0(\Pi,\Pi') = \sigma_0(\Pi) \cup \sigma_0(\Pi')$.
We also define~$\mathit{SET}(\Pi,\Pi') = \mathit{SET}(\Pi) \cup \mathit{SET}(\Pi')$.

\begin{lemma}
    \label{lem:plain.rule2}
    Let~$R$ be a rule of~$\Pi$, let~$R'$ be the rule obtained from~$R$ by removing one rough occurrence~$f(\mathbf{t})$ of a rigid function symbol as explained in Section~\ref{sec:translation}, and let~$\Pi'$ be the program obtained from~$\Pi$ by replacing~$R$ by~$R'$.
Then,
    \begin{gather*}
        \mathit{RIG}(\Pi) \wedge \bigwedge (\mathit{SET}(\Pi,\Pi'))  \to (\tau^*(R) \leftrightarrow \tau^*(R'))
    \end{gather*}
    is satisfied by all standard (HT-)interpretations of~$\sigma_0(\Pi,\Pi')$.
\end{lemma}

\begin{proof}
If the occurrence~$f(\mathbf{t})$ is not in an aggregate element, then the result follows from Lemma~\ref{lem:plain.rule}.
Hence, we assume that the occurrence is in an aggregate element~$E$ and~$R'$ is obtained from~$R$ by replacing~$E$ by the aggregate element~$E'$.
Therefore, $\sigma_0(\Pi,\Pi')$ is obtained by adding the function constant~$s_{E' / \mathbf{X}}\backslash k$ to~$\sigma_0(\Pi)$.
By Lemma~\ref{lem:plain.agg.element}, we get that every standard (HT\nobreakdash-)interpretation that satisfies~\eqref{eq:axiom.cabalar} and the sentences in~$\mathit{SET}(\Pi) \cup \mathit{SET}(\Pi')$ also satisfies~$\forall \mathbf{X} (s_{E / \mathbf{X}}(\mathbf{X}) = s_{E' / \mathbf{X}}(\mathbf{X}))$.
Hence, the result follows from the~$(\mathit{Eq})$ rule.
\end{proof}

\begin{lemma}
\label{lem:plain}
Let~$\Pi$ be a program and let~$\Pi'$ be the program obtained from~$\Pi$ by removing one rough occurrence~$f(\mathbf{t})$ of a rigid function symbol as explained in Section~\ref{sec:translation}.
Then,
\begin{gather}
    \bigwedge \mathit{SET}(\Pi,\Pi')  \to (\bigwedge\tau^*(\Pi) \leftrightarrow \bigwedge \tau^*(\Pi'))
    \label{eq:1:lem:plain}
\end{gather}
is satisfied by all standard HT-interpretations of~$\sigma_0(\Pi,\Pi')$.
\end{lemma}

\begin{proof}
First note that, $\Pi$ and~$\Pi'$ have the same rigid functions and, therefore, $\mathit{RIG}(\Pi) = \mathit{RIG}(\Pi')$.
This, plus the fact that~$\mathit{SET}(\Pi,\Pi')$ is the same as~$\mathit{SET}(\Pi) \cup \mathit{SET}(\Pi')$, implies that it is enough to show
\begin{gather}
    \mathit{RIG}(\Pi) \wedge \bigwedge (\mathit{SET}(\Pi,\Pi'))  \to (\Gamma \leftrightarrow \Gamma')
    \label{eq:6:lem:plain}
\end{gather}
where~$\Gamma$ and~$\Gamma'$ are the conjunctions of the sentences in~$\{\tau^*(R) \mid R \in \Pi\}$ and in~$\{\tau^*(R') \mid R' \in \Pi'\}$, respectively.
Indeed, $\bigwedge\tau^*(\Pi)$ is~$\mathit{RIG}(\Pi) \wedge \bigwedge\mathit{SET}(\Pi) \wedge \Gamma$ and~$\bigwedge\tau^*(\Pi')$ is~$\mathit{RIG}(\Pi) \wedge \bigwedge\mathit{SET}(\Pi') \wedge \Gamma'$.
Under the assumption~$\bigwedge \mathit{SET}(\Pi,\Pi')$, they are equivalent to~$\mathit{RIG}(\Pi) \wedge \Gamma$ and~$\mathit{RIG}(\Pi) \wedge \Gamma'$, respectively, and the formula~$(A \to (B \leftrightarrow C)) \to (A \wedge B \leftrightarrow A \wedge C)$ is intuitionistically valid.
This follows from Lemma~\ref{lem:plain.rule2} and the fact that~$\Pi$ and~$\Pi'$ only differ in one rule.
\end{proof}

About programs~$\Pi$ and~$\Pi'$ we say that have \emph{compatible signatures} if every function symbol that occurs in both programs is a rigid function symbol in both programs or in none of them.

\begin{lemma}
\label{lem:plain.expansion}
Let~$\Pi$ and~$\Pi'$ be two programs with compatible signatures such that every symbol of~$\sigma_0(\Pi')\backslash \sigma_0(\Pi)$ is a set function symbol, and let~$I$ (resp.~$\tuple{H,I}$) be a standard (HT-)interpretation of~$\sigma_0(\Pi)$ that satisfies~$\mathit{SET}(\Pi)$.
Then, there exists a unique expansion~$I'$ (resp.~$\tuple{H',I'}$) of~$I$ (resp.~$\tuple{H,I}$) to~$\sigma_0(\Pi,\Pi')$ such that, for every set function symbol~$s_{E/\mathbf{X}}$ in~$\sigma_0(\Pi')\backslash \sigma_0(\Pi)$ and every tuple~$\mathbf{x}$ of precomputed terms, $s_{E/\mathbf{X}}^{I'}(\mathbf{x})$ (resp.~$s_{E/\mathbf{X}}^{H'}(\mathbf{x})$) is given by~\eqref{eq:1:lem:set.closed} (resp.~\eqref{eq:2:lem:set.closed}).
This expansion is standard and satisfies~$\mathit{SET}(\Pi')$.
Furthermore, $I$ (resp.~$\tuple{H,I}$) is a model of~$\tau^*(\Pi)$ iff~$I'$ (resp.~$\tuple{H',I'}$) is a model of~$\tau^*(\Pi)$.
\end{lemma}

\begin{proof}
Since the only new symbols are set function symbols, for every set function symbol~$s_{E/\mathbf{X}}$ in~$\sigma_0(\Pi')\backslash \sigma_0(\Pi)$, the formula~$\mathit{ELM}(T, \mathbf{X})$ of~$E$ only contains symbols of~$\sigma_0(\Pi)$, so~\eqref{eq:1:lem:set.closed} and~\eqref{eq:2:lem:set.closed} only depend on~$I$ and~$\tuple{H,I}$, and they uniquely determine~$I'$ and~$H'$.
The expansions are standard because they agree with~$I$ and~$H$ on the domains and extensional symbols.
As in the proof of Lemma~\ref{lem:set.closed}, $s_{E/\mathbf{X}}^{H'}(\mathbf{x}) \subseteq s_{E/\mathbf{X}}^{I'}(\mathbf{x})$, so that~$H' \lesseq I'$, and~$I'$ (resp.~$\tuple{H',I'}$) satisfies the sentences of~$\mathit{SET}(\Pi')$ for these new symbols; the other sentences of~$\mathit{SET}(\Pi')$ belong to~$\mathit{SET}(\Pi)$, which~$I$ (resp.~$\tuple{H,I}$) satisfies by assumption, and so does its expansion, because these sentences contain only symbols of~$\sigma_0(\Pi)$.
Since~$I'$ (resp.~$\tuple{H',I'}$) agrees with~$I$ (resp.~$\tuple{H,I}$) on the interpretation of the symbols in~$\sigma_0(\Pi)$, it follows that~$I$ (resp.~$\tuple{H,I}$) is a model of~$\tau^*(\Pi)$ iff~$I'$ (resp.~$\tuple{H',I'}$) is a model of~$\tau^*(\Pi)$.
\end{proof}

\begin{lemma}
\label{lem:plain.strong.equivalence}
Let~$\Pi$ and~$\Pi'$ be two programs with compatible signatures such that every symbol in which~$\sigma_0(\Pi)$ and~$\sigma_0(\Pi')$ differ is a set function symbol, and such that
\begin{gather}
    \bigwedge \mathit{SET}(\Pi,\Pi')  \to (\bigwedge\tau^*(\Pi) \leftrightarrow \bigwedge \tau^*(\Pi'))
    \tag{\ref{eq:1:lem:plain}}
\end{gather}
is satisfied by all standard HT-interpretations of~$\sigma_0(\Pi,\Pi')$.
Then, answer sets of~$\Pi$ and~$\Pi'$ coincide.
\end{lemma}

\begin{proof}
Let~$\mathcal{I}$ be an answer set of~$\Pi$ and let~$I$ be its corresponding stable model of~$\tau^*(\Pi)$, that is, $\mathcal{I} = I^\downarrow$.
Note that~$I$ is an interpretation of~$\sigma_0(\Pi)$.
Since~$I$ is a model of~$\tau^*(\Pi)$, it satisfies~$\mathit{SET}(\Pi)$.
Let~$I_1$ be the unique expansion of~$I$ to~$\sigma_0(\Pi,\Pi')$ described in Lemma~\ref{lem:plain.expansion}.
By this lemma, we get that~$I_1$ is a model of~$\tau^*(\Pi)$ and~$\mathit{SET}(\Pi')$.
Since~$I_1$ is a model of~$\tau^*(\Pi)$, it is also a model of~$\mathit{SET}(\Pi)$ and, thus, it is a model of~$\mathit{SET}(\Pi,\Pi')$.
Hence, by assumption, we get that~$I_1$ is a model of~$\tau^*(\Pi')$.
Since~$\tau^*(\Pi')$ contains only symbols of~$\sigma_0(\Pi')$, the restriction~$I'$ of~$I_1$ to~$\sigma_0(\Pi')$ is a model of~$\tau^*(\Pi')$.
To show that~$\mathcal{I}$ is an answer set of~$\Pi'$, it is enough to show that~$I'$ is a stable model of~$\tau^*(\Pi')$.
Suppose that there is~$H' \less I'$ such that~$\tuple{H',I'}$ is a model of~$\tau^*(\Pi')$.
Since~$I'$ is standard and~$H' \lesseq I'$, $H'$ is standard, as shown at the end of the proof of Lemma~\ref{lem:set.closed}.
Since~$\tuple{H',I'}$ is a model of~$\tau^*(\Pi')$, it satisfies~$\mathit{SET}(\Pi')$.
Let~$\tuple{H_1,I_2}$ be the expansion of~$\tuple{H',I'}$ to~$\sigma_0(\Pi,\Pi')$ described in Lemma~\ref{lem:plain.expansion}.
We show that~$I_2 = I_1$.
Both~$I_1$ and~$I_2$ agree with~$I'$ on~$\sigma_0(\Pi')$, so it is enough to consider a set function symbol~$s_{E/\mathbf{X}}$ in~$\sigma_0(\Pi)\backslash \sigma_0(\Pi')$ and a tuple~$\mathbf{x}$ of precomputed terms.
Since~$I$ satisfies~$\mathit{SET}(\Pi)$, it satisfies~\eqref{eq:axiom.set.definition} for~$s_{E/\mathbf{X}}$, so~$s_{E/\mathbf{X}}^{I_1}(\mathbf{x}) = s_{E/\mathbf{X}}^{I}(\mathbf{x})$ is given by~\eqref{eq:1:lem:set.closed}.
The formula~$\mathit{ELM}(T,\mathbf{X})$ contains no set function symbols, and~$\sigma_0(\Pi)$ and~$\sigma_0(\Pi')$ only differ in set function symbols, so~$I$ and~$I'$ agree on all symbols of~$\mathit{ELM}(T,\mathbf{X})$.
Hence, $s_{E/\mathbf{X}}^{I_1}(\mathbf{x})$ is also given by~\eqref{eq:1:lem:set.closed} with~$I'$ in place of~$I$, that is, $s_{E/\mathbf{X}}^{I_1}(\mathbf{x}) = s_{E/\mathbf{X}}^{I_2}(\mathbf{x})$, and~$I_2 = I_1$.
By Lemma~\ref{lem:plain.expansion}, we get that~$\tuple{H_1,I_1}$ is a model of~$\tau^*(\Pi')$ and~$\mathit{SET}(\Pi)$.
Since~$\tuple{H_1,I_1}$ is a model of~$\tau^*(\Pi')$, it is also a model of~$\mathit{SET}(\Pi')$ and, thus, it is a model of~$\mathit{SET}(\Pi,\Pi')$.
Hence, by assumption, we get that~$\tuple{H_1,I_1}$ is a model of~$\tau^*(\Pi)$.
Since~$\tau^*(\Pi)$ contains only symbols of~$\sigma_0(\Pi)$ and~$I$ is the restriction of~$I_1$ to~$\sigma_0(\Pi)$, the restriction~$H$ of~$H_1$ to~$\sigma_0(\Pi)$ is such that~$\tuple{H,I}$ is a model of~$\tau^*(\Pi)$.
Furthermore, by Lemma~\ref{lem:ht.leq.atoms}, $H' \less I'$ implies~$(H')^\downarrow \subset (I')^\downarrow$.
Since~$I'$ and~$I$ (resp. $H$ and~$H'$) agree on the interpretation of all predicate symbols and all rigid function symbols, we get~$(H')^\downarrow = H^\downarrow$ and~$(I')^\downarrow = I^\downarrow$.
Hence, $H^\downarrow \less I^\downarrow$ and~$H \less I$ follow.
This is a contradiction because~$I$ is a stable model of~$\tau^*(\Pi)$.
Hence, every answer set of~$\Pi$ is an answer set of~$\Pi'$.
The other direction is analogous.
\end{proof}

\begin{proof}[\bf Proof of Theorem~\ref{thm:plain}]
Let~$\Pi_0 = \Pi$ and let~$\Pi_1, \dotsc, \Pi_n = \mathit{plain}(\Pi)$ be the sequence of programs obtained by removing one rough occurrence of a rigid function symbol at each step as explained in Section~\ref{sec:translation}.
It is enough to show that, for every~$i = 0, \dotsc, n-1$, programs~$\Pi_i$ and~$\Pi_{i+1}$ have the same answer sets.
By Lemma~\ref{lem:plain}, we get that all standard HT-interpretations of~$\sigma_0(\Pi_i,\Pi_{i+1})$ satisfy~\eqref{eq:1:lem:plain}.
Furthermore, since~$\Pi_i$ and~$\Pi_{i+1}$ only differ in one rough occurrence of a rigid function symbol, they have compatible signatures, and~$\sigma_0(\Pi_i)$ and~$\sigma_0(\Pi_{i+1})$ only differ in set function symbols: removing a rough occurrence adds no predicate, rigid function or constructor symbol, and only replaces the set symbol of the aggregate element that contains the occurrence, if any.
Hence, by Lemma~\ref{lem:plain.strong.equivalence}, we get that answer sets of~$\Pi_i$ and~$\Pi_{i+1}$ coincide.
\end{proof}
 \section{Proof of Theorem~\ref{thm:flattening}}

Given a plain logic program~$\Pi$, by~$\mathit{flat}_0(\Pi)$ we denote the regular logic program obtained from~$\Pi$ by replacing every assignment of the form~$f(\mathbf{t}) \, \texttt{:=}\ t'$ and every equation of the form~$f(\mathbf{t}) = t'$ with~$f\backslash k$ a rigid function symbol by an atom of the form~$p_f(\mathbf{t}, t')$ where~$p_f/ (k+1)$ is a fresh predicate symbol.
Thus, $\mathit{flat}(\Pi)$ is the result of adding the uniqueness constraint~\eqref{eq:functional.constraint} to~$\mathit{flat}_0(\Pi)$ for each rigid function symbol~$f\backslash k$ that occurs in~$\Pi$.
For an aggregate element~$E$ of~$\Pi$, by~$\mathit{flat}(E)$ we denote the aggregate element of~$\mathit{flat}_0(\Pi)$ obtained in this way from~$E$, and for each rigid function symbol~$f\backslash k$, by~$E_f$ we denote the aggregate element~$Z : p_f(\mathbf{X}, Z)$ of the uniqueness constraint~\eqref{eq:functional.constraint}.
Throughout this section, all interpretations are standard.
Since the universe of the sort program is the set of all precomputed terms for every program, standard interpretations over~$\sigma_0$ and over~$\mathit{flat}(\sigma_0)$ have the same domains.

By~$\mathit{flat}(\sigma_0)$ we denote the signature~$\sigma_0$ of~$\mathit{flat}(\Pi)$.
It is obtained from~$\sigma_0$ by replacing every rigid function symbol~$f\backslash k$ by its corresponding fresh predicate symbol~$p_f/ (k+1)$, replacing every set function symbol~$s_{E/\mathbf{X}}$ by~$s_{\mathit{flat}(E)/\mathbf{X}}$, and adding a set function symbol~$s_{E_f/\mathbf{X}}$ for each rigid function symbol~$f\backslash k$.
If~$\tau^*(\Pi)$ is a set of sentences over~$\sigma_0$, then~$\tau^*(\mathit{flat}_0(\Pi))$ and~$\tau^*(\mathit{flat}(\Pi))$ are sets of sentences over~$\mathit{flat}(\sigma_0)$.
For an interpretation~$I$ over~$\sigma_0$, by~$\mathit{flat}(I)$ we denote the interpretation over~$\mathit{flat}(\sigma_0)$ that has the same domains as~$I$, agrees with~$I$ on all symbols in~$\sigma_0 \cap \mathit{flat}(\sigma_0)$, interprets each symbol~$\mathit{tuple}\backslash k$ not in~$\sigma_0$ as standard interpretations do, and satisfies the following conditions for every rigid function symbol~$f\backslash k$ and every set function symbol~$s_{E/\mathbf{X}}$ of~$\sigma_0$:
\begin{itemize}
\item $p_f^{\mathit{flat}(I)}$ is the set~$\{ \ (\mathbf{d}, d') \mid f^I(\mathbf{d}) \text{ is defined and } f^I(\mathbf{d}) = d' \ \}$;
\item $s_{E_f/\mathbf{X}}^{\mathit{flat}(I)}(\mathbf{d})$ is the set~$\{ \ \mathit{tuple}(d') \mid f^I(\mathbf{d}) \text{ is defined and } f^I(\mathbf{d}) = d' \ \}$;
\item $s_{\mathit{flat}(E)/\mathbf{X}}^{\mathit{flat}(I)} = s_{E/\mathbf{X}}^I$.
\end{itemize}
Then, $\mathit{flat}(I)$ is standard, and $\mathit{flat}(I^\downarrow) = \mathit{flat}(I)^\downarrow$ for every interpretation~$I$ over~$\sigma_0$.

If~$\tuple{H,I}$ is an HT-interpretation over~$\sigma_0$, then~$\mathit{flat}(H) \lesseq \mathit{flat}(I)$ iff~$p_f^{\mathit{flat}(H)} \subseteq p_f^{\mathit{flat}(I)}$ for every rigid function symbol~$f\backslash k$, that is, iff~$f^H(\mathbf{d}) = d'$ implies~$f^I(\mathbf{d}) = d'$.
This is the case iff~$\tuple{H,I}$ satisfies~$\mathit{RIG}(\Pi)$.
If~$\tuple{H,I}$ satisfies~$\mathit{RIG}(\Pi)$, by~$\mathit{flat}(\tuple{H,I})$ we denote the HT-interpretation~$\tuple{\mathit{flat}(H), \mathit{flat}(I)}$ over~$\mathit{flat}(\sigma_0)$.
Every interpretation~$I$ satisfies~$\mathit{RIG}(\Pi)$, so~$\mathit{flat}(\tuple{I,I})$ is always defined.
By~$\mathit{SET}_f(\Pi)$ we denote the set of sentences of~$\mathit{SET}(\mathit{flat}(\Pi))$ that contain some symbol~$s_{E_f/\mathbf{X}}$, and by~$\Gamma$ the set containing~$\tau^*(\ref{eq:functional.constraint})$ for each rigid function symbol~$f\backslash k$ that occurs in~$\Pi$.
Then, $\tau^*(\mathit{flat}(\Pi))$ is~$\tau^*(\mathit{flat}_0(\Pi)) \cup \mathit{SET}_f(\Pi) \cup \Gamma$.

\begin{lemma}\label{lem:flat.tau}
Let~$\Pi$ be a plain logic program and let~$I$ (resp. $\tuple{H,I}$) be an (HT-)interpretation over~$\sigma_0$ (resp. that satisfies~$\mathit{RIG}(\Pi)$).
Then, $I$ (resp. $\tuple{H,I}$) is a model of~$\tau^*(\Pi)$ iff~$\mathit{flat}(I)$ (resp. $\mathit{flat}(\tuple{H,I})$) is a model of~$\tau^*(\mathit{flat}_0(\Pi))$.
Furthermore, $\mathit{flat}(I)$ (resp. $\mathit{flat}(\tuple{H,I})$) is a model of~$\mathit{SET}_f(\Pi)$.
\end{lemma}

\begin{proof}
Recall that~$\tau^*(\Pi)$ is~$\mathit{RIG}(\Pi) \cup \mathit{SET}(\Pi) \cup \{ \tau^*(R) \mid R \in \Pi \}$ and that~$\mathit{RIG}(\mathit{flat}_0(\Pi))$ is empty.
By hypothesis, $\tuple{H,I}$ satisfies~$\mathit{RIG}(\Pi)$.
Each other sentence~$F$ in~$\tau^*(\Pi)$ corresponds to the sentence in~$\tau^*(\mathit{flat}_0(\Pi))$ obtained from~$F$ by replacing every atom~$f(\mathbf{t}) = t'$ with~$f\backslash k$ a rigid function symbol by~$p_f(\mathbf{t}, t')$ and every symbol~$s_{E/\mathbf{X}}$ by~$s_{\mathit{flat}(E)/\mathbf{X}}$; this is also the case for the sentences of~$\mathit{SET}(\Pi)$, because the formula~$\mathit{ELM}$ of~$\mathit{flat}(E)$ is obtained in this way from the one of~$E$.
The proof is by induction on the size of these formulas.
Since~$s_{\mathit{flat}(E)/\mathbf{X}}^{\mathit{flat}(J)} = s_{E/\mathbf{X}}^J$ for~$J \in \{H, I\}$, the only non-trivial case is when the formula is of the form~$f(\mathbf{t}) = t'$ with~$f\backslash k$ a rigid function symbol.
In this case, $\tuple{H,I}$ is a model of~$f(\mathbf{t}) = t'$ iff
\begin{itemize}
    \item $f^I(\mathbf{t}^I)$ and~$(t')^I$ are both defined and equal, and
    \item $f^H(\mathbf{t}^H)$ and~$(t')^H$ are both defined and equal.
\end{itemize}
iff
\begin{itemize}
    \item $(\mathbf{t}^I, (t')^I)$ belongs to $p_f^{\mathit{flat}(I)}$, and
    \item $(\mathbf{t}^H, (t')^H)$ belongs to $p_f^{\mathit{flat}(H)}$.
\end{itemize}
iff~$\mathit{flat}(\tuple{H,I})$ is a model of~$p_f(\mathbf{t}, t')$.
The case of~$I$ being a model of~$f(\mathbf{t}) = t'$ is similar.

For the second statement, note that, for~$J \in \{H, I\}$, $\mathit{tuple}(d') \in s_{E_f/\mathbf{X}}^{\mathit{flat}(J)}(\mathbf{d})$ iff~$(\mathbf{d}, d') \in p_f^{\mathit{flat}(J)}$ iff~$\mathit{flat}(J)$ satisfies~$\exists Z (\mathit{tuple}(d'^*) = \mathit{tuple}(Z) \wedge p_f(\mathbf{d}^*, Z))$.
Hence, $\mathit{flat}(H)$ and~$\mathit{flat}(I)$ are set-closed with respect to the symbols~$s_{E_f/\mathbf{X}}$, and~$\mathit{flat}(\tuple{H,I})$ satisfies~$\mathit{SET}_f(\Pi)$ as in the proof of Lemma~\ref{lem:set.closed}.
\end{proof}

\begin{lemma}\label{lem:flat.interpretation}
Let~$\Pi$ be a plain logic program.
Then, for every model~$I'$ (resp. $\tuple{H',I'}$) of~$\Gamma \cup \mathit{SET}(\mathit{flat}(\Pi))$, there is a unique interpretation~$I$ (resp. HT-interpretation~$\tuple{H,I}$ that satisfies~$\mathit{RIG}(\Pi)$) over~$\sigma_0$ such that~$\mathit{flat}(I) = I'$ (resp. $\mathit{flat}(\tuple{H,I}) = \tuple{H',I'}$).
Furthermore, $H \less I$ iff~$H' \less I'$.
\end{lemma}

\begin{proof}
    We show that if~$I'$ is a model of~$\Gamma \cup \mathit{SET}(\mathit{flat}(\Pi))$, then for every tuple~$\mathbf{d}$ of elements in the domain of~$I'$ and every rigid function symbol~$f\backslash k$ that occurs in~$\Pi$, there is at most one element~$d'$ such that~$(\mathbf{d}, d')$ belongs to~$p_f^{I'}$.
Assume that there are two different elements~$d_1$ and~$d_2$ such that~$(\mathbf{d}, d_1)$ and~$(\mathbf{d}, d_2)$ belong to~$p_f^{I'}$.
Then, $\tau^*(\ref{eq:functional.constraint})$ is the universal closure of
    \begin{gather*}
        p_f(\mathbf{X}, Y) \wedge \mathit{count}(s_{E_f/ \mathbf{X}}(\mathbf{X})) > 1  \to \bot
    \end{gather*}
    Hence, $I'$ satisfies
    \begin{gather}
        p_f(\mathbf{d}^*, d_1^*) \wedge \mathit{count}(s_{E_f/ \mathbf{X}}(\mathbf{d}^*)) > 1  \to \bot
        \label{eq:1:lem:flat.interpretation}
    \end{gather}
    Furthermore, since~$I'$ is a model of~$\mathit{SET}(\mathit{flat}(\Pi))$, it also satisfies~\eqref{eq:axiom.set.definition} and, thus, it satisfies
    \begin{align*}
    \mathit{tuple}(d_1)^* \in s_{E_f / \mathbf{\mathbf{X}}}(\mathbf{d}^*) \leftrightarrow \exists Z
        \left(
            \mathit{tuple}(d_1)^* = \mathit{tuple}(Z) \wedge p_f(\mathbf{d}^*, Z)
        \right)
    \\
    \mathit{tuple}(d_2)^* \in s_{E_f / \mathbf{\mathbf{X}}}(\mathbf{d}^*) \leftrightarrow \exists Z
        \left(
            \mathit{tuple}(d_2)^* = \mathit{tuple}(Z) \wedge p_f(\mathbf{d}^*, Z)
        \right)
    \end{align*}
    and, thus, $s_{E_f/ \mathbf{X}}(\mathbf{d}^*)$ contains at least two different elements, which contradicts the fact that~$I'$ satisfies~\eqref{eq:1:lem:flat.interpretation}.
Hence, we can build an interpretation~$I$ over~$\sigma_0$ by defining, for every rigid function symbol~$f\backslash k$, ${f^{I}(\mathbf{d}) = d'}$ if there is an element~$d'$ such that~$(\mathbf{d}, d')$ belongs to~$p_f^{I'}$ and leaving~$f^{I}(\mathbf{d})$ undefined otherwise, by defining~$s_{E/\mathbf{X}}^I = s_{\mathit{flat}(E)/\mathbf{X}}^{I'}$ for every set function symbol~$s_{E/\mathbf{X}}$ of~$\sigma_0$, and by leaving the interpretation of all other symbols in~$\sigma_0$ unchanged.
Then, $\mathit{flat}(I)$ and~$I'$ agree on all symbols other than~$s_{E_f/\mathbf{X}}$, and by Proposition~\ref{prop:clingo.sets2}, $\mathit{tuple}(d') \in s_{E_f/\mathbf{X}}^{I'}(\mathbf{d})$ iff~$(\mathbf{d}, d') \in p_f^{I'}$, so they also agree on these symbols.
Hence, $\mathit{flat}(I) = I'$.
This interpretation is unique because~$\mathit{flat}$ is injective: $f^I$ is determined by~$p_f^{\mathit{flat}(I)}$ and~$s_{E/\mathbf{X}}^I$ by~$s_{\mathit{flat}(E)/\mathbf{X}}^{\mathit{flat}(I)}$.

    For HT-interpretations, we build~$H$ from~$H'$ in the same way.
Since~$p_f^{H'} \subseteq p_f^{I'}$, there is also at most one~$d'$ such that~$(\mathbf{d}, d')$ belongs to~$p_f^{H'}$, so~$H$ is well defined, and~$f^H(\mathbf{d}) = d'$ implies~$f^I(\mathbf{d}) = d'$.
Hence, $H \lesseq I$ and~$\tuple{H,I}$ satisfies~$\mathit{RIG}(\Pi)$.
By the second part of Proposition~\ref{prop:clingo.sets2}, $\mathit{tuple}(d') \in s_{E_f/\mathbf{X}}^{H'}(\mathbf{d})$ iff~$(\mathbf{d}, d') \in p_f^{H'}$, so~$\mathit{flat}(H) = H'$ as above.
Finally, since~$\mathit{flat}$ is injective, $H \neq I$ iff~$H' \neq I'$ and, thus, $H \less I$ iff~$H' \less I'$.
\end{proof}

\begin{lemma}\label{lem:flat.stable.model}
    Let~$\Pi$ be a plain logic program and let~$I$ be an interpretation over~$\sigma_0$.
Then, $I$ is a stable model of~$\tau^*(\Pi)$ iff~$\mathit{flat}(I)$ is a stable model of~$\tau^*(\mathit{flat}(\Pi))$.
Furthermore, this is a one-to-one correspondence.
\end{lemma}

\begin{proof}
    Note first that an HT-interpretation~$\tuple{H',I'}$ satisfies a sentence of~$\Gamma$ iff~$I'$ satisfies it, because each sentence of~$\Gamma$ is the universal closure of an implication with consequent~$\bot$, and, by Proposition~\ref{prop:persistence}, $\tuple{H',I'} \modelsht F \to \bot$ iff~$I' \not\models F$.
    \\[5pt]
    Assume that~$I$ is a stable model of~$\tau^*(\Pi)$.
Then, $I$ is a model of~$\tau^*(\Pi)$ and, by Lemma~\ref{lem:flat.tau}, $\mathit{flat}(I)$ is a model of~$\tau^*(\mathit{flat}_0(\Pi)) \cup \mathit{SET}_f(\Pi)$.
Furthermore, by construction of~$\mathit{flat}(I)$, for every rigid function symbol~$f\backslash k$ that occurs in~$\Pi$ and $k$-tuple~$\mathbf{d}$ of elements in the domain of~$I$, there is at most one element~$d'$ such that~$(\mathbf{d}, d')$ belongs to~$p_f^{\mathit{flat}(I)}$, and thus~$s_{E_f/\mathbf{X}}^{\mathit{flat}(I)}(\mathbf{d})$ has at most one element.
Hence, $\mathit{flat}(I)$ is a model of~$\Gamma$ and, thus, it is a model of~$\tau^*(\mathit{flat}(\Pi))$.
Let~$I' = \mathit{flat}(I)$ and suppose that there is~$H' \less I'$ such that~$\tuple{H',I'}$ is a model of~$\tau^*(\mathit{flat}(\Pi))$.
Since~$\Gamma \cup \mathit{SET}(\mathit{flat}(\Pi)) \subseteq \tau^*(\mathit{flat}(\Pi))$, by Lemma~\ref{lem:flat.interpretation}, there is an HT-interpretation~$\tuple{H,I}$ over~$\sigma_0$ that satisfies~$\mathit{RIG}(\Pi)$ such that~$\mathit{flat}(\tuple{H,I}) = \tuple{H',I'}$ and~$H \less I$.
By Lemma~\ref{lem:flat.tau}, $\tuple{H,I}$ is a model of~$\tau^*(\Pi)$, which contradicts the fact that~$I$ is a stable model of~$\tau^*(\Pi)$.
Hence, $\mathit{flat}(I)$ is a stable model of~$\tau^*(\mathit{flat}(\Pi))$.
    \\[5pt]
    Assume that~$I'$ is a stable model of~$\tau^*(\mathit{flat}(\Pi))$.
By Lemma~\ref{lem:flat.interpretation}, there is an interpretation~$I$ over~$\sigma_0$ such that~$\mathit{flat}(I) = I'$.
By Lemma~\ref{lem:flat.tau}, $I$ is a model of~$\tau^*(\Pi)$.
Suppose that there is~$H \less I$ such that~$\tuple{H,I}$ is a model of~$\tau^*(\Pi)$.
Since~$\mathit{RIG}(\Pi) \subseteq \tau^*(\Pi)$, the HT-interpretation~$\tuple{H',I'} = \mathit{flat}(\tuple{H,I})$ is defined and, by Lemma~\ref{lem:flat.tau}, it is a model of~$\tau^*(\mathit{flat}_0(\Pi)) \cup \mathit{SET}_f(\Pi)$.
Since~$I'$ satisfies~$\Gamma$, so does~$\tuple{H',I'}$ and, thus, $\tuple{H',I'}$ is a model of~$\tau^*(\mathit{flat}(\Pi))$.
Furthermore, since~$\mathit{flat}$ is injective, $H \less I$ implies~$H' \less I'$.
This contradicts the fact that~$I'$ is a stable model of~$\tau^*(\mathit{flat}(\Pi))$.
Hence, $I$ is a stable model of~$\tau^*(\Pi)$.
    \\[5pt]
    The one-to-one correspondence follows from the fact that, given~$I$, $\mathit{flat}(I)$ is uniquely determined and vice-versa.
\end{proof}

\begin{proof}[\bf Proof of Theorem~\ref{thm:flattening}]
    If~$\Pi$ is a plain logic program, then the result follows from Lemma~\ref{lem:flat.stable.model} and the observation~$\mathit{flat}(I^\downarrow) = \mathit{flat}(I)^\downarrow$.
Otherwise, $\mathit{flat}(\Pi)$ is defined as~$\mathit{flat}(\mathit{plain}(\Pi))$ and, from Theorem~\ref{thm:plain}, we get that the answer sets of~$\Pi$ and~$\mathit{plain}(\Pi)$ coincide.
Then from the first part of the proof, we get that $\mathcal{I} \mapsto \mathit{flat}(\mathcal{I})$ is a one-to-one correspondence between the answer sets of~$\mathit{plain}(\Pi)$ and~$\mathit{flat}(\mathit{plain}(\Pi))$.
\end{proof}
 \fi
\ifnum\VERSION=2

\fi
\end{document}